\documentclass[11pt]{article}
\usepackage{mathtools}
\usepackage[letterpaper,margin=1in]{geometry}
\usepackage{amsmath,amssymb,amsthm,mathtools}
\usepackage{microtype}
\usepackage{enumitem}
\usepackage{xcolor}
\usepackage[colorlinks=true,citecolor=blue!55!black,linkcolor=blue!55!black,urlcolor=blue!55!black]{hyperref}
\usepackage[nameinlink,capitalize,noabbrev]{cleveref}
\usepackage{algorithm}
\usepackage{algorithmic}
\usepackage{mathrsfs}
\usepackage{array}
\usepackage{graphicx}
\usepackage{natbib}
\usepackage{url}            % simple URL typesetting
\usepackage{booktabs}       % professional-quality tables
\usepackage{amsfonts}       % blackboard math symbols
\usepackage{nicefrac}       % compact symbols for 1/2, etc.
\usepackage{dsfont}
\usepackage{bbm}
\usepackage{longtable}
\usepackage{multirow}

\theoremstyle{plain}
\newtheorem{theorem}{Theorem}[section]

\newtheorem{lemma}[theorem]{Lemma}

\theoremstyle{definition}
\newtheorem{definition}[theorem]{Definition}

\theoremstyle{remark}
\newtheorem{remark}[theorem]{Remark}

\setlist{nosep,leftmargin=*}

\title{Tight VC-Dimension Bounds for Delta Linear Attention}

\author{
Ye Su\\
Shenzhen Institutes of Advanced Technology\\
Chinese Academy of Sciences\\
Shenzhen 518055, China\\
\texttt{ye.su@siat.ac.cn}
\and
Yong Liu\thanks{Corresponding author}\\
Gaoling School of Artificial Intelligence\\
Renmin University of China\\
Beijing 100872, China\\
\texttt{liuyonggsai@ruc.edu.cn}
}

\date{}

\begin{document}

\maketitle

\begin{abstract}
We establish matching VC-dimension bounds for delta linear attention using affine projections and gates, with residual connections and without normalization or feed-forward sublayers. Let positive integers $L,T,d,r$ denote depth, sequence length, width, and head dimension, respectively, with $r\mid d$, and let $W$ be the total trainable parameter count. The class obtained by thresholding an affine readout at the final position has VC dimension
\[
\Theta\left(
WL\log\left(2+\frac TL\right)
\right),
\]
with absolute constants for every admissible width and head dimension, including scalar width. Compared with the COLT 2026 bound $O(WL\log(TW))$ for hard-attention Transformers with ReLU feed-forward layers \citep{yang2026tight}, our tight bounds differ only by logarithmic factors. The upper bound retains the sharp $T/L$ dependence by tracking causal polynomial-degree growth. The main lower-bound challenge is to exploit depth and sequence reuse without reserving separate control coordinates for individual layers. Interpolation and scale separation enable code storage and recurrent polynomial decoding within the available width, including a single coordinate. In particular, the capacity is $\Theta(WL)$ for $T\le L$, revealing a contribution of depth beyond parameter count even at $T=1$.
\end{abstract}

\section{Introduction}
\label{sec:introduction}

Delta linear attention and its gated variants are used to replace full self-attention layers in large language models, such as Qwen3-Next and Kimi Linear \citep{qwen2025qwen3next,zhang2025kimi}. A delta layer summarizes past inputs in a recurrent matrix memory and updates it by correcting its current key--value prediction \citep{schlag2021linear,yang2024parallelizing}. At fixed layer dimensions, recurrent evaluation takes time linear in sequence length and maintains a state whose size does not grow with the processed sequence \citep{katharopoulos2020transformers,yang2025gated}. These properties motivate its use for efficient long-context modeling and raise the question of how much statistical capacity this recurrent memory supports.

Existing analyses explain aspects of associative recall and the representation of structured state-tracking tasks \citep{schlag2021linear,grazzi2025unlocking,siems2025deltaproduct}. These results concern what a memory can retrieve or which sequential computations a model can implement. \textbf{\textit{How flexibly can a fixed delta architecture fit arbitrary binary labels on input sequences as its trainable parameters vary?}} This question matters because parameter count alone does not describe temporal reuse or layer composition. Longer sequences reuse the same learned transformations at more positions while keeping the state dimension fixed. Increasing depth introduces new parameters and changes how memory updates are composed. Their contributions to classification capacity therefore cannot be read off from parameter count or memory size alone.

The ordinary Vapnik--Chervonenkis (VC) dimension measures this capacity as the largest size of a fixed set of input sequences on which every binary labeling is realizable as the parameters vary \citep{vapnik1971uniform}. It connects the effects of parameter reuse and layer composition to the worst-case number of labeled sequences required for distribution-free learning at a prescribed accuracy and confidence \citep{blumer1989learnability}.

The COLT 2026 work of \cite{yang2026tight} provides a benchmark for hard-attention Transformers with ReLU feed-forward layers. Let $L$, $T$, and $W$ be positive integers denoting depth, sequence length, and trainable parameter budget, respectively. They establish a VC-dimension upper bound $O(WL\log(TW))$ and nearly matching lower-bound constructions. Motivated by the use of delta layers to replace full self-attention, we ask: \textbf{\emph{at comparable parameter budgets, depths, and sequence lengths, how does the capacity of delta linear attention compare with the known bounds for hard-attention Transformers?}}

We study an algebraic delta model with affine projections and gates, residual connections, and unrestricted real coefficients, without normalization or feed-forward sublayers. This retains the delta update and parameter sharing while making the score polynomial in the trainable parameters. For one head of positive integer dimension $r$ and each integer position $t\ge1$, let $\mathbf k_t,\mathbf v_t\in\mathbb R^r$ be its key and value vectors, $\beta_t\in\mathbb R$ its update coefficient, and $\mathbf S_t\in\mathbb R^{r\times r}$ its updated memory. Starting from the zero matrix $\mathbf S_0=\mathbf0_{r\times r}$, the recurrence is
\begin{equation}
\label{eq:intro-delta}
\mathbf S_t
=
\mathbf S_{t-1}
+
\beta_t(\mathbf v_t-\mathbf S_{t-1}\mathbf k_t)
\mathbf k_t^\top.
\end{equation}
For fixed current vectors and coefficient, Eq.~\eqref{eq:intro-delta} is affine in the previous state. The keys and gates, however, depend on trainable representations computed by preceding layers. This interaction leads to our central question: \textbf{\emph{how does VC dimension depend jointly on parameter count, depth, and sequence length, and does layer composition contribute beyond the parameters it introduces?}}

\subsection{Main Results}

Let $d$ be a positive integer denoting model width, assume $r\mid d$, and let $H=d/r$ be the number of heads. The input domain is $\mathcal X_{T,d}=([-1,1]^d)^T$, whose elements are sequences $\mathbf X=(\mathbf x_1,\ldots,\mathbf x_T)$ with $\mathbf x_t\in[-1,1]^d$ for $t\in\{1,\ldots,T\}$.

Each layer computes queries, keys, and values through three trainable affine maps from $\mathbb R^d$ to $\mathbb R^d$, split into $H$ heads. An affine map from $\mathbb R^d$ to $\mathbb R^H$ supplies the update coefficients. Each head starts from zero, applies Eq.~\eqref{eq:intro-delta}, and reads the updated state. A trainable linear output map combines the head outputs with a residual connection. Parameters are shared across positions, and different layers have separate parameters. Including an affine scalar readout at the final position, the total parameter count is
\[
W
=
L\left[
3d(d+1)+H(d+1)+d^2
\right]+d+1
=
\Theta(Ld^2),
\]
where the implicit constants are absolute.

Let $\boldsymbol\theta\in\mathbb R^W$ collect all trainable coefficients, and let $f_{\boldsymbol\theta}(\mathbf X)$ denote the final scalar score. Define the binary prediction and classifier class by
\[
h_{\boldsymbol\theta}(\mathbf X)
=
\mathbf1\{f_{\boldsymbol\theta}(\mathbf X)\ge0\},
\quad
\mathcal H_{L,d,r,T}
=
\{h_{\boldsymbol\theta}:
  \boldsymbol\theta\in\mathbb R^W\},
\]
where $\mathbf1$ is the indicator function. We write $\operatorname{VCdim}(\mathcal H_{L,d,r,T})$ for the VC dimension of this class. Section~\ref{sec:model} gives the complete model definition. All logarithms below are base two.

\begin{theorem}[Matching VC-dimension bounds]
\label{thm:main}
There are absolute constants $c,C>0$ such that, for all positive integers $L,T,d,r$ with $r\mid d$,
\[
cWL\log\left(2+\frac TL\right)
\le
\operatorname{VCdim}(\mathcal H_{L,d,r,T})
\le
CWL\log\left(2+\frac TL\right).
\]
One may take $c=2^{-22}$. Both constants are independent of $L,T,d,r$.
\end{theorem}

\begin{remark}
Theorem~\ref{thm:main} covers fixed width at arbitrary depth, increasing width with a fixed number of heads, and the single-head case $r=d$. In particular, it includes $d=r=1$. The upper and lower bounds are established in Theorems~\ref{thm:upper} and~\ref{thm:lower}, respectively.
\end{remark}

The bound separates the roles of depth and sequence length. The parameter count $W$ already includes every layer, yet depth contributes another factor $L$. When $T\le L$, the VC dimension is $\Theta(WL)$, including $T=1$. Since $W=\Theta(Ld^2)$, the dependence on depth in this regime is quadratic at fixed width. For a fixed architecture, capacity grows logarithmically with sequence length. The ratio $T/L$ captures the transition between these regimes. For a single layer, the theorem gives
\[
\operatorname{VCdim}(\mathcal H_{1,d,r,T})
=\Theta(d^2\log(2+T)),
\]
uniformly over all admissible head dimensions. Compared with the hard-attention Transformer benchmark, the bounds share the factor $WL$ and differ through logarithmic terms \citep{yang2026tight}. Our matching lower bound is within a logarithmic factor of their $O(WL\log(TW))$ upper-bound scale. This compares capacity bounds for two specified model classes.

\subsection{Technical Overview}

The upper-bound challenge is to retain the dependence on $T/L$ when tracking recurrence across layers. For fixed input $\mathbf X$, the score $f_{\boldsymbol\theta}(\mathbf X)$ is polynomial in $\boldsymbol\theta$. Bounding every position by the largest degree in its layer gives $(6T)^L$, leading to $O(WL\log(2+T))$ and an unnecessary factor $\log L$ when $T=L$. Instead, we track degrees over the causal prefixes in Eq.~\eqref{eq:intro-delta}. Repeated prefix summation yields the score-degree bound
\[
D_{L,T}=6^L\binom{T+L-1}{L},
\]
whose logarithm is $O(L\log(2+T/L))$. Standard polynomial sign counting then gives the upper bound \citep{goldberg1995bounding}. The structural contribution is the causal degree estimate that preserves the ratio $T/L$.

The lower bound must simultaneously store $N=\Omega(W)$ independently selectable codes and recover $B=\Omega(L\log(2+T/L))$ labels from each, where $N$ and $B$ are positive integers. Separate depth and sequence constructions would yield only the larger of their capacities. Classical coding dynamics provide the label strings \citep{koiran1998vapnik}: for $z\in\mathbb R$, define $F(z)=4z(1-z)$, and let $F^{\circ j}$ denote its $j$-fold composition for integers $j\ge0$, with $F^{\circ0}$ the identity. Every binary word of length $B$ has a code $\vartheta\in(0,1/2)$ whose bits are determined by the signs of $F^{\circ j}(\vartheta)-1/2$ for $j=1,\ldots,B$. The difficulty is to implement independent storage, selection, and repeated decoding within the same delta network and its coordinate budget.

For $d\ge2$, storage faces two resource constraints. Gate coefficients alone offer $LH(d+1)=\Theta(W/r)$ slots. We instead use full key projections: summing the head outputs reconstructs a full inner product for every head partition, providing $\Omega(W)$ storage slots uniformly in $r$. Selecting these codes must also avoid allocating a control coordinate to each layer, which would require width to grow with depth. We combine interpolation at fixed addresses with a recovery polynomial having double zeros there. A small displacement encodes the decoding program through the leading quadratic term, while changing the interpolated code only slightly. Rescaling recovers the program with vanishing error. Thus storage and program recovery share one input coordinate, with a control cost independent of depth.

With storage fixed, decoding must combine depth and sequence length. For long sequences, a block of $n\ge2$ positions, with integer $n$ of order $T/L$, evaluates polynomials of degree at most $n$ through the recurrent state. Hence a stage can advance by any integer $u\in\{0,\ldots,b_\ast\}$, where $b_\ast=\lfloor\log n\rfloor$, by evaluating $F^{\circ u}(z)-z$ and adding the result. Blocks are ordered so that earlier stages finish before the next block is read, making the incoming code constant there. A single program coordinate supplies both the block mask and polynomial coefficients. Polynomial dynamics keep it near one at its assigned stage and near zero elsewhere; its displacement encodes the coefficient. Inverse branches and scales chosen in reverse stage order suppress unwanted updates. A number of stages proportional to depth gives the required word length. Pointwise iteration handles short sequences, including $T=1$.

At $d=1$, code and program cannot occupy separate coordinates, and composition coefficients cannot be chosen freely. Let $E$ be the positive integer number of storage layers. Derivatives of a quadratic composition with respect to its layer biases have distinct degrees below $2^E$. Storage addresses must also satisfy $F^{\circ E}(x)=1/2$ for $x\in(0,1)$. There are $2^E$ such addresses; polynomial root counting ensures that some $E$ of them give a nonsingular bias Jacobian. The inverse function theorem then makes the stored values independently adjustable through actual layer parameters. Code and program share one coordinate at different scales. For real angles $\varphi$, the identity $F^{\circ j}(\sin^2\varphi)=\sin^2(2^j\varphi)$ enables decoding by phase amplification. For long sequences, real-root factorizations of $F^{\circ j}(z)-z$, for $j\ge1$, convert residual polynomial evaluation into products approximated by scalar delta state multipliers.

Finally, all programs and scales are fixed before the labels. We choose a finite codebook with positive separation from the decoding threshold and control error amplification uniformly over all code assignments. Only the parameters storing the codes depend on the labeling. The final scores retain their prescribed strict signs, establishing shattering of one fixed set of $NB$ inputs.

\subsection{Further Related Work}

Classical capacity theory connects VC dimension to the computations available in a parameterized family. \cite{goldberg1995bounding} give general bounds in terms of the number of real parameters and the complexity of algebraic computations. \cite{koiran1997neural} construct neural-network families with VC dimension quadratic in the number of weights. For piecewise polynomial networks, \cite{bartlett1998almost} establish bounds that account for depth, while \cite{bartlett2019nearly} obtain nearly matching bounds for piecewise linear networks. Parameter sharing introduces a further distinction between network size and computation length. \cite{koiran1998vapnik} analyze this distinction for recurrent networks, with bounds depending on sequence length and the activation family.

For attention models, \cite{yang2026tight} study hard-attention Transformers with ReLU feed-forward layers and without layer normalization. They establish the upper bound $O(WL\log(TW))$ and lower-bound constructions attaining $\Omega(WL\log(TW/L))$, accounting for discrete attention selections and ReLU activation patterns. \cite{dooley2026vc} study real-valued softmax Transformers through real geometry, obtaining VC-dimension bounds and expressivity limitations. The attention rule and permitted numerical operations are explicit parts of these analyses.

Attention has also been analyzed under norm restrictions. \cite{edelman2022inductive} study sparse variable creation in bounded-norm self-attention and obtain sample-complexity bounds with logarithmic dependence on context length. \cite{trauger2024sequence} establish sequence-length-independent norm-based generalization bounds using covering numbers and Rademacher complexity. These results quantify statistical complexity under restrictions on parameter magnitudes.

For linear attention, \cite{katharopoulos2020transformers} give a kernel-based formulation with a recurrent implementation whose evaluation time is linear in sequence length at fixed model dimensions. \cite{schlag2021linear} establish a fast-weight interpretation of linear Transformers and apply the delta rule to stored key--value associations. \cite{yang2024parallelizing} develop efficient parallel training algorithms for DeltaNet across sequence positions. \cite{yang2025gated} introduce Gated DeltaNet, combining delta updates with a forgetting gate for adaptive memory erasure and targeted modification.

State-tracking analyses examine how recurrent update structure affects sequential computation. \cite{grazzi2025unlocking} relate parity and modular counting in finite-precision linear recurrent networks to the spectra and structure of their transition matrices, and show how products of generalized Householder transformations support finite-state computations. \cite{siems2025deltaproduct} introduce DeltaProduct, which performs multiple delta updates per token, and analyze the resulting state-tracking expressivity under finite precision. These analyses concern structured sequential tasks under specified computational assumptions.

\section{Model and Preliminaries}
\label{sec:model}

In this section, we define the delta linear attention model, count its trainable parameters, and recall the definition of VC dimension. In this section, we define the delta linear attention model, count its trainable parameters, and recall the definition of VC dimension. Table~\ref{tab:notation} in Appendix~\ref{app:notation} summarizes the notation used throughout the paper.

\subsection{Delta Linear Attention}

Let $L,T,d,r$ be positive integers denoting the number of layers, sequence length, model width, and head dimension, respectively. Assume that $r$ divides $d$, and let $H=d/r$ be the number of heads. An input is a sequence $\mathbf X=(\mathbf x_1,\ldots,\mathbf x_T)$ with $\mathbf x_t\in[-1,1]^d$ for $t\in\{1,\ldots,T\}$. We write $\mathcal X_{T,d}=\bigl([-1,1]^d\bigr)^T$ for the input domain. All vectors are column vectors. We study the delta update \citep{yang2024parallelizing} with affine gates and residual connections, without normalization or feed-forward sublayers. All trainable coefficients are unrestricted real numbers. Layer parameters are shared across positions, and different layers have separate parameters.

For $\ell\in\{0,\ldots,L\}$, let $\mathbf z_t^\ell\in\mathbb R^d$ denote the representation at position $t$ after $\ell$ layers, initialized by $\mathbf z_t^0=\mathbf x_t$. Each layer $\ell\in\{1,\ldots,L\}$ first computes queries, keys, values, and gates using trainable matrices $\mathbf Q_\ell,\mathbf K_\ell,\mathbf V_\ell\in\mathbb R^{d\times d}$ and $\mathbf B_\ell\in\mathbb R^{H\times d}$, with trainable bias vectors $\mathbf b_{Q,\ell},\mathbf b_{K,\ell},\mathbf b_{V,\ell}\in\mathbb R^d$ and $\mathbf b_{\beta,\ell}\in\mathbb R^H$, respectively. The resulting vectors $\mathbf q_t^\ell,\mathbf k_t^\ell,\mathbf v_t^\ell\in\mathbb R^d$ and $\boldsymbol{\beta}_t^\ell\in\mathbb R^H$ are
\[
\begin{aligned}
\mathbf q_t^\ell
&=\mathbf Q_\ell\mathbf z_t^{\ell-1}+\mathbf b_{Q,\ell},
&\quad
\mathbf k_t^\ell
&=\mathbf K_\ell\mathbf z_t^{\ell-1}+\mathbf b_{K,\ell},\\
\mathbf v_t^\ell
&=\mathbf V_\ell\mathbf z_t^{\ell-1}+\mathbf b_{V,\ell},
&\quad
\boldsymbol{\beta}_t^\ell
&=\mathbf B_\ell\mathbf z_t^{\ell-1}+\mathbf b_{\beta,\ell}.
\end{aligned}
\]
Divide each query, key, and value vector into $H$ consecutive blocks of dimension $r$. For head $j\in\{1,\ldots,H\}$, denote these blocks by $\mathbf q_t^{\ell,j},\mathbf k_t^{\ell,j},\mathbf v_t^{\ell,j}\in\mathbb R^r$, and denote the $j$th entry of $\boldsymbol{\beta}_t^\ell$ by the scalar $\beta_t^{\ell,j}$.

Each head processes the sequence through a state matrix $\mathbf S_t^{\ell,j}\in\mathbb R^{r\times r}$, initialized by $\mathbf S_0^{\ell,j}=\mathbf 0_{r\times r}$, where $\mathbf 0_{r\times r}$ is the zero matrix. Let $\mathbf I_r$ be the $r\times r$ identity matrix, and let ${}^\top$ denote transposition. The state update and head output $\mathbf o_t^{\ell,j}\in\mathbb R^r$ are
\begin{equation}
\label{eq:delta-update}
\begin{aligned}
\mathbf S_t^{\ell,j}
&=
\mathbf S_{t-1}^{\ell,j}
\bigl(\mathbf I_r-\beta_t^{\ell,j}
\mathbf k_t^{\ell,j}(\mathbf k_t^{\ell,j})^\top\bigr)
+
\beta_t^{\ell,j}\mathbf v_t^{\ell,j}
(\mathbf k_t^{\ell,j})^\top,\\
\mathbf o_t^{\ell,j}
&=\mathbf S_t^{\ell,j}\mathbf q_t^{\ell,j}.
\end{aligned}
\end{equation}
Each head reads the updated state in Eq.~\eqref{eq:delta-update}, making information from the current position available to its output. The layer then combines the head outputs through a trainable matrix $\mathbf O_\ell\in\mathbb R^{d\times d}$ and a residual connection:
\[
\mathbf z_t^\ell
=
\mathbf z_t^{\ell-1}
+
\mathbf O_\ell\operatorname{concat}
\bigl(\mathbf o_t^{\ell,1},\ldots,\mathbf o_t^{\ell,H}\bigr),
\]
where $\operatorname{concat}$ stacks the head outputs into a vector in $\mathbb R^d$.

After $L$ layers, an affine readout at the final position produces the classification score. Let $\mathbf a\in\mathbb R^d$ and $b\in\mathbb R$ be its trainable vector and bias, and let $\boldsymbol{\theta}$ collect all trainable coefficients. The final score and binary prediction are
\[
f_{\boldsymbol{\theta}}(\mathbf X)
=
\mathbf a^\top\mathbf z_T^L+b,
\quad
h_{\boldsymbol{\theta}}(\mathbf X)
=
\mathbf 1\{f_{\boldsymbol{\theta}}(\mathbf X)\ge0\},
\]
where $\mathbf 1$ is the indicator function. We write $\mathcal H_{L,d,r,T}$ for the class of all such classifiers.

\subsection{Parameter Count and VC Dimension}

Each query, key, or value projection has $d(d+1)$ coefficients. The gate projection has $H(d+1)$ coefficients, and the output matrix has $d^2$ coefficients. Including the final readout, the total number of trainable scalar parameters is
\begin{equation}
\label{eq:parameter-count}
W=L\bigl[3d(d+1)+H(d+1)+d^2\bigr]+d+1.
\end{equation}
Thus, $\boldsymbol{\theta}\in\mathbb R^W$. The count in Eq.~\eqref{eq:parameter-count} is independent of $T$ because parameters are shared across positions. The state matrices introduce no trainable parameters. Every parameter entry is counted, including entries fixed to constants in a lower-bound construction. For fixed $r$, we have $W=\Theta_r(Ld^2)$, where the implicit constants may depend only on $r$.

\begin{definition}[VC dimension; \citealp{vapnik1971uniform}]
\label{def:vc}
Let $\mathcal G$ be a nonempty class of functions from $\mathcal X_{T,d}$ to $\{0,1\}$. For a nonnegative integer $m$, a set $A=\{\mathbf X_1,\ldots,\mathbf X_m\}\subseteq\mathcal X_{T,d}$ of $m$ distinct inputs is shattered by $\mathcal G$ if every label vector $\mathbf y=(y_1,\ldots,y_m)^\top\in\{0,1\}^m$ is realized by some $g\in\mathcal G$; that is, $g(\mathbf X_i)=y_i$ for every $i\in\{1,\ldots,m\}$. The VC dimension of $\mathcal G$, denoted by $\operatorname{VCdim}(\mathcal G)$, is the largest size of a set it shatters, or $+\infty$ if it shatters arbitrarily large finite sets.
\end{definition}

In a shattering argument, the input set is fixed before its labels are chosen; only the network parameters may depend on the labels. Throughout, $\log$ denotes the base-two logarithm.

\section{VC-Dimension Upper Bound for Delta Linear Attention}
\label{sec:upper}

In this section, we establish a VC-dimension upper bound for the delta linear attention model defined in Section~\ref{sec:model}. We describe how its parameter count, depth, and sequence length limit the number of inputs it can shatter.

\begin{theorem}[VC-dimension upper bound]
\label{thm:upper}
There exists an absolute constant $C>0$ such that, for all positive integers $L,T,d,r$ with $r\mid d$,
\[
\operatorname{VCdim}(\mathcal H_{L,d,r,T})
\le
CWL\log(2+T/L),
\]
where $W$ is the number of trainable scalar parameters given by Eq.~\eqref{eq:parameter-count}.
\end{theorem}

\begin{remark}
For any input set larger than this bound, at least one assignment of binary labels cannot be realized by the model. For a fixed architecture, $W$ is independent of $T$, so the upper bound depends logarithmically on the sequence length. In particular, $L=1$ gives $O(W\log(2+T))$, while $T\le L$ gives $O(WL)$. Here $W$ already counts the parameters in all $L$ layers. No additional condition relating the width to the depth is required.
\end{remark}

\subsection{Proof Overview for Theorem~\ref{thm:upper}}

We explain why a sufficiently large input set cannot be shattered. Fix a positive integer $m$ and distinct inputs $\mathbf X_1,\ldots,\mathbf X_m\in\mathcal X_{T,d}$. Each parameter choice produces one binary label vector on these inputs. Shattering requires all $2^m$ possible label vectors to occur. We bound the number that can occur by analyzing the score polynomials. Complete proofs are given in Appendix~\ref{app:upper}.

For any fixed input $\mathbf X\in\mathcal X_{T,d}$, the score $f_{\boldsymbol{\theta}}(\mathbf X)$ is a polynomial in $\boldsymbol{\theta}$, because the model uses only additions and multiplications before the final threshold. The input coordinates are fixed coefficients in this polynomial.

For a scalar polynomial $p$, let $\deg_{\boldsymbol{\theta}}p$ denote its total degree in the parameter coordinates. For a polynomial vector or matrix, use the maximum degree of its entries, assigning degree zero to the zero polynomial. For $0\le\ell\le L$ and $1\le t\le T$, define
\[
\delta_{\ell,t}
=
1+\deg_{\boldsymbol{\theta}}\mathbf z_t^\ell,
\quad
D_{L,T}
=
6^L\binom{T+L-1}{L}.
\]
The added one in $\delta_{\ell,t}$ accounts for the parameter factor introduced by an affine projection. The following lemma bounds the score degree uniformly over all inputs.

\begin{lemma}[Causal degree bound]
\label{lem:causal-degree}
For every fixed input $\mathbf X\in\mathcal X_{T,d}$, we have $\delta_{0,t}=1$ and
\begin{equation}
\label{eq:degree-recursion}
\delta_{\ell,t}
\le
6\sum_{s=1}^{t}\delta_{\ell-1,s},
\quad
1\le\ell\le L,\quad 1\le t\le T.
\end{equation}
Consequently,
\[
\delta_{\ell,t}
\le
6^\ell\binom{t+\ell-1}{\ell},
\quad
\deg_{\boldsymbol{\theta}}f_{\boldsymbol{\theta}}(\mathbf X)
\le D_{L,T}.
\]
\end{lemma}

To understand this recurrence, each query, key, value, and gate at position $t$ has degree at most $\delta_{\ell-1,t}$. Both products
$\beta_t^{\ell,j}\mathbf k_t^{\ell,j}(\mathbf k_t^{\ell,j})^\top$
and
$\beta_t^{\ell,j}\mathbf v_t^{\ell,j}(\mathbf k_t^{\ell,j})^\top$
in the delta update contain three projected factors. Their degrees are therefore at most $3\delta_{\ell-1,t}$. These contributions accumulate over positions $1,\ldots,t$. Including the query readout, output projection, and residual addition gives Eq.~\eqref{eq:degree-recursion}.

Each layer thus sums degree bounds over the available prefix. Repeating these prefix sums across layers produces the binomial coefficient through the following consequence of Pascal's identity \citep[Section~\ref{sec:model}6.3(iii)]{nistDLMF}:
\[
\sum_{s=1}^{t}\binom{s+\ell-2}{\ell-1}
=
\binom{t+\ell-1}{\ell},
\quad \ell\ge1.
\]
This explains the bound $D_{L,T}$ in Lemma~\ref{lem:causal-degree}.

We now use this degree bound to count label vectors on the fixed input set. All scores depend on the same $W$ trainable parameters, and their signs determine the predictions. The required counting result includes negative, zero, and positive polynomial values \citep[Corollary~2.1]{goldberg1995bounding}. Let $\operatorname{sgn}$ denote the scalar sign function with values in $\{-1,0,1\}$, and let $e=\exp(1)$.

\begin{lemma}[Polynomial sign patterns~\citep{goldberg1995bounding}(Corollary~2.1)]
\label{lem:sign-patterns}
Let $n,m,D$ be positive integers with $m>n$, and let $p_1,\ldots,p_m$ be real polynomials in $\mathbf u\in\mathbb R^n$, each of total degree at most $D$. Then
\begin{equation}
\label{eq:polynomial-signs}
\left|
\left\{
\bigl(\operatorname{sgn}p_i(\mathbf u)\bigr)_{i=1}^{m}
:
\mathbf u\in\mathbb R^n
\right\}
\right|
\le
\left(\frac{8eDm}{n}\right)^n.
\end{equation}
\end{lemma}

For our fixed inputs, define
\[
p_i(\boldsymbol{\theta})
=
f_{\boldsymbol{\theta}}(\mathbf X_i),
\quad
1\le i\le m.
\]
Lemma~\ref{lem:causal-degree} gives $\deg_{\boldsymbol{\theta}}p_i\le D_{L,T}$. When $m>W$, apply Eq.~\eqref{eq:polynomial-signs} with $n=W$ and $D=D_{L,T}$. A negative score gives label zero, while a zero or positive score gives label one. Hence every binary label vector is determined by a sign pattern, and
\[
\left|
\left\{
\bigl(h_{\boldsymbol{\theta}}(\mathbf X_i)\bigr)_{i=1}^{m}
:
\boldsymbol{\theta}\in\mathbb R^W
\right\}
\right|
\le
\left(\frac{8eD_{L,T}m}{W}\right)^W.
\]

If the inputs are shattered, all $2^m$ label vectors must occur. Therefore,
\[
2^m
\le
\left(\frac{8eD_{L,T}m}{W}\right)^W.
\]
The left-hand side grows exponentially in $m$, whereas the right-hand side is a polynomial in $m$. The calculation in Appendix~\ref{app:upper} shows that this inequality requires
\[
m\le2W\log(8eD_{L,T}).
\]
The same bound holds directly when $m\le W$. Since it applies to every shattered input set,
\[
\operatorname{VCdim}(\mathcal H_{L,d,r,T})
\le
2W\log(8eD_{L,T}).
\]

Finally,
\[
\binom{T+L-1}{L}
\le
\bigl[e(1+T/L)\bigr]^L
\]
implies
\[
\log D_{L,T}
\le
L\log(6e)+L\log(1+T/L).
\]
Substituting this estimate into the preceding VC-dimension bound gives Theorem~\ref{thm:upper}. 

\section{VC-Dimension Lower Bound for Delta Linear Attention}
\label{sec:lower}

In this section, we prove a matching VC-dimension lower bound for every positive integer width. The construction stores independent label strings in trainable coefficients and uses depth and sequence positions to recover their entries.

\begin{theorem}[VC-dimension lower bound]
\label{thm:lower}
Let $L,T,d,r$ be positive integers denoting depth, sequence length, width, and head dimension, respectively, with $r\mid d$. Let $W$ be the parameter count in Eq.~\eqref{eq:parameter-count}. There is an absolute constant $c>0$ such that
\[
\operatorname{VCdim}(\mathcal H_{L,d,r,T})
\ge cWL\log\left(2+\frac TL\right).
\]
\end{theorem}

\begin{remark}
Together with Theorem~\ref{thm:upper}, this gives
\[
\operatorname{VCdim}(\mathcal H_{L,d,r,T})
=
\Theta\left(
WL\log\left(2+\frac TL\right)
\right)
\]
with absolute implicit constants. This includes any fixed number of heads $H=d/r$, the single-head case $r=d$, and width $d=1$. When $T\le L$, the capacity is $\Theta(WL)$, including $T=1$.
\end{remark}

\begin{figure}[H]
\centering
\includegraphics[width=\linewidth]{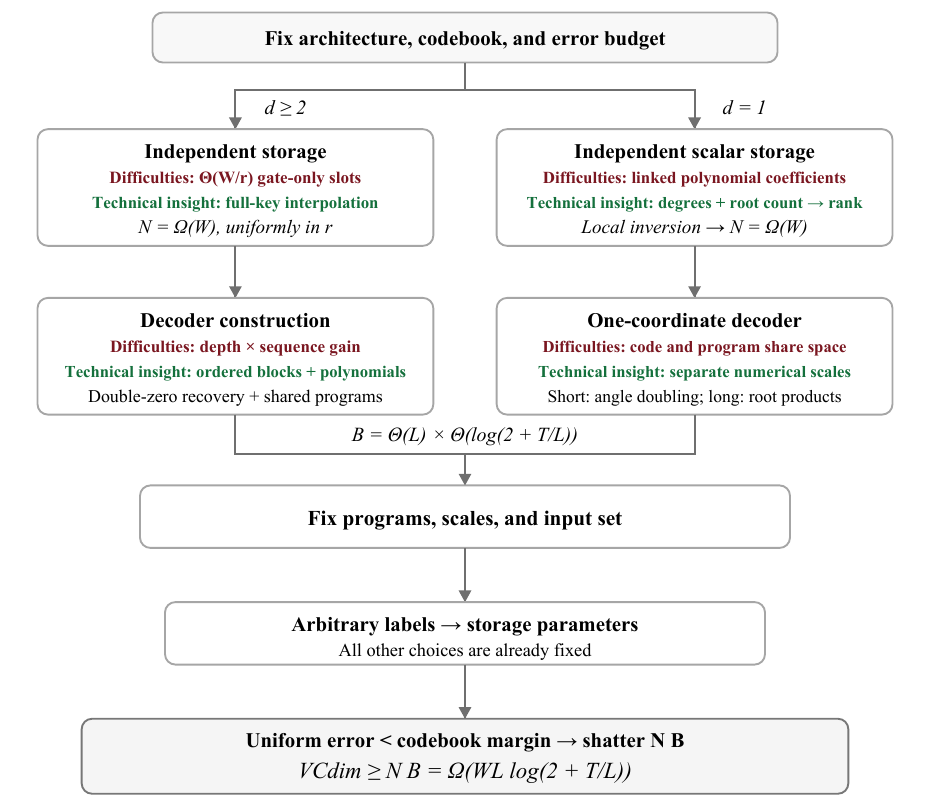}
\caption{Lower-bound construction. Difficulties appear in dark red and technical insights in green. The storage and decoding capacities multiply on one fixed input set. Single-layer embeddings cover bounded depths.}
\label{fig:lower-proof-framework}
\end{figure}

\subsection{Proof Overview for Theorem~\ref{thm:lower}}

We construct $N$ independently adjustable codes, each encoding $B$ binary labels, and a fixed set of $NB$ inputs that request these labels. The target is $N=\Omega(W)$ and $B=\Omega(L\log(2+T/L))$. Figure~\ref{fig:lower-proof-framework} summarizes the construction. We treat $d\ge2$, $L\ge8$, and then $d=1$, $L\ge40$; single-layer embeddings cover the remaining depths. In each construction, the programs, scales, and inputs are fixed before the labels, and only the storage parameters depend on the labeling. Complete proofs appear in Appendix~\ref{app:lower}.

For a positive integer $u$, write $[u]=\{1,\ldots,u\}$ and let $\mathbf e_i^{(u)}$ be the $i$th standard basis vector of $\mathbb R^u$. Write $\mathbf0_u$ for the zero vector, including the empty block when $u=0$, and set $\mathbf e=\mathbf e_1^{(r)}$. Empty products are one and empty compositions are identity maps. Define $F(z)=4z(1-z)$ for $z\in\mathbb R$, and let $F^{\circ j}$ denote its $j$-fold composition for integers $j\ge0$, with $F^{\circ0}$ the identity. Binary coding by this map is classical \citep[Lemma~2]{koiran1998vapnik}. By the quantitative version in Lemma~\ref{lem:binary-encoding}, for every positive integer $B$, fix an assignment $\vartheta:\{0,1\}^B\to(0,1/2)$ and its codebook $\mathcal C_B=\vartheta(\{0,1\}^B)$ such that
\[
(2y_j-1)\left(F^{\circ j}(\vartheta(\mathbf y))-\frac12\right)
\ge\Gamma_B\ge2^{-B-1},
\quad \mathbf y=(y_1,\ldots,y_B)^\top\in\{0,1\}^B,\ j\in[B],
\]
where $\Gamma_B$ is the minimum threshold separation over the codebook and the first $B$ iterates.

The decoder uses the following lemma to generate block masks and masked polynomial coefficients from one coordinate. Its parameters are common to all coefficient programs.

\begin{lemma}[Scalar program]
\label{lem:delta-scalar-program}
Let $K,n,T$ be positive integers with $Kn\le T$, and set $\mu_{t,k}=\mathbf1\{(k-1)n<t\le kn\}$ for $t\in[T]$, $k\in[K]$. For every $\eta>0$, there are $A_1,\ldots,A_K\ge16$ such that every $(c_t)_{t=1}^T\in[-1,1]^T$ admits $\tau_t\in[0,1]$ with the following property. Define
\[
\Psi_A(x)=Ax(2-x)(1-x)^2
\quad(A\ge16,\ x\in\mathbb R),\quad
\varepsilon_k=A_k^{-3/4},\quad
v_k(x)=1+\frac{2(x-1)}{\varepsilon_k}.
\]
The recursion $x_{t,1}=\tau_t$, $x_{t,k+1}=\Psi_{A_k}(x_{t,k})$ satisfies $x_{t,k}\in[0,1]$ and
\[
\max\left\{|x_{t,k}^2-\mu_{t,k}|,
|x_{t,k}v_k(x_{t,k})-\mu_{t,k}c_t|\right\}<\eta
\]
for all $t\in[T]$, $k\in[K]$.
\end{lemma}

For $A\ge16$, let $\phi_A:[0,1]\to[0,1/A]$ denote the increasing inverse branch satisfying $\Psi_A(\phi_A(u))=u$. Assume first that $d\ge2$ and $L\ge8$. Let $p,M$ count the column and row selectors, $E$ the interpolation addresses, $K$ the decoding stages, and $m_{\mathrm{rec}}$ the program-recovery iterations. Set
\[
p=M=\max\{1,\lfloor d/8\rfloor\},\quad
E=K=\lfloor L/8\rfloor,\quad
m_{\mathrm{rec}}=\lceil\log(E+1)\rceil+1,
\]
and define $N=EpM$ and $\ell_0=2E+m_{\mathrm{rec}}+1$, so that $\ell_0+3K\le L$. The recovery polynomial $Q=F^{\circ m_{\mathrm{rec}}}$ uses the addresses and coefficients
\[
\alpha_a=\sin^2\left(\frac{\pi a}{2^{m_{\mathrm{rec}}}}\right),\quad
\gamma_a=\frac{4^{m_{\mathrm{rec}}-1}}{\alpha_a(1-\alpha_a)},
\quad a\in[E].
\]
These satisfy $0<\alpha_1<\cdots<\alpha_E<1$ and $Q(\alpha_a)=Q'(\alpha_a)=0$, $Q''(\alpha_a)/2=\gamma_a>0$. The next two cases fix the decoding programs and the input scale.

If $T\ge2K$, set $n=\lfloor T/K\rfloor$, $b_\ast=\lfloor\log n\rfloor$, $B=Kb_\ast$, and $\Gamma=\Gamma_B$. For $j\in[B]$, $k\in[K]$, and $t\in[T]$, define
\[
\delta_k(j)=\min\{b_\ast,\max\{0,j-(k-1)b_\ast\}\},\quad
I_k=\{(k-1)n+1,\ldots,kn\},\quad
\mu_{t,k}=\mathbf1\{t\in I_k\}.
\]
For $u\in\{0,\ldots,b_\ast\}$, the polynomial $P_u(z)=F^{\circ u}(z)-z$ has degree at most $n$ and vanishes at zero. Define its coefficients $a_v^{(n)}(P_u)$ by
\[
P_u(z)=z\sum_{v=1}^n a_v^{(n)}(P_u)(1-z)^{n-v}.
\]
Let $R$ be the maximum of $1$ and all $|a_v^{(n)}(P_u)|$, and set $c_{(k-1)n+v}(j)=a_v^{(n)}(P_{\delta_k(j)})/R$ for $k\in[K]$, $v\in[n]$, with $c_t(j)=0$ for $t>Kn$. Choose
\[
\Lambda=1+R(2R+6)T(2R+5)^{T-1},\quad
\rho_0=\frac{\Gamma}{4(2\Lambda)^K}.
\]
Apply Lemma~\ref{lem:delta-scalar-program} with $\eta=\rho_0/2$, fixing common $A_k,\varepsilon_k,v_k$, and use the explicit programs
\[
\tau_t(j)=\phi_{A_1}\circ\cdots\circ\phi_{A_{k-1}}
\left(1-\frac{\varepsilon_k}{2}+\frac{\varepsilon_k}{2}c_t(j)\right)
\quad(t\in I_k),\quad
\tau_t(j)=0\quad(t>Kn).
\]
Fix $\delta_{\mathrm{in}}>0$ by Eq.~\eqref{eq:lower:delta-long}.

If $T<2K$, set $B=K$ and $\Gamma=\Gamma_B$, and choose
\[
\Lambda=5+11\cdot2^{T+1},\quad
\rho_0=\frac{\Gamma}{4(2\Lambda)^K},\quad
A=\max\{16,2/\rho_0\}.
\]
Define $G_A(x)=(A+1)x^2-Ax$, let $g_A:[0,1]\to[A/(A+1),1]$ be its increasing inverse branch, and set $\tau_t(j)=g_A^{\circ j}(0)$ for $t\in[T]$, $j\in[B]$. Fix $\delta_{\mathrm{in}}>0$ by Eq.~\eqref{eq:lower:delta-short}. In either case, the scale is chosen uniformly over $\mathcal C_B$. It ensures admissible inputs with disjoint address intervals, initial code error at most $\rho_0$, and effective decoding-coefficient errors below $\rho_0$, as quantified in Appendix~\ref{app:lower}.

With all these choices fixed, define, for $(a,s,i,j)\in[E]\times[M]\times[p]\times[B]$ and $t\in[T]$,
\[
\xi_t(a,j)=\alpha_a+\delta_{\mathrm{in}}\sqrt{\tau_t(j)/\gamma_a},\quad
\mathbf u_t(i)=\mathbf1\{t=1\}\mathbf e_i^{(p)},\quad
\mathbf w(s)=\mathbf e_s^{(M)},
\]
and use the input vectors
\[
\mathbf x_t^{a,s,i,j}=
\begin{cases}
(0,\xi_t(a,j),\mathbf u_t(i)^\top,\mathbf w(s)^\top,
\mathbf0_{d-p-M-2}^\top)^\top,&d\ge4,\\
(0,\xi_t(a,j),\mathbf0_{d-2}^\top)^\top,&d=2,3.
\end{cases}
\]
Let $\mathbf X_{a,s,i,j}=(\mathbf x_t^{a,s,i,j})_{t=1}^T$ and let $\mathcal A$ be the set of these sequences. Fix readout $\mathbf a=\mathbf e_1^{(d)}$, $b=-1/2$, and identity layers after depth $\ell_0+3K$. For incoming representations, write $\zeta_t,\chi_t$ for their first two coordinates; at depth $\ell\in\{0,\ldots,L\}$, write $\zeta_t^\ell=(\mathbf z_t^\ell)_1$ and $\chi_t^\ell=(\mathbf z_t^\ell)_2$.

Given arbitrary labels $y_{a,s,i,j}\in\{0,1\}$, define $\mathbf y_{a,s,i}=(y_{a,s,i,1},\ldots,y_{a,s,i,B})^\top$, choose $\vartheta_{a,s,i}=\vartheta(\mathbf y_{a,s,i})$, and form the interpolation polynomials
\[
P_{s,i}(x)=\sum_{b=1}^E(\mathbf C_b)_{s,i}x^{E-b},\quad
P_{s,i}(\alpha_a)=\vartheta_{a,s,i},
\]
where $\mathbf C_b\in\mathbb R^{M\times p}$ are the only label-dependent coefficients. Each storage pair first multiplies $\zeta_t$ by $\chi_t$ through Lemma~\ref{lem:delta-pointwise}, then adds $(\mathbf C_b)_{s,i}$. For $d\ge4$, let $\mathbf J:\mathbb R^M\to\mathbb R^d$ embed into the first $M$ coordinates. The addition uses full keys $\mathbf J\mathbf C_b\mathbf u_t(i)$ and queries $\mathbf J\mathbf w(s)$ split into heads, with value $\mathbf e$ and gate $1$ in each head; their scalar outputs are summed into coordinate $1$. For $d=2,3$, $p=M=1$, and the addition is pointwise. The next $m_{\mathrm{rec}}$ layers apply $F$ to the program coordinate, followed by one layer rescaling it by $\delta_{\mathrm{in}}^{-2}$.

For $T\ge2K$, decoding stage $k\in[K]$ uses head $1$ with key $\chi_t\mathbf e$, value $v_k(\chi_t)\mathbf e$, query $\mathbf e$, and gate $\zeta_t$. Its scalar state is
\[
\sigma_0=0,\quad
\sigma_t=(1-\zeta_t\chi_t^2)\sigma_{t-1}
+\zeta_t\chi_tv_k(\chi_t).
\]
Add $R\sigma_t$ to the code coordinate, then apply two pointwise layers implementing $\Psi_{A_k}$ on the program coordinate. For $T<2K$, use head $1$ with key $\mathbf e$, value $\zeta_t\mathbf e$, query $(3-4\zeta_t)\mathbf e$, and gate $\chi_t$, followed by $G_A$ on the program coordinate and an identity layer. Unused head outputs are zero. Each decoding stage uses three layers.

We verify this fixed construction. The disjoint address intervals and selectors distinguish $a,s,i$. Different requests give distinct polynomial coefficient programs, and hence distinct inverse-branch programs, when $T\ge2K$; when $T<2K$, the values $g_A^{\circ j}(0)$ are distinct. Thus $|\mathcal A|=EpMB$. In the addition layers for $d\ge4$, keys vanish after position $1$, preserving the states, and summing head outputs gives $(\mathbf C_b)_{s,i}$. The pointwise additions give the same recursion for $d=2,3$. Consequently, the storage coordinate equals $P_{s,i}(\xi_t(a,j))$. Interpolation and the double zeros of $Q$ yield
\[
\zeta_t^{\ell_0}=\vartheta_{a,s,i}+O(\delta_{\mathrm{in}}),\quad
\chi_t^{\ell_0}=\tau_t(j)+O(\delta_{\mathrm{in}}),
\]
uniformly over all inputs and code assignments. In the ideal long-sequence recurrence, replace $\chi_t^2$ and $\chi_tv_k(\chi_t)$ by $\mu_{t,k}$ and $\mu_{t,k}c_t(j)$. Previous stages have finished on $I_k$, so the incoming code is constant there. Lemma~\ref{lem:delta-polynomial} evaluates $P_{\delta_k(j)}$, and residual addition advances the code by $\delta_k(j)$ iterates. Their sum is $j$, so the final ideal value is $F^{\circ j}(\vartheta_{a,s,i})$. For short sequences, the ideal gate $\mathbf1\{k\le j\}$ applies $F$ exactly $j$ times.

Let $e_k$ be the maximum actual-to-ideal code error after stage $k$, over all inputs in $\mathcal A$, positions, and code assignments. The predetermined scales give $e_0\le\rho_0$ and coefficient errors below $\rho_0$. The perturbation estimates imply $e_k\le\Lambda(e_{k-1}+\rho_0)$ whenever $e_{k-1}\le1$. Induction maintains $e_k\le(2\Lambda)^k\rho_0\le\Gamma/4<1$ and gives
\begin{equation}
\label{eq:decoded-value}
\left|\zeta_T^L(\mathbf X_{a,s,i,j})-F^{\circ j}(\vartheta_{a,s,i})\right|\le\Gamma/4.
\end{equation}
Eq.~\eqref{eq:decoded-value} preserves every prescribed strict sign, so $\mathcal A$ is shattered. Since $pM\ge d^2/256$, $E,K\ge L/16$, $B\ge(L/48)\log(2+T/L)$, and $W\le11Ld^2$, the lower-bound constant is $1/2162688$, uniformly over head dimensions.

For scalar width $d=r=H=1$, we use the storage result in Eq.~\eqref{eq:scalar-width:storage}. For each positive integer $E$, it supplies fixed addresses $\alpha_a\in(0,1)$, nonzero numbers $d_a=(F^{\circ E})'(\alpha_a)$ for $a\in[E]$, and positive constants $\nu_{\max},\rho_{\mathrm{inv}},C_{\mathrm{st}}$. For any separation scale $q_{\mathrm{st}}\in(0,1]$ and input scale $0<\nu\le\nu_{\max}$ with $\nu q_{\mathrm{st}}\le\rho_{\mathrm{inv}}$, a family of $E+1$ pointwise layers indexed by $\mathbf w=(w_1,\ldots,w_E)^\top\in[0,1]^E$ maps
\[
x_{a,t}^{\mathrm{in}}=\alpha_a+\frac{\nu}{d_a}(\tau_t+q_{\mathrm{st}}c_t)
\quad\longmapsto\quad
z_{a,t}^{\mathrm{store}}=\tau_t+q_{\mathrm{st}}(w_a+c_t)+e_{a,t},
\quad |e_{a,t}|\le C_{\mathrm{st}}\nu,
\]
uniformly over $\mathbf w\in[0,1]^E$, $\tau_t\in[0,1]$, and $c_t\in[-1,1]$. The inputs lie in disjoint address intervals contained in $(0,1)$. This supplies $N=E$ independent codes; only the parameters of the storage block depend on $\mathbf w$.

Assume $L\ge40$ and set $K=\lfloor L/8\rfloor$. If $T\le4K$, take $E=B=\lfloor(L-11)/9\rfloor$ and instantiate the storage result with this $E$. Fix $\mathcal C_B$, $\Gamma=\Gamma_B$, and
\[
D_{\mathrm{ph}}=8B+10,\quad
q_{\mathrm{st}}=\pi2^{-12B-14},\quad
\tau_j=\sin^2(\pi2^{-4B-5-j}),\quad j\in[B].
\]
Choose $\nu$ by Eq.~\eqref{eq:scalar-width:phase-parameter-choice}. This meets the storage conditions, keeps the actual and ideal decoder inputs in $[0,1]$, and limits the storage error after $D_{\mathrm{ph}}$ iterations to at most $\Gamma/8$. Fix $x_{a,j,t}=\alpha_a+\nu\tau_j/d_a$ at every position, readout coefficient $1$, and bias $-1/2$. For arbitrary labels $y_{a,j}\in\{0,1\}$, $a\in[E]$, $j\in[B]$, select their codes $\vartheta_a\in\mathcal C_B$ and store $w_a=\arcsin\sqrt{\vartheta_a}\in(0,1)$. Follow the storage block by $D_{\mathrm{ph}}$ pointwise $F$ layers and pad the remaining layers by identities.

To verify the scalar short-sequence construction, use $F^{\circ j}(\sin^2u)=\sin^2(2^ju)$ for real $u$. The fixed programs and separation scale convert the stored angles into the requested iterates: Eq.~\eqref{eq:scalar-width:phase} bounds the ideal decoding error by $\Gamma/4$. Together with the storage budget, this bounds the final error from $F^{\circ j}(\vartheta_a)$ by $\Gamma/2$, preserving all labels. Distinct programs and disjoint address intervals give $EB=B^2$ distinct inputs. Since $E+1+D_{\mathrm{ph}}=9B+11\le L$, at least $L^2/324$ inputs are shattered.

If $T\ge4K+1$, set $E=K$, $n=\lfloor(T-1)/K\rfloor$, $b_\ast=\lfloor\log n\rfloor-1$, $B=Kb_\ast$, and $B_{\mathrm{tot}}=K+B$; then $n\ge4$ and $Kn<T$. Instantiate the storage result with this $E$. Fix the subcodebook of $\mathcal C_{B_{\mathrm{tot}}}$ with $K$ initial zero labels, and let $\Gamma>0$ be its minimum threshold separation over iterates $K+1,\ldots,K+B$. For $j\in[B]$, $k\in[K]$, set
\[
\delta_k(j)=1+\min\{b_\ast,\max\{0,j-(k-1)b_\ast\}\},\quad
I_k=\{(k-1)n+1,\ldots,kn\}.
\]
For $u\in[b_\ast+1]$, fix an ordering $r_{u,1},\ldots,r_{u,2^u}$ of the distinct roots of $F^{\circ u}(z)-z$ in $[0,1)$. Let $\mathcal A_k(j)$ consist of the first $2^{\delta_k(j)}\le n$ positions of $I_k$. Set $c_{(k-1)n+v}(j)=1/4-r_{\delta_k(j),v}$ on these positions and $c_t(j)=0$ elsewhere. Choose the positive scales $\epsilon,\epsilon_k,\nu$ and constants $A_k\ge16$ by Eq.~\eqref{eq:scalar-width:parameter-choice}; in particular,
\[
\epsilon_k=\epsilon^{4^{1-k}},\quad
A_k=\frac12\epsilon_k^{-3/4},\quad
\nu=\epsilon^2.
\]
These scales meet the storage conditions with $q_{\mathrm{st}}=\epsilon$ and are chosen for a final decoding error at most $\Gamma/4$, uniformly over the subcodebook. Set $\tau_t(j)=\phi_{A_1}\circ\cdots\circ\phi_{A_{k-1}}(1)$ on $\mathcal A_k(j)$ and zero elsewhere. Fix inputs $x_{a,j,t}=\alpha_a+\nu(\tau_t(j)+\epsilon c_t(j))/d_a$, readout coefficient $\epsilon_K^{-1}$, and bias $-1/2$.

For arbitrary labels $y_{a,j}\in\{0,1\}$, $a\in[E]$, $j\in[B]$, store $w_a=\vartheta_a$, where $\vartheta_a$ encodes $(0,\ldots,0,y_{a,1},\ldots,y_{a,B})$ in the fixed subcodebook. At stage $k$, use the incoming scalar $z$ as key and value, query $1$, gate $4(z-1)/\epsilon_k$, and output coefficient $\epsilon_k/4$, followed by the shift $z\mapsto z-\epsilon_k/4$. For $k<K$, two further pointwise layers implement $\Psi_{A_k}$; pad the last stage to four layers. Pad all layers after depth $E+1+4K$ by identities.

For the scalar long-sequence construction, the ideal state multipliers evaluate
\[
\prod_{v=1}^{2^u}\bigl(1-4(z+1/4-r_{u,v})\bigr)
=-4\bigl(F^{\circ u}(z)-z\bigr).
\]
The residual correction therefore advances the code by $\delta_k(j)$ iterates on block $k$. The fixed scalar programs select these blocks, while the scale hierarchy transfers the code between stages and suppresses processed positions. Since $\sum_{k=1}^K\delta_k(j)=K+j$ and the final position lies after all blocks, the ideal final value is $F^{\circ(K+j)}(\vartheta_a)$. The uniform perturbation estimate gives
\[
\left|\frac{z_T^{\mathrm{out}}}{\epsilon_K}-F^{\circ(K+j)}(\vartheta_a)\right|\le\Gamma/4,
\]
where $z_T^{\mathrm{out}}$ is the final scalar representation. The fixed inputs are admissible and distinct, and the readout preserves the requested labels. Thus $EB=K^2b_\ast$ inputs are shattered within $E+1+4K\le L$ layers. The zero prefix accounts for the compulsory first iterate at each stage without restricting the requested labels. Together, the two scalar regimes give constant $1/11264$ for $L\ge40$.

For bounded depths, Eq.~\eqref{eq:lower:single-layer-bound} gives $\operatorname{VCdim}(\mathcal H_{1,d,r,T})\ge(d^2/1024)\log(2+T)$ for $d\ge2$, uniformly over $r$. Its vector-head construction uses the squared key--query overlap as a polynomial variable through Lemma~\ref{lem:delta-projections}. For $d=1$, Eq.~\eqref{eq:scalar-width:single} gives $\operatorname{VCdim}(\mathcal H_{1,1,1,T})\ge(1/3)\log(2+T)$. Identity padding, $W\le11Ld^2$, and $L\le7$ in the first case or $L\le39$ in the second give constants $1/551936$ and $1/50193$, respectively. Each case therefore admits the common constant $2^{-22}$, completing Theorem~\ref{thm:lower}.

\section{Discussion and Open Problems}
\label{sec:discussion}

In this section, we discuss the implications of the matching bounds and the assumptions that remain to be relaxed. Theorems~\ref{thm:upper} and~\ref{thm:lower} establish
\[
\operatorname{VCdim}(\mathcal H_{L,d,r,T})
=
\Theta\left(
WL\log\left(2+\frac TL\right)
\right)
\]
for all positive integers $L,T,d,r$ with $r\mid d$, with absolute implicit constants. The result covers scalar width and increasing width with a fixed number of heads, including $r=d$. Depth contributes beyond the parameter count: the capacity is $\Theta(WL)$ when $T\le L$, including $T=1$. For fixed $L,d,r$, increasing sequence length contributes logarithmically.

By comparison, \cite{yang2026tight}[COLT 2026] obtain an upper bound $O(WL\log(TW))$ and lower-bound constructions attaining $\Omega(WL\log(TW/L))$ for hard-attention Transformers with ReLU feed-forward layers. Both results share the polynomial factor $WL$, differing only in logarithmic terms. Our upper and lower bounds match up to absolute constants, uniformly over widths and head dimensions. Thus, fixed-size recurrent delta memory supports the same polynomial dependence on parameter count and depth, up to logarithmic factors.

One open direction concerns changes to the attention mechanism. Sigmoid gates make the score nonpolynomial in the parameters, so the present degree argument does not apply directly. Query or key normalization also changes the parameter dependence, while strictly unit-length keys exclude the zero keys used to preserve states in our construction. Sharp bounds for these variants require suitable counting arguments and compatible lower-bound constructions. Our results leave open whether the dependence on $L$ and $T$ persists.

Another direction concerns parameter precision and magnitude. Let $b_{\mathrm{par}}$ be a positive integer and restrict each parameter to a prescribed set of at most $2^{b_{\mathrm{par}}}$ real values. The resulting class contains at most $2^{b_{\mathrm{par}}W}$ classifiers and has VC dimension at most $b_{\mathrm{par}}W$. Matching the unrestricted capacity therefore requires $b_{\mathrm{par}}=\Omega(L\log(2+T/L))$. This necessary condition does not establish sufficiency for a prescribed quantization grid. Our construction uses unrestricted real coefficients and scaling; matching bounds under explicit precision or norm constraints remain to be established.

\bibliography{references}

\appendix

\section{Notation}
\label{app:notation}

In this appendix, we collect the notation used in the model,
the capacity bounds, and their proofs in Table~\ref{tab:notation}.
Symbols with different local meanings are listed separately,
with their locations identifying the relevant definitions.
Vectors and matrices retain the bold notation used in the text.

\begingroup
\small
\setlength{\tabcolsep}{4pt}
\renewcommand{\arraystretch}{1.16}
\setlength{\LTleft}{0pt}
\setlength{\LTright}{0pt}

\begin{longtable}{@{}
  >{\raggedright\arraybackslash}p{0.23\textwidth}
  >{\raggedright\arraybackslash}p{\dimexpr0.60\textwidth-4\tabcolsep\relax}
  >{\raggedright\arraybackslash}p{0.17\textwidth}
  @{}}
\caption{Symbols and variables used throughout the paper.}
\label{tab:notation}\\
\toprule
Symbol & Definition or meaning & Location \\
\midrule
\endfirsthead

\caption[]{Symbols and variables used throughout the paper (continued).}\\
\toprule
Symbol & Definition or meaning & Location \\
\midrule
\endhead

\midrule
\multicolumn{3}{r@{}}{\footnotesize Continued on the next page.}\\
\endfoot

\bottomrule
\endlastfoot

\multicolumn{3}{@{}l}{\textbf{General notation}}\\*
\addlinespace[2pt]
$[u]$ & The index set $\{1,\ldots,u\}$ for a positive integer $u$. & Section~\ref{sec:lower}; Appendix~\ref{app:lower} \\
$\mathbf e_i^{(u)}$ & The $i$th standard basis vector of $\mathbb R^u$, for $i\in[u]$. & Section~\ref{sec:lower}; Appendix~\ref{app:lower} \\
$\mathbf I_u$, $\mathbf0_u$ & The identity matrix of order $u$ and the zero vector of dimension $u$; $\mathbf0_0$ is an empty block. & Appendix~\ref{app:lower} \\
$\mathbf0_{r\times r}$ & The zero matrix in $\mathbb R^{r\times r}$. & Section~\ref{sec:model} \\
$\top$, $\operatorname{concat}$ & Transposition; concatenation of the head outputs into a column vector. & Section~\ref{sec:model} \\
$\mathbf1\{\cdot\}$ & The indicator, equal to one when its condition holds and zero otherwise. & Section~\ref{sec:model} \\
$\log$, $\ln$, $e$ & The base-two logarithm, natural logarithm, and number $e=\exp(1)$, respectively. & Section~\ref{sec:model}; Section~\ref{sec:upper}; Appendix~\ref{app:upper} \\
$\lfloor x\rfloor$, $\lceil x\rceil$ & The floor and ceiling of a real number $x$. & Section~\ref{sec:lower}; Appendix~\ref{app:lower} \\
$F^{\circ j}$ & The $j$-fold composition of $F$; $F^{\circ0}$ is the identity. Empty compositions are identity maps. & Section~\ref{sec:lower}; Eq.~\eqref{eq:lower:logistic-identities} \\
$\operatorname{sgn}$ & The scalar sign function, with values in $\{-1,0,1\}$. & Lemma~\ref{lem:sign-patterns} \\
$|A|$, $\deg P$ & The cardinality of a finite set $A$ and the degree of a univariate polynomial $P$, respectively. & Definition~\ref{def:vc}; Lemma~\ref{lem:delta-polynomial} \\
$\|\cdot\|$, $\|\cdot\|_1$, $\|\cdot\|_\infty$ & The Euclidean, sum, and maximum norms of a vector, respectively. & Appendix~\ref{app:lower:single}; Lemma~\ref{lem:lower:scalar-storage} \\
$\|\cdot\|_{\infty\to\infty}$ & The matrix norm induced by the vector maximum norm. & Lemma~\ref{lem:lower:scalar-storage} \\
$D\Phi$, $D\mathbf b$, $\nabla_{\mathbf b}$ & Jacobians of the indicated maps and the gradient with respect to the entries of $\mathbf b$. & Lemma~\ref{lem:lower:scalar-storage} \\
$O$, $\Omega$, $\Theta$ & Asymptotic upper, lower, and two-sided bounds; a subscript $r$ permits the constants to depend on $r$. & Section~\ref{sec:introduction} \\
$x,z,u,v$ & Real scalar arguments or local scalar values; additional assignments are specified in each construction. & Section~\ref{sec:lower}; Appendix~\ref{app:lower} \\

\addlinespace
\multicolumn{3}{@{}l}{\textbf{Architecture and classification}}\\*
\addlinespace[2pt]
$L$, $T$ & Positive integer number of layers and sequence length, respectively. & Section~\ref{sec:model} \\
$d$, $r$, $H$ & Model width, head dimension, and number of heads; $r\mid d$ and $H=d/r$. & Section~\ref{sec:model} \\
$\ell$, $t$, $j$ & Layer, position, and head indices, respectively, in the model definition. A head is also indexed by $h$ in the lower-bound proofs. & Section~\ref{sec:model}; Appendix~\ref{app:lower} \\
$X$, $\mathbf x_t$ & An input sequence $X=(\mathbf x_1,\ldots,\mathbf x_T)$ and its token $\mathbf x_t\in[-1,1]^d$. & Section~\ref{sec:model} \\
$\mathcal X_{T,d}$ & The sequence domain $([-1,1]^d)^T$. & Section~\ref{sec:model} \\
$\mathbf z_t^\ell$ & The representation at position $t$ after layer $\ell$, with $\mathbf z_t^0=\mathbf x_t$. & Section~\ref{sec:model} \\
$\mathbf Q_\ell$, $\mathbf K_\ell$, $\mathbf V_\ell$ & Trainable query, key, and value matrices in $\mathbb R^{d\times d}$. & Section~\ref{sec:model} \\
$\mathbf B_\ell$ & The trainable gate matrix in $\mathbb R^{H\times d}$. & Section~\ref{sec:model} \\
$\mathbf b_{Q,\ell}$, $\mathbf b_{K,\ell}$, $\mathbf b_{V,\ell}$ & Trainable query, key, and value bias vectors in $\mathbb R^d$. & Section~\ref{sec:model} \\
$\mathbf b_{\beta,\ell}$ & The trainable gate bias vector in $\mathbb R^H$. & Section~\ref{sec:model} \\
$\mathbf q_t^\ell$, $\mathbf k_t^\ell$, $\mathbf v_t^\ell$ & The full query, key, and value vectors in $\mathbb R^d$ at layer $\ell$ and position $t$. & Section~\ref{sec:model} \\
$\boldsymbol\beta_t^\ell$ & The full gate vector $\mathbf B_\ell\mathbf z_t^{\ell-1}+\mathbf b_{\beta,\ell}\in\mathbb R^H$. & Section~\ref{sec:model} \\
$\mathbf q_t^{\ell,j}$, $\mathbf k_t^{\ell,j}$, $\mathbf v_t^{\ell,j}$ & The dimension-$r$ query, key, and value blocks for head $j$. & Section~\ref{sec:model} \\
$\beta_t^{\ell,j}$ & The $j$th scalar entry of $\boldsymbol\beta_t^\ell$. & Section~\ref{sec:model} \\
$\mathbf S_t^{\ell,j}$ & The memory state in $\mathbb R^{r\times r}$ after position $t$, initialized by $\mathbf S_0^{\ell,j}=\mathbf0_{r\times r}$. & Section~\ref{sec:model} \\
$\mathbf o_t^{\ell,j}$ & The head output $\mathbf S_t^{\ell,j}\mathbf q_t^{\ell,j}\in\mathbb R^r$, which reads the updated state. & Section~\ref{sec:model} \\
$\mathbf O_\ell$ & The trainable output matrix in $\mathbb R^{d\times d}$ used before the residual addition. & Section~\ref{sec:model} \\
$\mathbf a$, $b$ & The final trainable readout vector in $\mathbb R^d$ and scalar readout bias. & Section~\ref{sec:model} \\
$W$ & The full parameter count $L[3d(d+1)+H(d+1)+d^2]+d+1$. & Eq.~\eqref{eq:parameter-count} \\
$\boldsymbol\theta$ & The vector of all $W$ trainable scalar coefficients, in $\mathbb R^W$. & Section~\ref{sec:model} \\
$f_{\boldsymbol\theta}(X)$ & The final score $\mathbf a^\top\mathbf z_T^L+b$. & Section~\ref{sec:model} \\
$h_{\boldsymbol\theta}(X)$ & The prediction $\mathbf1\{f_{\boldsymbol\theta}(X)\ge0\}$. & Section~\ref{sec:model} \\
$\mathcal H_{L,d,r,T}$ & The class $\{h_{\boldsymbol\theta}:\boldsymbol\theta\in\mathbb R^W\}$ for the stated architecture. & Section~\ref{sec:model} \\
$\mathcal G$, $g$ & A nonempty binary function class on $\mathcal X_{T,d}$ and one of its members. & Definition~\ref{def:vc} \\
$A$, $m$, $X_i$ & A fixed set $A=\{X_1,\ldots,X_m\}$ of $m$ distinct sequences and its $i$th element. & Definition~\ref{def:vc}; Section~\ref{sec:upper} \\
$\mathbf y$, $y_i$ & A binary label vector and its $i$th entry. The label indices vary with the indexed shattered set. & Definition~\ref{def:vc}; Section~\ref{sec:lower} \\
$\operatorname{VCdim}(\mathcal G)$ & The supremum of the cardinalities of finite sets shattered by $\mathcal G$. & Definition~\ref{def:vc} \\
$c$, $C$ & Absolute constants in the main lower and upper bounds; one may take $c=2^{-22}$. Later local uses of $C$ are listed separately. & Theorems~\ref{thm:main}, \ref{thm:upper}, and~\ref{thm:lower} \\
$b_{\mathrm{par}}$ & A positive integer precision budget: each parameter is restricted to a prescribed set of at most $2^{b_{\mathrm{par}}}$ values. & Section~\ref{sec:discussion} \\

\addlinespace
\multicolumn{3}{@{}l}{\textbf{Upper-bound notation}}\\*
\addlinespace[2pt]
$\deg_{\boldsymbol\theta}$ & Total degree in the parameter entries; for a vector or matrix, the maximum entry degree. The zero polynomial is assigned degree zero. & Section~\ref{sec:upper}; Appendix~\ref{app:upper} \\
$\delta_{\ell,t}$ & The shifted representation degree $1+\deg_{\boldsymbol\theta}\mathbf z_t^\ell$. & Lemma~\ref{lem:causal-degree} \\
$D_{L,T}$ & The uniform score-degree bound $6^L\binom{T+L-1}{L}$. & Lemma~\ref{lem:causal-degree} \\
$\sigma_{\ell,t}$ & The state-degree quantity $\max_{1\le j\le H}\deg_{\boldsymbol\theta}\mathbf S_t^{\ell,j}$. & Appendix~\ref{app:upper} \\
$n$, $m$, $D$ & In polynomial sign counting: the number of real variables, number of polynomials, and common degree bound, with $m>n$. Applied with $n=W$ and $D=D_{L,T}$. & Lemma~\ref{lem:sign-patterns} \\
$\mathbf u$ & The variable vector in $\mathbb R^n$ in the sign-counting lemma. & Lemma~\ref{lem:sign-patterns} \\
$p_i$ & The $i$th polynomial in sign counting; for a fixed dataset, $p_i(\boldsymbol\theta)=f_{\boldsymbol\theta}(X_i)$. & Section~\ref{sec:upper}; Appendix~\ref{app:upper} \\
$p$, $q$ & Arbitrary scalar polynomials in the elementary degree inequalities. & Appendix~\ref{app:upper} \\
$\rho_{\mathrm{VC}}$ & The ratio $m/W$ in the upper-bound calculation. & Appendix~\ref{app:upper} \\
$\varphi(u)$ & The auxiliary function $u/2-\log u$ used to solve the sign-counting inequality. & Appendix~\ref{app:upper} \\

\addlinespace
\multicolumn{3}{@{}l}{\textbf{Binary coding and basic Delta identities}}\\*
\addlinespace[2pt]
$F$ & The quadratic map $F(z)=4z(1-z)$ for $z\in\mathbb R$. & Section~\ref{sec:introduction}; Section~\ref{sec:lower}; Appendix~\ref{app:lower} \\
$B$, $\mathbf y$ & A positive integer word length and a binary word $\mathbf y=(y_1,\ldots,y_B)^\top$. & Lemma~\ref{lem:binary-encoding} \\
$\vartheta(\mathbf y)$ & The scalar code in $(0,1/2)$ whose first $B$ iterates have the signs prescribed by $\mathbf y$. & Lemma~\ref{lem:binary-encoding} \\
$j$ & A requested bit index in $[B]$, rather than a head index, in the decoding constructions. & Section~\ref{sec:lower} \\
$g_b(u)$ & The inverse branch $(1+(2b-1)\sqrt{1-u})/2$, for $u\in(0,1)$ and branch index $b\in\{0,1\}$. & Lemma~\ref{lem:binary-encoding} \\
$v_j$ & Backward coding values: $v_{B+1}=1/2$ and $v_j=g_{y_j}(v_{j+1})$, with $\vartheta(\mathbf y)=g_0(v_1)$. & Lemma~\ref{lem:binary-encoding} \\
$\eta_j^{\mathrm{end}}$ & The endpoint separation $\min\{v_j,1-v_j\}$ for $j\in[B+1]$, used in the code-margin estimate. & Lemma~\ref{lem:binary-encoding} \\
$\Gamma$ & The minimum distance of the decoded codebook values from $1/2$; for $B$ bits, $\Gamma\ge2^{-B-1}>0$. The prefixed scalar codebook uses $B_{\mathrm{tot}}=K+B$ bits. & Eq.~\eqref{eq:lower:code-margin}; Appendix~\ref{app:lower:scalar} \\
$\mathbf e$, $\mathbf e_{\mathrm{out}}$ & The vectors $\mathbf e_1^{(r)}$ and $\mathbf e_1^{(d)}$, respectively. & Appendix~\ref{app:lower} \\
$\kappa_t$, $v_t$, $q_t$ & Scalar coefficients specifying $\mathbf k_t=\kappa_t\mathbf e$, $\mathbf v_t=v_t\mathbf e$, and $\mathbf q_t=q_t\mathbf e$ in one head. & Eq.~\eqref{eq:scalar-delta-head} \\
$\sigma_t$ & The scalar state coefficient in $\mathbf S_t=\sigma_t\mathbf e\mathbf e^\top$; it obeys $(1-\beta_t\kappa_t^2)\sigma_{t-1}+\beta_tv_t\kappa_t$. & Eq.~\eqref{eq:scalar-delta-head} \\
$v$, $q$ & Affine scalar functions of an incoming vector, whose product is added to one coordinate by a pointwise Delta layer. & Lemma~\ref{lem:delta-pointwise} \\
$\mathbf z_t$, $\mathbf z_t^+$ & The incoming and outgoing representation vectors of one layer when its layer index is suppressed. & Lemma~\ref{lem:delta-pointwise} \\
$A$, $C$, $\delta_{\mathrm{in}}$ & Real constants $A,C$ and a positive scalar $\delta_{\mathrm{in}}$ in the pointwise operation table. & Appendix~\ref{app:lower:aux} \\
$P$, $p_q$ & A polynomial $P(z)=\sum_{q=1}^np_qz^q$ of degree at most $n$ with $P(0)=0$, and its monomial coefficients. & Lemma~\ref{lem:delta-polynomial} \\
$a_t^{(n)}(P)$ & Polynomial-evaluation coefficients, equal to $(-1)^{n-t}\sum_{q=n-t+1}^np_q\binom{q-1}{n-t}$, for $t\in[n]$. & Eq.~\eqref{eq:horner-coefficients} \\
$\sigma_t(z)$ & The polynomial recurrence with $\sigma_0(z)=0$ and $\sigma_t(z)=(1-z)\sigma_{t-1}(z)+za_t^{(n)}(P)$; its final value is $P(z)$. & Lemma~\ref{lem:delta-polynomial} \\

$A_{\mathrm{rec}}$, $S$, $u$, $v$ & Amplification, ideal-state, coefficient-error, and additive-error bounds in the scalar recurrence comparison. & Lemma~\ref{lem:lower:recurrence-comparison} \\
$s_t$, $\bar s_t$, $d_t$ & Actual and ideal comparison states and their difference $d_t=|s_t-\bar s_t|$. & Lemma~\ref{lem:lower:recurrence-comparison} \\
$u_{t,b}$ & The target program value $1-\varepsilon_b/2+\varepsilon_bc_t/2$ in block $b$. & Appendix~\ref{app:lower:aux} \\
$\mathscr L_k$ & Program derivative bound $102A_k$ for long sequences and $6(A+1)$ for short sequences. & Appendix~\ref{app:lower:multilayer} \\

\addlinespace
\multicolumn{3}{@{}l}{\textbf{Storage and program recovery for $d\ge2$}}\\*
\addlinespace[2pt]
$p$, $M$ & Numbers of column and row selectors, respectively; $p=M=\max\{1,\lfloor d/8\rfloor\}$. & Appendix~\ref{app:lower:storage} \\
$a$, $s$, $i$ & Address, row-selector, and column-selector indices in $[E]$, $[M]$, and $[p]$, respectively. & Appendix~\ref{app:lower:storage} \\
$E$, $K$ & The number of interpolation addresses and decoding stages; $E=K=\lfloor L/8\rfloor$ for $L\ge8$. & Appendix~\ref{app:lower:multilayer} \\
$N$ & The number of independent codes, $N=EpM$ in this construction. & Section~\ref{sec:lower} \\
$m_{\mathrm{rec}}$ & The number $\lceil\log(E+1)\rceil+1$ of pointwise $F$ iterations used for program recovery. & Appendix~\ref{app:lower:storage} \\
$\alpha_a$ & For $d\ge2$, the interpolation address $\sin^2(\pi a/2^{m_{\mathrm{rec}}})$. & Appendix~\ref{app:lower:storage} \\
$Q$, $D_{\mathrm{rec}}$, $q_\nu$ & The recovery polynomial $Q=F^{\circ m_{\mathrm{rec}}}$, its degree $D_{\mathrm{rec}}=2^{m_{\mathrm{rec}}}$, and coefficients $Q(x)=\sum_{\nu=0}^{D_{\mathrm{rec}}}q_\nu x^\nu$. & Appendix~\ref{app:lower:storage} \\
$\operatorname{ang}(x)$ & The change of variables $\arcsin\sqrt{x}$, used on $(0,1)$ when differentiating. & Appendix~\ref{app:lower} \\
$\gamma_a$, $\gamma_{\min}$ & The positive coefficient $Q''(\alpha_a)/2=4^{m_{\mathrm{rec}}-1}/[\alpha_a(1-\alpha_a)]$ and its minimum over $a\in[E]$. & Appendix~\ref{app:lower:storage} \\
$b_{a,u}$ & Taylor coefficients $\sum_{\nu=u}^{D_{\mathrm{rec}}}q_\nu\binom{\nu}{u}\alpha_a^{\nu-u}$ in $Q(\alpha_a+h)=\sum_{u=0}^{D_{\mathrm{rec}}}b_{a,u}h^u$. & Appendix~\ref{app:lower:storage} \\
$g_\alpha$ & The minimum of $1-\alpha_E$ and the adjacent address gaps $\alpha_{a+1}-\alpha_a$. & Appendix~\ref{app:lower:storage} \\
$\delta_{\mathrm{dom}}$ & The input-domain scale bound $g_\alpha\sqrt{\gamma_{\min}}/4$. & Appendix~\ref{app:lower:storage} \\
$\vartheta_{a,s,i}$ & Independently stored values at address $a$ for selector pair $(s,i)$, chosen from the binary codebook in $(0,1/2)$ when labels are assigned. & Appendix~\ref{app:lower:storage} \\
$L_a(x)$ & The Lagrange basis polynomial $\prod_{b\ne a}(x-\alpha_b)/(\alpha_a-\alpha_b)$, with the product over $b\in[E]$. & Appendix~\ref{app:lower:storage} \\
$P_{s,i}$ & The interpolating polynomial $\sum_{a=1}^E\vartheta_{a,s,i}L_a$ for selector pair $(s,i)$. & Appendix~\ref{app:lower:storage} \\
$\mathbf C_b$ & Coefficient matrices in $P_{s,i}(x)=\sum_{b=1}^E(\mathbf C_b)_{s,i}x^{E-b}$. & Appendix~\ref{app:lower:storage} \\
$M_P$ & The derivative bound $1+\sum_{a=1}^E\max_{x\in[0,1]}|L_a\prime(x)|$. & Appendix~\ref{app:lower:storage} \\
$C_P$ & The storage-error constant $M_P/\sqrt{\gamma_{\min}}$. & Appendix~\ref{app:lower:storage} \\
$C_Q$ & The recovery-error constant $1+\max_{a\in[E]}\gamma_a^{-3/2}\sum_{u=3}^{D_{\mathrm{rec}}}|b_{a,u}|$. & Appendix~\ref{app:lower:storage} \\
$\delta_{\mathrm{in}}$, $\xi_t$ & A positive input perturbation scale and the perturbed address $\xi_t=\alpha_a+\delta_{\mathrm{in}}\sqrt{\tau_t(j)/\gamma_a}$. & Appendix~\ref{app:lower:storage} \\
$h$, $\xi_t$ & In recovery estimates, $h=\delta_{\mathrm{in}}\sqrt{\tau_t/\gamma_a}$ and $\xi_t=\alpha_a+h$. & Appendix~\ref{app:lower:storage} \\
$\mathbf u_t$, $\mathbf w$ & The selectors $\mathbf1\{t=1\}\mathbf e_i^{(p)}$ and $\mathbf e_s^{(M)}$ used for storage. & Appendix~\ref{app:lower:storage} \\
$\mathbf J$ & The embedding $[\mathbf e_1^{(d)}\ \cdots\ \mathbf e_M^{(d)}]\in\mathbb R^{d\times M}$. & Appendix~\ref{app:lower:storage} \\
$\mathbf R_h$ & The head restriction map $\mathbb R^d\to\mathbb R^r$ taking coordinates $(h-1)r+1,\ldots,hr$. & Appendix~\ref{app:lower} \\
$\mathbf g_h$, $\mathbf g$ & The vectors $\mathbf R_h^\top\mathbf e$ and $\sum_{h=1}^H\mathbf g_h$, used to collect first head coordinates. & Appendix~\ref{app:lower} \\
$\omega$ & A scalar output coefficient in $\mathbf O=\omega\mathbf e_j^{(d)}\mathbf g_h^\top$ or $\mathbf O=\omega\mathbf e_j^{(d)}\mathbf g^\top$. & Appendix~\ref{app:lower} \\
$\zeta_t^\ell$, $\chi_t^\ell$ & The first and second coordinates of $\mathbf z_t^\ell$, carrying the code and program, respectively. & Appendix~\ref{app:lower:storage} \\
$\ell_0$, $\ell_k$ & The completed storage depth $2E+m_{\mathrm{rec}}+1$ and completed stage depth $\ell_k=\ell_0+3k$. & Appendix~\ref{app:lower:storage}; Appendix~\ref{app:lower:multilayer} \\
$Z_t^k$, $H_t^k$ & The actual code and program coordinates $\zeta_t^{\ell_k}$ and $\chi_t^{\ell_k}$ after $k$ stages. & Appendix~\ref{app:lower:multilayer} \\
$X_{a,s,i,j}$, $\mathcal A$ & The fixed input for address $(a,s,i)$ and request $j$, and the collection of all $EpMB$ such inputs. & Appendix~\ref{app:lower:multilayer} \\

\addlinespace
\multicolumn{3}{@{}l}{\textbf{Decoding and error bounds for $d\ge2$}}\\*
\addlinespace[2pt]
$n$, $b_\ast$, $B$ & For $T\ge2K$, $n=\lfloor T/K\rfloor$ positions per block, $b_\ast=\lfloor\log n\rfloor$ additional iterates per block, and $B=Kb_\ast$ bits per code. & Appendix~\ref{app:lower:multilayer} \\
$J_k(j)$, $\delta_k(j)$ & The cumulative count $\min\{j,kb_\ast\}$ and increment $J_k(j)-J_{k-1}(j)$. & Appendix~\ref{app:lower:multilayer} \\
$z$ & The current ideal code $F^{\circ J_{k-1}(j)}(\vartheta)$ at the start of decoding block $k$. & Appendix~\ref{app:lower:multilayer} \\
$P_u$ & The residual polynomial $P_u(z)=F^{\circ u}(z)-z$ for an integer $0\le u\le b_\ast$, with $P_0=0$. & Appendix~\ref{app:lower:multilayer} \\
$R$ & A common scale at least one and at least the absolute value of every polynomial-program coefficient used in the relevant construction. & Appendix~\ref{app:lower:multilayer}; Appendix~\ref{app:lower:single}; Appendix~\ref{app:lower:scalar} \\
$I_k$, $\mu_{t,k}$ & The block $\{(k-1)n+1,\ldots,kn\}$ and its indicator $\mathbf1\{t\in I_k\}$. & Lemma~\ref{lem:delta-scalar-program}; Appendix~\ref{app:lower:multilayer} \\
$c_t(j)$ & Fixed program coefficients: $c_{(k-1)n+u}(j)=a_u^{(n)}(P_{\delta_k(j)})/R$, with zero values after $Kn$. & Appendix~\ref{app:lower:multilayer} \\
$\Psi_A$ & The quartic program map $\Psi_A(x)=Ax(2-x)(1-x)^2$, for $A\ge16$. & Eq.~\eqref{eq:lower:inverse-branch} \\
$\phi_A$ & The increasing inverse branch $[0,1]\to[0,1/A]$ of $\Psi_A$. & Eq.~\eqref{eq:lower:inverse-branch} \\
$A_k$ & Program-map coefficients at least $16$, chosen in reverse stage order to meet the prescribed tolerance. & Lemma~\ref{lem:delta-scalar-program}; Appendix~\ref{app:lower:aux} \\
$\varepsilon_k$ & The program-window scale $A_k^{-3/4}$. & Lemma~\ref{lem:delta-scalar-program} \\
$v_k(x)$ & The affine coefficient decoder $1+2(x-1)/\varepsilon_k$. & Lemma~\ref{lem:delta-scalar-program} \\
$\tau_t$, $\tau_t(j)$ & Initial scalar programs in $[0,1]$, depending on the requested coefficient sequence; they are fixed before labels are assigned. & Lemma~\ref{lem:delta-scalar-program}; Appendix~\ref{app:lower:multilayer} \\
$x_{t,k}$ & Ideal program values with $x_{t,1}=\tau_t$ and $x_{t,k+1}=\Psi_{A_k}(x_{t,k})$. & Lemma~\ref{lem:delta-scalar-program} \\
$\eta$, $\omega$ & A prescribed positive program tolerance and the auxiliary tolerance $\omega=\min\{1/4,\eta/4\}$. & Lemma~\ref{lem:delta-scalar-program}; Appendix~\ref{app:lower:aux} \\
$\overline Z_t^k$, $\overline\sigma_t^k$ & Ideal code and scalar state arrays obtained with the exact block masks and coefficient programs. & Appendix~\ref{app:lower:multilayer} \\
$w_u$ & The ideal state $\overline\sigma_{(k-1)n+u}^k$ within block $k$, with $w_0=0$. & Appendix~\ref{app:lower:multilayer} \\
$\sigma_t^k$ & The actual scalar head state in decoding stage $k$, initialized by $\sigma_0^k=0$. & Appendix~\ref{app:lower:multilayer} \\
$a_{t,k}$, $b_{t,k}$ & Effective coefficients $(H_t^{k-1})^2$ and $H_t^{k-1}v_k(H_t^{k-1})$ in the actual long-sequence state recurrence. & Appendix~\ref{app:lower:multilayer} \\
$U$, $A_0$ & The bounds $U=R+1$ and $A_0=2R+5$. & Appendix~\ref{app:lower:multilayer} \\
$C_0$ & The state-error coefficient $(4+2U)T A_0^{T-1}$. & Appendix~\ref{app:lower:multilayer} \\
$\Lambda$ & Error amplification: $1+RC_0$ for long sequences and $5+11\cdot2^{T+1}$ for short sequences. & Appendix~\ref{app:lower:multilayer} \\
$\rho_0$ & The state-coefficient tolerance $\Gamma/[4(2\Lambda)^K]$. & Appendix~\ref{app:lower:multilayer} \\
$C_\chi$ & Program-error amplification: $\prod_{k=1}^{K-1}102A_k$ for long sequences and $[6(A+1)]^{K-1}$ for short sequences. & Appendix~\ref{app:lower:multilayer} \\
$D_\chi$ & The long-sequence sensitivity bound $\max(\{4\}\cup\{11/\varepsilon_k:k\in[K]\})$; it is $1$ for short sequences. & Appendix~\ref{app:lower:multilayer} \\
$\Delta_k$ & The maximum program error $\max_t|H_t^{k-1}-x_{t,k}|$, in either sequence-length regime. & Appendix~\ref{app:lower:multilayer} \\
$e_k$, $d_t^k$ & The errors $\max_t|Z_t^k-\overline Z_t^k|$ and $|\sigma_t^k-\overline\sigma_t^k|$, respectively. & Appendix~\ref{app:lower:multilayer} \\
$B$, $A$ & For $T<2K$, the word length is $B=K$ and $A=\max\{16,2/\rho_0\}$. & Appendix~\ref{app:lower:multilayer} \\
$G_A$, $g_A$ & The map $G_A(x)=(A+1)x^2-Ax$ and its increasing inverse branch from $[0,1]$ into $[A/(A+1),1]$. & Appendix~\ref{app:lower:multilayer} \\
$D_A(u)$ & The discriminant square root $\sqrt{A^2+4(A+1)u}$; $g_A(u)=[A+D_A(u)]/[2(A+1)]$. & Appendix~\ref{app:lower:multilayer} \\
$x_{t,k}$, $\mu_k$ & For short sequences, $x_{t,1}=g_A^{\circ j}(0)$, $x_{t,k+1}=G_A(x_{t,k})$, and $\mu_k=\mathbf1\{k\le j\}$. & Appendix~\ref{app:lower:multilayer} \\

\addlinespace
\multicolumn{3}{@{}l}{\textbf{Single-layer constructions and alternating projections}}\\*
\addlinespace[2pt]
$\mathbf C$, $C_{s,i}$ & A matrix of independently assigned coefficients: $C_{s,i}=(1+2y_{s,i})/4$ for one-write shattering, or $C_{s,i}=\vartheta_{s,i}$ for scalar heads. & Appendix~\ref{app:lower:single} \\
$\vartheta_{s,i}$ & The independent scalar code storing the requested labels for selector pair $(s,i)$. & Appendix~\ref{app:lower:single} \\
$\mathbf u$, $\mathbf w_t$ & In scalar-head decoding, $\mathbf u=\mathbf e_i^{(p)}$ and $\mathbf w_t=(a_{t,j}^{\mathrm{sc}}/R)\mathbf e_s^{(M)}$. & Appendix~\ref{app:lower:single} \\
$B_0$, $P_j$ & The scalar-head word length $\lfloor\log T\rfloor$ and iterate polynomial $P_j=F^{\circ j}$. & Appendix~\ref{app:lower:single}; Appendix~\ref{app:lower:scalar} \\
$a_{t,j}^{\mathrm{sc}}$ & For scalar-head evaluation, $a_t^{(T)}(F^{\circ j})$. & Appendix~\ref{app:lower:single}; Appendix~\ref{app:lower:scalar} \\
$n$, $B_1$ & For vector heads, $n=\lfloor(T+1)/2\rfloor$ and $B_1=\lfloor\log(n-1)\rfloor$. & Appendix~\ref{app:lower:single} \\
$\varepsilon$ & The probe scale $1/(2M)$ for $d\ge5$ and $1/2$ for the bounded-width vector-head construction. & Appendix~\ref{app:lower:single} \\
$h_s$, $j_s$, $I_h$ & A distinct selected head-coordinate pair $(h_s,j_s)\in[H]\times[r-1]$ for each $s\in[M]$, and $I_h=\{s:h_s=h\}$. & Appendix~\ref{app:lower:single} \\
$\mathbf J_\ast$ & The embedding whose $s$th column is $\mathbf e_{(h_s-1)r+j_s}^{(d)}$. & Appendix~\ref{app:lower:single} \\
$\mathbf k_{h,i}$ & A unit key whose $j_s$th coordinate is $\sqrt{\varepsilon\vartheta_{s,i}}$ for $s\in I_h$, whose last coordinate is $\sqrt{1-\varepsilon\sum_{s\in I_h}\vartheta_{s,i}}$, and whose other coordinates are zero. & Appendix~\ref{app:lower:single} \\
$\mathbf A$ & The matrix in $\mathbb R^{d\times p}$ whose $i$th column concatenates $\mathbf k_{1,i},\ldots,\mathbf k_{H,i}$. & Appendix~\ref{app:lower:single} \\
$\mathbf U_t$, $\mathbf Y_t$, $c_t$ & Key selectors in $\mathbb R^p$, probe selectors in $\mathbb R^M$, and scalar write coefficients. At position $2u-1$ they equal $(\mathbf e_i^{(p)},\mathbf0_M,a_{u,j}^{\mathrm{odd}}/R)$; at intervening position $2u$ they equal $(\mathbf0_p,\mathbf e_s^{(M)},0)$. All are zero after position $2n-1$. & Appendix~\ref{app:lower:single} \\
$\mathbf k$, $\mathbf u_\ast$ & Unit key and probe vectors in $\mathbb R^r$ with $\rho=\mathbf k^\top\mathbf u_\ast\in(0,1)$. & Lemma~\ref{lem:delta-projections} \\
$\rho$, $\lambda$, $\boldsymbol\xi$ & The inner product $\rho$, its square $\lambda=\rho^2$, and vector $\boldsymbol\xi=\mathbf k-\rho\mathbf u_\ast$. In the construction, $\lambda=\varepsilon\vartheta_{s,i}$. & Lemma~\ref{lem:delta-projections}; Appendix~\ref{app:lower:single} \\
$\mathbf P_{\mathbf k}$, $\mathbf P_\ast$ & The projections $\mathbf I_r-\mathbf k\mathbf k^\top$ and $\mathbf I_r-\mathbf u_\ast\mathbf u_\ast^\top$. & Lemma~\ref{lem:delta-projections} \\
$a_t$, $x_t$ & Alternating-write coefficients and the scalar accumulator $x_t=\sum_{u=1}^ta_u\lambda^{t-u}$, with $x_0=0$. & Lemma~\ref{lem:delta-projections} \\
$\mathbf S_{2t-1}$, $\mathbf S_{2t}$ & States after the stored-key write and following probe projection, respectively, in the alternating-update identity. & Lemma~\ref{lem:delta-projections} \\
$G_j$, $g_{j,q}$ & The polynomial $G_j(z)=F^{\circ j}(z/\varepsilon)-1/2$ and its coefficients in $\sum_{q=0}^{n-1}g_{j,q}z^q$. & Appendix~\ref{app:lower:single} \\
$a_{t,j}^{\mathrm{odd}}$ & For the odd-read program, $a_{n,j}^{\mathrm{odd}}=\sum_{q=0}^{n-1}g_{j,q}$ and $a_{t,j}^{\mathrm{odd}}=\sum_{q=n-t}^{n-1}g_{j,q}$ for $t<n$. & Eq.~\eqref{eq:projection-program} \\
$a_{u,j}^{\mathrm{even}}$ & The even-read coefficients $g_{j,n-u}$, for $u\in[n]$. & Eq.~\eqref{eq:projection-program} \\
$\mathbf u_\ast$ & The selected probe $\mathbf e_{j_1}^{(r)}$ for widths $d=2,3,4$ in the vector-head construction. & Appendix~\ref{app:lower:single} \\
$\mu_t$, $c_t$ & The parity flag $\mathbf1\{t\text{ is odd}\}$ and the request coefficient program, with even-position coefficients zero. & Appendix~\ref{app:lower:single} \\
$\mathbf x_t^{(j)}$, $X_j$ & Tokens and the input sequence associated with request $j$ in the bounded-width constructions. & Appendix~\ref{app:lower:single} \\
$X_{s,i}$, $X_{s,i,j}$ & Fixed single-layer inputs indexed by selectors, and additionally by the requested label when a code stores multiple labels. & Appendix~\ref{app:lower:single} \\

\addlinespace
\multicolumn{3}{@{}l}{\textbf{Scalar width: pointwise maps and interpolation}}\\*
\addlinespace[2pt]
$a_{\mathrm{out}}$ & The scalar readout coefficient $(\mathbf a)_1$ when $d=r=H=1$; in this case $W=9L+2$. & Appendix~\ref{app:lower:scalar}; Eq.~\eqref{eq:parameter-count} \\
$k$, $v$, $q$, $\beta$, $\omega_{\mathrm{out}}$ & Scalar affine key, value, query, and gate functions, and the scalar output coefficient of a layer. & Appendix~\ref{app:lower:scalar} \\
$z_t$, $z_t^+$, $s_t$ & The incoming scalar representation, outgoing scalar representation, and recurrent scalar head state of one layer, with $s_0=0$. & Appendix~\ref{app:lower:scalar} \\
$a$, $b$, $A$, $C$ & Local scalar coefficients in the pointwise maps $az+b$, $Az(1-z)$, and $z+C$; these are distinct from address indices. & Lemma~\ref{lem:delta-pointwise}; Appendix~\ref{app:lower:scalar} \\
$r_\pm(b)$ & The roots $(3\pm\sqrt{9+16b})/8$ used to realize $F(z)+b$ for $|b|\le1/4$. & Lemma~\ref{lem:lower:scalar-storage} \\
$F_b$, $\mathbf b$ & The shifted quadratic $F_b(z)=F(z)+b$ and vector $\mathbf b=(b_1,\ldots,b_E)^\top$ of layer shifts. & Lemma~\ref{lem:lower:scalar-storage} \\
$P_{\mathbf b}$ & The composition $F_{b_E}\circ\cdots\circ F_{b_1}$. & Lemma~\ref{lem:lower:scalar-storage} \\
$\mathcal R$ & The $2^E$ roots in $(0,1)$ of $F^{\circ E}(x)=1/2$, namely $\sin^2((2u+1)\pi/2^{E+2})$ for $u\in\{0,\ldots,2^E-1\}$. & Lemma~\ref{lem:lower:scalar-storage} \\
$D_\ell(x)$ & The bias derivative $\left.\partial P_{\mathbf b}(x)/\partial b_\ell\right|_{\mathbf b=\mathbf0}$, of degree $2^E-2^\ell$. & Lemma~\ref{lem:lower:scalar-storage} \\
$c_\ell$ & Coefficients of a putative linear relation among the derivative polynomials $D_\ell$, used to prove their independence. & Lemma~\ref{lem:lower:scalar-storage} \\
$\alpha_a$, $d_a$ & Selected roots in $\mathcal R$ giving a nonsingular derivative evaluation matrix, and $d_a=(F^{\circ E})'(\alpha_a)\ne0$. & Lemma~\ref{lem:lower:scalar-storage} \\
$u_a^{\mathrm{addr}}$ & In the scalar address calculation, the angle in $(0,\pi/2)$ satisfying $\alpha_a=\sin^2u_a^{\mathrm{addr}}$. & Lemma~\ref{lem:lower:scalar-storage} \\
$\Phi$ & The map $\Phi(\mathbf b)=(P_{\mathbf b}(\alpha_a)-1/2)_{a=1}^E$, with nonsingular Jacobian at zero. & Lemma~\ref{lem:lower:scalar-storage} \\
$\rho_{\mathrm{inv}}$, $\mathbf b(\mathbf y)$ & A positive local inverse radius and continuously differentiable inverse satisfying $\Phi(\mathbf b(\mathbf y))=\mathbf y$ for $\mathbf y\in[-\rho_{\mathrm{inv}},\rho_{\mathrm{inv}}]^E$. Here $\mathbf y$ is real-valued. & Lemma~\ref{lem:lower:scalar-storage} \\
$M_b$ & The bound $\max_{\|\mathbf y\|_\infty\le\rho_{\mathrm{inv}}}\|D\mathbf b(\mathbf y)\|_{\infty\to\infty}$. & Lemma~\ref{lem:lower:scalar-storage} \\
$M_1$ & The maximum of $\|\nabla_{\mathbf b}P_{\mathbf b}'(\alpha_a)\|_1$ over $a\in[E]$ and $\|\mathbf b\|_\infty\le1/4$. & Lemma~\ref{lem:lower:scalar-storage} \\
$M_2$ & The maximum of $|P_{\mathbf b}''(x)|$ over $x\in[0,1]$ and $\|\mathbf b\|_\infty\le1/4$. & Lemma~\ref{lem:lower:scalar-storage} \\
$d_{\min}$, $g_{\mathrm{st}}$ & The minimum $\min_a|d_a|$ and the minimum of the scalar endpoint and adjacent address gaps. & Lemma~\ref{lem:lower:scalar-storage} \\
$\nu_{\max}$ & The scalar domain bound $\min\{1,d_{\min}g_{\mathrm{st}}/8\}$. & Lemma~\ref{lem:lower:scalar-storage} \\
$C_{\mathrm{st}}$ & The uniform storage-error constant $1+2M_1M_b/d_{\min}+2M_2/d_{\min}^2$. & Lemma~\ref{lem:lower:scalar-storage} \\
$\mathbf w$, $w_a$ & The vector of independently stored scalar values in $[0,1]^E$ and its components. & Lemma~\ref{lem:lower:scalar-storage} \\
$q_{\mathrm{st}}$, $\nu$ & The scalar storage separation scale $0<q_{\mathrm{st}}\le1$ and input perturbation scale $0<\nu\le\nu_{\max}$, with $\nu q_{\mathrm{st}}\le\rho_{\mathrm{inv}}$. & Lemma~\ref{lem:lower:scalar-storage} \\
$\tau$, $c$, $x$ & A program value in $[0,1]$, offset in $[-1,1]$, and fixed input $x=\alpha_a+\nu(\tau+q_{\mathrm{st}}c)/d_a$. & Lemma~\ref{lem:lower:scalar-storage} \\
$h$ & The input displacement $x-\alpha_a$ in the scalar storage estimate. & Lemma~\ref{lem:lower:scalar-storage} \\
$\mathcal P_{\mathbf w}$ & The rescaled map $(P_{\mathbf b}-1/2)/\nu$, with $\mathbf b=\mathbf b(\nu q_{\mathrm{st}}\mathbf w)$, approximating $\tau+q_{\mathrm{st}}(w_a+c)$. & Lemma~\ref{lem:lower:scalar-storage} \\
$w_a$, $z_t^{\mathrm{store}}$ & A stored scalar value and the corresponding rescaled storage output in the proof overview. & Section~\ref{sec:lower}; Lemma~\ref{lem:lower:scalar-storage} \\
$X_j$, $x_t^{(j)}$ & The scalar single-layer input sequence for request $j$, with tokens $x_t^{(j)}=a_{t,j}^{\mathrm{sc}}/R$. & Appendix~\ref{app:lower:scalar} \\

\addlinespace
\multicolumn{3}{@{}l}{\textbf{Scalar width: the contribution of depth}}\\*
\addlinespace[2pt]
$E$, $B$ & Equal address count and word length; for $L\ge40$, $E=B=\lfloor(L-11)/9\rfloor$. & Appendix~\ref{app:lower:scalar} \\
$D_{\mathrm{ph}}$ & The number $8B+10$ of pointwise quadratic decoding layers. & Appendix~\ref{app:lower:scalar} \\
$u$, $w_a$ & In phase decoding, the angles $u=\arcsin\sqrt\vartheta$ and $w_a=\arcsin\sqrt{\vartheta_a}$. & Appendix~\ref{app:lower:scalar} \\
$q_j^{\mathrm{per}}$ & The integer $2^{4B+5-j}$, satisfying $2^{D_{\mathrm{ph}}}\varphi_j=\pi q_j^{\mathrm{per}}$. & Appendix~\ref{app:lower:scalar} \\
$\varphi_j$, $\tau_j$ & Request angles $\varphi_j=\pi2^{-4B-5-j}$ and programs $\tau_j=\sin^2\varphi_j$. & Appendix~\ref{app:lower:scalar} \\
$q_{\mathrm{st}}$ & In phase decoding, the storage scale $\pi2^{-12B-14}$. & Appendix~\ref{app:lower:scalar} \\
$\tau_{\min}$, $\tau_{\max}$ & The bounds $2^{-10B-8}$ and $\pi^2 2^{-8B-12}$, respectively, containing all $\tau_j$. & Appendix~\ref{app:lower:scalar} \\
$\Delta_{\mathrm{ph}}$ & The phase tolerance $\min\{\tau_{\min}/2,(1-\tau_{\max}-q_{\mathrm{st}})/2,\Gamma/(4\cdot4^{D_{\mathrm{ph}}})\}$. & Eq.~\eqref{eq:scalar-width:phase-parameter-choice} \\
$X_{a,j}$, $x_{a,j,t}$ & The fixed scalar input sequence and tokens $x_{a,j,t}=\alpha_a+\nu\tau_j/d_a$ for address $a$ and request $j$. & Appendix~\ref{app:lower:scalar} \\
$z$ & The scalar storage output approximating $\tau_j+q_{\mathrm{st}}w_a$ before the $D_{\mathrm{ph}}$ quadratic decoding layers. & Appendix~\ref{app:lower:scalar} \\

\addlinespace
\multicolumn{3}{@{}l}{\textbf{Scalar width: residual roots and ideal long-sequence decoding}}\\*
\addlinespace[2pt]
$u$, $n_u$, $P_u$ & A positive integer iteration count, the degree $n_u=2^u$, and $P_u(z)=F^{\circ u}(z)-z$. & Appendix~\ref{app:lower:scalar} \\
$r_{u,v}$ & The $n_u$ distinct roots of $P_u$ in $[0,1)$, ordered increasingly. & Appendix~\ref{app:lower:scalar} \\
$E$, $K$ & The address and decoding-stage counts, both $\lfloor L/8\rfloor$, for $L\ge40$. & Appendix~\ref{app:lower:scalar} \\
$n$, $b_\ast$, $B$ & For $T\ge4K+1$, $n=\lfloor(T-1)/K\rfloor$, $b_\ast=\lfloor\log n\rfloor-1$, and $B=Kb_\ast$. & Appendix~\ref{app:lower:scalar} \\
$\delta_k(j)$ & The iteration increment $1+\min\{b_\ast,\max\{0,j-(k-1)b_\ast\}\}$; these increments sum to $K+j$. & Appendix~\ref{app:lower:scalar} \\
$m_k(j)$ & The number $2^{\delta_k(j)}\le n$ of active positions in block $k$. & Appendix~\ref{app:lower:scalar} \\
$\mathcal A_k(j)$ & The active set $\{(k-1)n+u:1\le u\le m_k(j)\}$. & Appendix~\ref{app:lower:scalar} \\
$\mu_{t,k}$ & The request-dependent active-position indicator $\mathbf1\{t\in\mathcal A_k(j)\}$. & Appendix~\ref{app:lower:scalar} \\
$c_t(j)$ & The offset $1/4-r_{\delta_k(j),u}$ at active position $(k-1)n+u$, and zero outside all active sets. & Appendix~\ref{app:lower:scalar} \\
$\eta_k$ & The ideal decoded value, with $\eta_0=\vartheta$ and $\eta_k=F^{\circ(\delta_1(j)+\cdots+\delta_k(j))}(\vartheta)$. & Appendix~\ref{app:lower:scalar} \\
$\overline w_{t,k}$ & Ideal incoming code-plus-offset values; $\overline w_{t,1}=\vartheta+c_t(j)$ and $\overline w_{t,k+1}=(1-\mu_{t,k})\overline h_{t,k}$. & Appendix~\ref{app:lower:scalar} \\
$\overline B_{t,k}$ & The ideal update coefficient $4\mu_{t,k}\overline w_{t,k}$. & Appendix~\ref{app:lower:scalar} \\
$\overline\sigma_{t,k}$ & The ideal state satisfying $\overline\sigma_{0,k}=0$ and $\overline\sigma_{t,k}=(1-\overline B_{t,k})\overline\sigma_{t-1,k}+\overline B_{t,k}$. & Appendix~\ref{app:lower:scalar} \\
$\overline h_{t,k}$ & The ideal output amplitude $\overline w_{t,k}+(\overline\sigma_{t,k}-1)/4$. & Appendix~\ref{app:lower:scalar} \\
$S_0$, $M_{\mathrm{amp}}$ & The ideal state bound $S_0=1+4^n$ and amplitude bound $M_{\mathrm{amp}}=3+K(S_0+1)/4$. & Appendix~\ref{app:lower:scalar} \\
$\vartheta_a$ & A code for the word $(0,\ldots,0,y_{a,1},\ldots,y_{a,B})$ with $K$ initial zero bits. & Appendix~\ref{app:lower:scalar} \\
$\mathcal C^0$ & The scalar long-sequence subcodebook with $K$ initial zero labels and all possible $B$ remaining labels. & Appendix~\ref{app:lower:scalar} \\
$B_{\mathrm{tot}}$ & The total scalar long-sequence codeword length $K+B$, consisting of $K$ fixed zero bits followed by $B$ requested labels. & Appendix~\ref{app:lower:scalar} \\

\addlinespace
\multicolumn{3}{@{}l}{\textbf{Scalar width: clocks, actual states, and perturbation constants}}\\*
\addlinespace[2pt]
$C_B$ & The coefficient-error constant $8M_{\mathrm{amp}}^2+4M_{\mathrm{amp}}^3+4(M_{\mathrm{amp}}+3)(M_{\mathrm{amp}}+2)^2$. & Eq.~\eqref{eq:scalar-width:parameter-choice} \\
$B_{\max}$ & The coefficient bound $\max\{4M_{\mathrm{amp}}(1+M_{\mathrm{amp}})^2,4(M_{\mathrm{amp}}+3)(M_{\mathrm{amp}}+2)^2\}$. & Eq.~\eqref{eq:scalar-width:parameter-choice} \\
$C_\sigma$ & The state-error constant $T(1+B_{\max})^{T-1}(1+S_0)(4+C_B)$. & Eq.~\eqref{eq:scalar-width:parameter-choice} \\
$C_h$, $H_{\mathrm{amp}}$ & The output-error constant $C_h=1+C_\sigma/4$ and amplitude bound $H_{\mathrm{amp}}=M_{\mathrm{amp}}+(S_0+2C_\sigma+1)/4$. & Eq.~\eqref{eq:scalar-width:parameter-choice} \\
$C_w$, $C$ & The propagation constant $C_w=14C_h+26H_{\mathrm{amp}}+27H_{\mathrm{amp}}^2$ and common bound $C=\max\{1,C_{\mathrm{st}},C_h,C_w\}$. & Eq.~\eqref{eq:scalar-width:parameter-choice} \\
$a_k$ & The scale exponent $4^{1-k}$. This is distinct from readout coefficients and polynomial coefficients. & Eq.~\eqref{eq:scalar-width:parameter-choice} \\
$\varrho_0$ & The tolerance $\min\{1/2,H_{\mathrm{amp}}^{-1/2},32^{-2/3},\Gamma/[4(2C)^{K+1}]\}$. & Eq.~\eqref{eq:scalar-width:parameter-choice} \\
$\epsilon$ & The base scale $\tfrac12\min\{1,\nu_{\max}^{1/2},\rho_{\mathrm{inv}}^{1/3},\varrho_0^{2/a_K}\}$. & Eq.~\eqref{eq:scalar-width:parameter-choice} \\
$\epsilon_k$, $A_k$ & The amplitude scale $\epsilon_k=\epsilon^{a_k}$ and clock coefficient $A_k=\tfrac12\epsilon_k^{-3/4}$; $\epsilon_{k+1}=2A_k\epsilon_k=\epsilon_k^{1/4}$. & Eq.~\eqref{eq:scalar-width:parameter-choice} \\
$\nu$, $q_{\mathrm{st}}$ & For this construction, the storage perturbation scale is $\nu=\epsilon^2$ and the storage separation scale is $q_{\mathrm{st}}=\epsilon$. & Appendix~\ref{app:lower:scalar} \\
$\tau_t(j)$ & For $t\in\mathcal A_b(j)$, the clock program $\phi_{A_1}\circ\cdots\circ\phi_{A_{b-1}}(1)$; it is zero when $t$ is in no active set. & Appendix~\ref{app:lower:scalar} \\
$x_{t,k}$ & The exact clock with $x_{t,1}=\tau_t(j)$ and $x_{t,k+1}=\Psi_{A_k}(x_{t,k})$; it is one at active positions and at most $2\epsilon_k^{3/4}$ elsewhere. & Appendix~\ref{app:lower:scalar} \\
$x_{a,j,t}^{\mathrm{in}}$ & The original scalar token $\alpha_a+\nu[\tau_t(j)+\epsilon c_t(j)]/d_a$, forming the input sequence $X_{a,j}$. & Appendix~\ref{app:lower:scalar} \\
$z_{t,k}$, $w_{t,k}$ & The actual scalar representation and its normalized amplitude, with $z_{t,k}=x_{t,k}+\epsilon_kw_{t,k}$. & Appendix~\ref{app:lower:scalar} \\
$B_{t,k}$ & The actual update coefficient $4(z_{t,k}-1)z_{t,k}^2/\epsilon_k$. & Appendix~\ref{app:lower:scalar} \\
$\sigma_{t,k}$ & The actual state with $\sigma_{0,k}=0$ and $\sigma_{t,k}=(1-B_{t,k})\sigma_{t-1,k}+B_{t,k}$. & Appendix~\ref{app:lower:scalar} \\
$\widetilde z_{t,k}$ & The representation after the Delta layer and shift, $z_{t,k}+\epsilon_k(\sigma_{t,k}-1)/4$. & Appendix~\ref{app:lower:scalar} \\
$h_{t,k}$ & The actual output amplitude $w_{t,k}+(\sigma_{t,k}-1)/4$, so $\widetilde z_{t,k}=x_{t,k}+\epsilon_kh_{t,k}$. & Appendix~\ref{app:lower:scalar} \\
$z_t^{\mathrm{out}}$ & The final scalar decoder output $\widetilde z_{t,K}$, read with coefficient $a_{\mathrm{out}}=\epsilon_K^{-1}$. & Appendix~\ref{app:lower:scalar} \\
$e_k$ & The scalar normalized error $\max_t|w_{t,k}-\bar w_{t,k}|$. & Appendix~\ref{app:lower:scalar} \\
$\psi$ & The unscaled quartic $\psi(x)=x(2-x)(1-x)^2$, with $\Psi_A=A\psi$. & Appendix~\ref{app:lower:scalar} \\
$\varrho$ & The final scale $\sqrt{\epsilon_K}=\epsilon^{a_K/2}$, bounded above by $\varrho_0$. & Appendix~\ref{app:lower:scalar} \\

\end{longtable}
\endgroup

\section{Proofs of the Upper Bound}
\label{app:upper}

\subsection{Proof of Lemma~\ref{lem:causal-degree}}

\begin{proof}
Fix $\mathbf X\in\mathcal X_{T,d}$. The input coordinates and initial states are constant in $\boldsymbol{\theta}$. Every operation before the final threshold is an addition or multiplication. Hence all entries computed before the threshold are polynomials in $\boldsymbol{\theta}$. We use the maximum-entry degree convention for polynomial vectors and matrices and set $\deg_{\boldsymbol{\theta}}0=0$.

For scalar polynomials $p,q$,
\[
\deg_{\boldsymbol{\theta}}(p+q)
\le
\max\{
\deg_{\boldsymbol{\theta}}p,
\deg_{\boldsymbol{\theta}}q
\},
\quad
\deg_{\boldsymbol{\theta}}(pq)
\le
\deg_{\boldsymbol{\theta}}p+
\deg_{\boldsymbol{\theta}}q.
\]
The same inequalities hold for polynomial matrices whenever the operations are defined, and transposition preserves the degree.

Every trainable scalar coefficient has degree one. Therefore,
\[
\begin{aligned}
\deg_{\boldsymbol{\theta}}\mathbf q_t^\ell
&=
\deg_{\boldsymbol{\theta}}
\bigl(
\mathbf Q_\ell\mathbf z_t^{\ell-1}
+
\mathbf b_{Q,\ell}
\bigr)\\
&\le
\max\bigl\{
\deg_{\boldsymbol{\theta}}\mathbf Q_\ell
+
\deg_{\boldsymbol{\theta}}\mathbf z_t^{\ell-1},
\deg_{\boldsymbol{\theta}}\mathbf b_{Q,\ell}
\bigr\}\\
&=
\max\bigl\{
1+\deg_{\boldsymbol{\theta}}\mathbf z_t^{\ell-1},1
\bigr\}
=
\delta_{\ell-1,t},\\[1mm]
\deg_{\boldsymbol{\theta}}\mathbf k_t^\ell
&=
\deg_{\boldsymbol{\theta}}
\bigl(
\mathbf K_\ell\mathbf z_t^{\ell-1}
+
\mathbf b_{K,\ell}
\bigr)\\
&\le
\max\bigl\{
\deg_{\boldsymbol{\theta}}\mathbf K_\ell
+
\deg_{\boldsymbol{\theta}}\mathbf z_t^{\ell-1},
\deg_{\boldsymbol{\theta}}\mathbf b_{K,\ell}
\bigr\}\\
&=
\max\bigl\{
1+\deg_{\boldsymbol{\theta}}\mathbf z_t^{\ell-1},1
\bigr\}
=
\delta_{\ell-1,t},\\[1mm]
\deg_{\boldsymbol{\theta}}\mathbf v_t^\ell
&=
\deg_{\boldsymbol{\theta}}
\bigl(
\mathbf V_\ell\mathbf z_t^{\ell-1}
+
\mathbf b_{V,\ell}
\bigr)\\
&\le
\max\bigl\{
\deg_{\boldsymbol{\theta}}\mathbf V_\ell
+
\deg_{\boldsymbol{\theta}}\mathbf z_t^{\ell-1},
\deg_{\boldsymbol{\theta}}\mathbf b_{V,\ell}
\bigr\}\\
&=
\max\bigl\{
1+\deg_{\boldsymbol{\theta}}\mathbf z_t^{\ell-1},1
\bigr\}
=
\delta_{\ell-1,t},\\[1mm]
\deg_{\boldsymbol{\theta}}\boldsymbol{\beta}_t^\ell
&=
\deg_{\boldsymbol{\theta}}
\bigl(
\mathbf B_\ell\mathbf z_t^{\ell-1}
+
\mathbf b_{\beta,\ell}
\bigr)\\
&\le
\max\bigl\{
\deg_{\boldsymbol{\theta}}\mathbf B_\ell
+
\deg_{\boldsymbol{\theta}}\mathbf z_t^{\ell-1},
\deg_{\boldsymbol{\theta}}\mathbf b_{\beta,\ell}
\bigr\}\\
&=
\max\bigl\{
1+\deg_{\boldsymbol{\theta}}\mathbf z_t^{\ell-1},1
\bigr\}
=
\delta_{\ell-1,t}.
\end{aligned}
\]
Consequently, for every $j\in\{1,\ldots,H\}$,
\[
\begin{aligned}
&\max\bigl\{
\deg_{\boldsymbol{\theta}}\mathbf q_t^{\ell,j},
\deg_{\boldsymbol{\theta}}\mathbf k_t^{\ell,j},
\deg_{\boldsymbol{\theta}}\mathbf v_t^{\ell,j},
\deg_{\boldsymbol{\theta}}\beta_t^{\ell,j}
\bigr\}\\
&\quad\le
\max\bigl\{
\deg_{\boldsymbol{\theta}}\mathbf q_t^\ell,
\deg_{\boldsymbol{\theta}}\mathbf k_t^\ell,
\deg_{\boldsymbol{\theta}}\mathbf v_t^\ell,
\deg_{\boldsymbol{\theta}}\boldsymbol{\beta}_t^\ell
\bigr\}\\
&\quad\le
\delta_{\ell-1,t}.
\end{aligned}
\]

For $1\le\ell\le L$ and $0\le t\le T$, define
\[
\sigma_{\ell,t}
=
\max_{1\le j\le H}
\deg_{\boldsymbol{\theta}}\mathbf S_t^{\ell,j}.
\]
Since $\mathbf S_0^{\ell,j}=\mathbf 0_{r\times r}$,
\[
\sigma_{\ell,0}=0.
\]
For every head $j$,
\[
\begin{aligned}
&\deg_{\boldsymbol{\theta}}
\bigl(
\mathbf I_r-\beta_t^{\ell,j}
\mathbf k_t^{\ell,j}(\mathbf k_t^{\ell,j})^\top
\bigr)\\
&\quad\le
\max\bigl\{
0,\,
\deg_{\boldsymbol{\theta}}\beta_t^{\ell,j}
+
2\deg_{\boldsymbol{\theta}}\mathbf k_t^{\ell,j}
\bigr\}\\
&\quad\le
\max\{0,3\delta_{\ell-1,t}\}
=
3\delta_{\ell-1,t},\\[1mm]
&\deg_{\boldsymbol{\theta}}
\bigl(
\beta_t^{\ell,j}\mathbf v_t^{\ell,j}
(\mathbf k_t^{\ell,j})^\top
\bigr)\\
&\quad\le
\deg_{\boldsymbol{\theta}}\beta_t^{\ell,j}
+
\deg_{\boldsymbol{\theta}}\mathbf v_t^{\ell,j}
+
\deg_{\boldsymbol{\theta}}\mathbf k_t^{\ell,j}\\
&\quad\le
3\delta_{\ell-1,t}.
\end{aligned}
\]
Applying Eq.~\eqref{eq:delta-update} gives
\[
\begin{aligned}
\sigma_{\ell,t}
&\le
\max_{1\le j\le H}
\max\bigl\{
\deg_{\boldsymbol{\theta}}\mathbf S_{t-1}^{\ell,j}
+
3\delta_{\ell-1,t},
3\delta_{\ell-1,t}
\bigr\}\\
&=
\max\bigl\{
\sigma_{\ell,t-1}+3\delta_{\ell-1,t},
3\delta_{\ell-1,t}
\bigr\}\\
&=
\sigma_{\ell,t-1}+3\delta_{\ell-1,t},
\end{aligned}
\]
where $\sigma_{\ell,t-1}\ge0$. Hence
\[
\begin{aligned}
\sigma_{\ell,t}
&=
\sigma_{\ell,0}
+
\sum_{s=1}^{t}
\bigl(\sigma_{\ell,s}-\sigma_{\ell,s-1}\bigr)\\
&\le
\sigma_{\ell,0}
+
3\sum_{s=1}^{t}\delta_{\ell-1,s}\\
&=
3\sum_{s=1}^{t}\delta_{\ell-1,s}.
\end{aligned}
\]

For the head output,
\[
\begin{aligned}
\deg_{\boldsymbol{\theta}}\mathbf o_t^{\ell,j}
&=
\deg_{\boldsymbol{\theta}}
\bigl(
\mathbf S_t^{\ell,j}\mathbf q_t^{\ell,j}
\bigr)\\
&\le
\deg_{\boldsymbol{\theta}}\mathbf S_t^{\ell,j}
+
\deg_{\boldsymbol{\theta}}\mathbf q_t^{\ell,j}\\
&\le
\sigma_{\ell,t}+\delta_{\ell-1,t}.
\end{aligned}
\]
Therefore,
\[
\begin{aligned}
&\deg_{\boldsymbol{\theta}}
\operatorname{concat}
\bigl(
\mathbf o_t^{\ell,1},\ldots,\mathbf o_t^{\ell,H}
\bigr)\\
&\quad=
\max_{1\le j\le H}
\deg_{\boldsymbol{\theta}}\mathbf o_t^{\ell,j}\\
&\quad\le
\sigma_{\ell,t}+\delta_{\ell-1,t}.
\end{aligned}
\]
Using $\deg_{\boldsymbol{\theta}}\mathbf O_\ell=1$ and the residual update,
\[
\begin{aligned}
\delta_{\ell,t}
&=
1+\deg_{\boldsymbol{\theta}}\mathbf z_t^\ell\\
&\le
1+
\max\bigl\{
\deg_{\boldsymbol{\theta}}\mathbf z_t^{\ell-1},
\deg_{\boldsymbol{\theta}}\mathbf O_\ell
+
\max_{1\le j\le H}
\deg_{\boldsymbol{\theta}}\mathbf o_t^{\ell,j}
\bigr\}\\
&\le
1+
\max\bigl\{
\delta_{\ell-1,t}-1,\,
1+\sigma_{\ell,t}+\delta_{\ell-1,t}
\bigr\}\\
&=
2+\sigma_{\ell,t}+\delta_{\ell-1,t}\\
&\le
2+
3\sum_{s=1}^{t}\delta_{\ell-1,s}
+
\delta_{\ell-1,t}.
\end{aligned}
\]
Since
\[
\sum_{s=1}^{t}\delta_{\ell-1,s}\ge t\ge1,
\quad
\delta_{\ell-1,t}
\le
\sum_{s=1}^{t}\delta_{\ell-1,s},
\]
we obtain
\[
\begin{aligned}
\delta_{\ell,t}
&\le
2\sum_{s=1}^{t}\delta_{\ell-1,s}
+
3\sum_{s=1}^{t}\delta_{\ell-1,s}
+
\sum_{s=1}^{t}\delta_{\ell-1,s}\\
&=
6\sum_{s=1}^{t}\delta_{\ell-1,s}.
\end{aligned}
\]
This proves Eq.~\eqref{eq:degree-recursion}.

For $\ell\ge1$, Pascal's identity gives
\[
\begin{aligned}
\sum_{s=1}^{t}\binom{s+\ell-2}{\ell-1}
&=
\sum_{s=1}^{t}
\left[
\binom{s+\ell-1}{\ell}
-
\binom{s+\ell-2}{\ell}
\right]\\
&=
\binom{t+\ell-1}{\ell}
-
\binom{\ell-1}{\ell}\\
&=
\binom{t+\ell-1}{\ell},
\end{aligned}
\]
where $\binom{\ell-1}{\ell}=0$. The initial representations satisfy
\[
\delta_{0,t}
=
1+\deg_{\boldsymbol{\theta}}\mathbf x_t
=
1
=
6^0\binom{t-1}{0}.
\]
Induction on $\ell$, simultaneously for $1\le t\le T$, yields
\[
\begin{aligned}
\delta_{\ell,t}
&\le
6\sum_{s=1}^{t}\delta_{\ell-1,s}\\
&\le
6\sum_{s=1}^{t}
6^{\ell-1}\binom{s+\ell-2}{\ell-1}\\
&=
6^\ell
\sum_{s=1}^{t}\binom{s+\ell-2}{\ell-1}\\
&=
6^\ell\binom{t+\ell-1}{\ell}.
\end{aligned}
\]

Finally,
$\deg_{\boldsymbol{\theta}}\mathbf a
=\deg_{\boldsymbol{\theta}}b=1$, so
\[
\begin{aligned}
\deg_{\boldsymbol{\theta}}
f_{\boldsymbol{\theta}}(\mathbf X)
&=
\deg_{\boldsymbol{\theta}}
\bigl(
\mathbf a^\top\mathbf z_T^L+b
\bigr)\\
&\le
\max\bigl\{
\deg_{\boldsymbol{\theta}}\mathbf a
+
\deg_{\boldsymbol{\theta}}\mathbf z_T^L,
\deg_{\boldsymbol{\theta}}b
\bigr\}\\
&=
\max\bigl\{
1+\deg_{\boldsymbol{\theta}}\mathbf z_T^L,1
\bigr\}\\
&=
\delta_{L,T}\\
&\le
6^L\binom{T+L-1}{L}
=
D_{L,T}.
\end{aligned}
\]
This completes the proof.
\end{proof}

\subsection{Proof of Theorem~\ref{thm:upper}}

\begin{proof}
Let $\ln$ denote the natural logarithm and $e=\exp(1)$. All unadorned logarithms are base two. Since $D_{L,T}\ge1$,
\[
2\log(8eD_{L,T})
\ge
2\log 8
=
6.
\]

Let $m$ be a nonnegative integer, and suppose that
$\mathbf X_1,\ldots,\mathbf X_m\in\mathcal X_{T,d}$
are distinct inputs shattered by $\mathcal H_{L,d,r,T}$.
For $m\le W$,
\[
m\le W\le2W\log(8eD_{L,T}).
\]

Assume $m>W$, and define
\[
p_i(\boldsymbol{\theta})
=
f_{\boldsymbol{\theta}}(\mathbf X_i),
\quad
1\le i\le m.
\]
Lemma~\ref{lem:causal-degree} gives
\[
\deg_{\boldsymbol{\theta}}p_i
\le
D_{L,T}.
\]
Moreover,
\[
\mathbf 1\{p_i(\boldsymbol{\theta})\ge0\}
=
\mathbf 1\{
\operatorname{sgn}p_i(\boldsymbol{\theta})\ge0
\}.
\]
Applying Eq.~\eqref{eq:polynomial-signs} with
$n=W$ and $D=D_{L,T}$,
\[
\begin{aligned}
2^m
&=
\left|
\left\{
\bigl(
h_{\boldsymbol{\theta}}(\mathbf X_i)
\bigr)_{i=1}^{m}
:
\boldsymbol{\theta}\in\mathbb R^W
\right\}
\right|\\
&=
\left|
\left\{
\bigl(
\mathbf 1\{p_i(\boldsymbol{\theta})\ge0\}
\bigr)_{i=1}^{m}
:
\boldsymbol{\theta}\in\mathbb R^W
\right\}
\right|\\
&\le
\left|
\left\{
\bigl(
\operatorname{sgn}p_i(\boldsymbol{\theta})
\bigr)_{i=1}^{m}
:
\boldsymbol{\theta}\in\mathbb R^W
\right\}
\right|\\
&\le
\left(
\frac{8eD_{L,T}m}{W}
\right)^W.
\end{aligned}
\]

Set $\rho_{\mathrm{VC}}=m/W>1$. Taking $W$th roots and logarithms,
\[
\begin{aligned}
2^\rho
&=
(2^m)^{1/W}
\le
8eD_{L,T}\rho,\\
\rho
&=
\log(2^\rho)\\
&\le
\log(8eD_{L,T}\rho)\\
&=
\log(8eD_{L,T})+\log\rho.
\end{aligned}
\]
For $1<\rho<4$,
\[
m
=
W\rho
<
4W
<
6W
\le
2W\log(8eD_{L,T}).
\]

For $u>0$, define $\phi(u)=u/2-\log u$. Since
\[
\ln2
=
\int_1^2\frac{1}{v}\,dv
>
\int_1^2\frac12\,dv
=
\frac12,
\]
we have, for $u\ge4$,
\[
\begin{aligned}
\phi(4)
&=
2-\log4
=
0,\\
\phi'(u)
&=
\frac12-\frac{1}{u\ln2}\\
&\ge
\frac12-\frac{1}{4\ln2}\\
&>
0.
\end{aligned}
\]
Thus, for $\rho\ge4$,
\[
\phi(\rho)\ge\phi(4)=0,
\quad
\frac{\rho}{2}-\log\rho\ge0,
\quad
\log\rho\le\frac{\rho}{2}.
\]
Consequently,
\[
\begin{aligned}
\rho
&\le
\log(8eD_{L,T})+\log\rho\\
&\le
\log(8eD_{L,T})+\frac{\rho}{2},\\
\frac{\rho}{2}
&\le
\log(8eD_{L,T}),\\
m
&=
W\rho
\le
2W\log(8eD_{L,T}).
\end{aligned}
\]
Taking the supremum over all shattered finite sets gives
\[
\operatorname{VCdim}(\mathcal H_{L,d,r,T})
\le
2W\log(8eD_{L,T}).
\]

Interpreting empty sums as zero,
\[
\begin{aligned}
\ln(L!)
&=
\sum_{s=2}^{L}\ln s\\
&=
\sum_{s=2}^{L}
\int_{s-1}^{s}\ln s\,du\\
&\ge
\sum_{s=2}^{L}
\int_{s-1}^{s}\ln u\,du\\
&=
\int_1^L\ln u\,du\\
&=
\bigl[u\ln u-u\bigr]_{1}^{L}\\
&=
L\ln L-L+1\\
&\ge
L\ln L-L.
\end{aligned}
\]
Hence
\[
L!
=
e^{\ln(L!)}
\ge
e^{L\ln L-L}
=
\left(\frac{L}{e}\right)^L.
\]
It follows that
\[
\begin{aligned}
\binom{T+L-1}{L}
&=
\frac{\prod_{s=0}^{L-1}(T+s)}{L!}\\
&\le
\frac{\prod_{s=0}^{L-1}(T+s)}{(L/e)^L}\\
&\le
\frac{(T+L-1)^L}{(L/e)^L}\\
&\le
\frac{(T+L)^L}{(L/e)^L}\\
&=
\bigl[e(1+T/L)\bigr]^L.
\end{aligned}
\]
Therefore,
\[
\begin{aligned}
\log\binom{T+L-1}{L}
&\le
\log\bigl([e(1+T/L)]^L\bigr)\\
&=
L\log e+L\log(1+T/L).
\end{aligned}
\]
Since $L\ge1$,
\[
\begin{aligned}
2W\log(8eD_{L,T})
&=
2W\left[
\log(8e)+L\log6
+
\log\binom{T+L-1}{L}
\right]\\
&\le
2W\left[
\log(8e)+L\log6
+
L\log e+L\log(1+T/L)
\right]\\
&\le
2WL\left[
\log(8e)+\log6+\log e+\log(1+T/L)
\right]\\
&=
2WL\left[
\log(48e^2)+\log(1+T/L)
\right].
\end{aligned}
\]
Moreover,
\[
\log(48e^2)>0,
\quad
1\le\log(2+T/L),
\quad
\log(1+T/L)\le\log(2+T/L).
\]
Thus,
\[
\begin{aligned}
\operatorname{VCdim}(\mathcal H_{L,d,r,T})
&\le
2W\log(8eD_{L,T})\\
&\le
2WL\left[
\log(48e^2)+\log(1+T/L)
\right]\\
&\le
2WL\left[
\log(48e^2)\log(2+T/L)
+
\log(2+T/L)
\right]\\
&=
2\bigl[\log(48e^2)+1\bigr]
WL\log(2+T/L).
\end{aligned}
\]
Taking $C=2[\log(48e^2)+1]$ proves the theorem.
\end{proof}

\section{Proofs of the Lower Bound}
\label{app:lower}

Throughout, $L,T,d,r$ are positive integers, $r\mid d$, and $H=d/r$. All logarithms are base two. Empty sums are zero, empty products are one, and empty compositions are identity maps. For a positive integer $u$, write $[u]=\{1,\ldots,u\}$, let $\mathbf e_i^{(u)}$ be the $i$th standard basis vector of $\mathbb R^u$, and let $\mathbf I_u$ be the identity matrix. For nonnegative integers $u,v$, zero vectors and matrices are denoted by $\mathbf0_u$ and $\mathbf0_{u\times v}$, with zero-length blocks interpreted as empty. Set $\mathbf e=\mathbf e_1^{(r)}$ and $\mathbf e_{\mathrm{out}}=\mathbf e_1^{(d)}$. The parameter count satisfies
\begin{equation}
\label{eq:lower:parameter-budget}
\begin{aligned}
W&=L[3d(d+1)+H(d+1)+d^2]+d+1\\
&\le L(5d^2+4d)+d+1
\le9Ld^2+2d^2\le11Ld^2.
\end{aligned}
\end{equation}

For $h\in[H]$, define the block projection $\mathbf R_h:\mathbb R^d\to\mathbb R^r$ by $\mathbf R_h\mathbf y=(y_{(h-1)r+1},\ldots,y_{hr})^\top$ for $\mathbf y=(y_1,\ldots,y_d)^\top$, and set $\mathbf g_h=\mathbf R_h^\top\mathbf e$, $\mathbf g=\sum_h\mathbf g_h$. Then
\[
\sum_{h=1}^H\mathbf R_h^\top\mathbf R_h=\mathbf I_d,\quad
\mathbf g_h^\top\operatorname{concat}(\mathbf o_t^1,\ldots,\mathbf o_t^H)=\mathbf e^\top\mathbf o_t^h.
\]
Thus $\mathbf O=\omega\mathbf e_j^{(d)}\mathbf g_h^\top$ adds $\omega\mathbf e^\top\mathbf o_t^h$ only to coordinate $j$, for $\omega\in\mathbb R$ and $j\in[d]$; replacing $\mathbf g_h$ by $\mathbf g$ sums the scalar outputs of all heads. Unspecified projections and biases are zero. Write $F(z)=4z(1-z)$ for $z\in\mathbb R$, with $F^{\circ j}$ denoting its $j$-fold composition for integers $j\ge0$ and $F^{\circ0}$ the identity. Define $\operatorname{ang}(x)=\arcsin\sqrt x$ for $x\in[0,1]$.

\subsection{Auxiliary Results}
\label{app:lower:aux}

\begin{lemma}[Quantitative binary encoding; cf.~{\citealp[Lemma~2]{koiran1998vapnik}}]
\label{lem:binary-encoding}
For every positive integer $B$, there is an assignment $\vartheta:\{0,1\}^B\to(0,1/2)$ such that, for $\mathbf y=(y_1,\ldots,y_B)^\top\in\{0,1\}^B$ and $j\in[B]$,
\[
(2y_j-1)\left(F^{\circ j}(\vartheta(\mathbf y))-\frac12\right)\ge2^{-B-1}.
\]
\end{lemma}

\begin{proof}
The qualitative itinerary property is classical; the following choice provides the quantitative bound needed below. For $u\in(0,1)$ and $b\in\{0,1\}$, define
\[
g_b(u)=\frac{1+(2b-1)\sqrt{1-u}}2,\quad
v_{B+1}=\frac12,\quad v_j=g_{y_j}(v_{j+1})\ (j=B,\ldots,1),\quad
\vartheta(\mathbf y)=g_0(v_1).
\]
Then
\[
\begin{aligned}
F(g_b(u))&=4\frac{1+(2b-1)\sqrt{1-u}}2\frac{1-(2b-1)\sqrt{1-u}}2
=1-(2b-1)^2(1-u)=u,\\
0&<g_0(u)<1/2<g_1(u)<1,\quad F^{\circ j}(\vartheta(\mathbf y))=v_j.
\end{aligned}
\]
For $j\in[B+1]$, set $\eta_j^{\mathrm{end}}=\min\{v_j,1-v_j\}$. Since
\[
g_0(u)=\frac{u}{2(1+\sqrt{1-u})}\ge\frac u4,\quad g_1(u)=1-g_0(u),
\]
we have
\[
\eta_j^{\mathrm{end}}\ge\frac{v_{j+1}}4\ge\frac{\eta_{j+1}^{\mathrm{end}}}4
\ge\frac1{2\cdot4^{B+1-j}},
\]
and hence
\[
\begin{aligned}
(2y_j-1)(v_j-1/2)&=|v_j-1/2|=\tfrac12\sqrt{1-v_{j+1}}
\ge\tfrac12\sqrt{\eta_{j+1}^{\mathrm{end}}}\\
&\ge\frac{2^{-(B-j)}}{2\sqrt2}
\ge\frac{2^{-B}}{\sqrt2}\ge2^{-B-1}.
\end{aligned}
\]
\end{proof}

For every $B$, fix this assignment and $\mathcal C_B=\vartheta(\{0,1\}^B)$. Its margin is
\begin{equation}
\label{eq:lower:code-margin}
\Gamma_B=\min_{\substack{\vartheta\in\mathcal C_B\\j\in[B]}}
|F^{\circ j}(\vartheta)-1/2|,\quad 2^{-B-1}\le\Gamma_B<1/2.
\end{equation}

\begin{lemma}[Pointwise products]
\label{lem:delta-pointwise}
For affine functions $v,q:\mathbb R^d\to\mathbb R$, one delta layer can add $v(\mathbf z_t)q(\mathbf z_t)$ to any chosen coordinate of each incoming representation $\mathbf z_t\in\mathbb R^d$, preserving the other coordinates.
\end{lemma}

\begin{proof}
In one head, use $\mathbf k_t=\kappa_t\mathbf e$, $\mathbf v_t=v_t\mathbf e$, $\mathbf q_t=q_t\mathbf e$, and gate $\beta_t$. Starting from zero, the states satisfy
\[
\begin{aligned}
\mathbf S_t&=\sigma_{t-1}\mathbf e\mathbf e^\top
(\mathbf I_r-\beta_t\kappa_t^2\mathbf e\mathbf e^\top)
+\beta_tv_t\kappa_t\mathbf e\mathbf e^\top\\
&=[(1-\beta_t\kappa_t^2)\sigma_{t-1}+\beta_tv_t\kappa_t]\mathbf e\mathbf e^\top,
\end{aligned}
\]
where $\mathbf e^\top\mathbf e=1$. Thus
\begin{equation}
\label{eq:scalar-delta-head}
\sigma_0=0,\quad
\sigma_t=(1-\beta_t\kappa_t^2)\sigma_{t-1}+\beta_tv_t\kappa_t,\quad
\mathbf o_t=q_t\sigma_t\mathbf e.
\end{equation}
Taking $\kappa_t=\beta_t=1$, $v_t=v(\mathbf z_t)$, $q_t=q(\mathbf z_t)$, and $\mathbf O=\mathbf e_j^{(d)}\mathbf g_1^\top$ gives
\[
\sigma_t=(1-1)\sigma_{t-1}+v_t=v_t,\quad
\mathbf z_t^+=\mathbf z_t+\mathbf e_j^{(d)}v_tq_t.
\]
\end{proof}

For $d\ge2$, write $\zeta=(\mathbf z_t)_1$, $\chi=(\mathbf z_t)_2$. The following choices use $A,C\in\mathbb R$ and $\delta_{\mathrm{in}}>0$; the first two rows write to coordinate $1$, and the others to coordinate $2$:
\[
\begin{aligned}
(v,q)=(\zeta,\chi-1)&:\quad \zeta+\zeta(\chi-1)=\chi\zeta,\\
(v,q)=(C,1)&:\quad \zeta+C\cdot1=\zeta+C,\\
(v,q)=(\chi,3-4\chi)&:\quad \chi+\chi(3-4\chi)=4\chi(1-\chi),\\
(v,q)=(\chi,1-\chi)&:\quad \chi+\chi(1-\chi)=\chi(2-\chi),\\
(v,q)=(\chi,A-1-A\chi)&:\quad \chi+\chi(A-1-A\chi)=A\chi(1-\chi),\\
(v,q)=(\chi,\delta_{\mathrm{in}}^{-2}-1)&:\quad
\chi+\chi(\delta_{\mathrm{in}}^{-2}-1)=\delta_{\mathrm{in}}^{-2}\chi,\\
(v,q)=(\chi,(A+1)(\chi-1))&:\quad
\chi+\chi(A+1)(\chi-1)=(A+1)\chi^2-A\chi.
\end{aligned}
\]

\begin{lemma}[Polynomial evaluation]
\label{lem:delta-polynomial}
For a positive integer $n$ and a real polynomial $P$ of degree at most $n$ with $P(0)=0$, there are coefficients $a_t^{(n)}(P)$, $t\in[n]$, such that $\sigma_0(z)=0$ and $\sigma_t(z)=(1-z)\sigma_{t-1}(z)+za_t^{(n)}(P)$ give $\sigma_n(z)=P(z)$ for all $z\in\mathbb R$.
\end{lemma}

\begin{proof}
Write $P(z)=\sum_{q=1}^np_qz^q$ and define
\begin{equation}
\label{eq:horner-coefficients}
a_t^{(n)}(P)=(-1)^{n-t}\sum_{q=n-t+1}^np_q\binom{q-1}{n-t}.
\end{equation}
The binomial formula and the state recurrence give
\[
\begin{aligned}
P(z)&=z\sum_{q=1}^np_q(1-(1-z))^{q-1}
=z\sum_{q=1}^np_q\sum_{j=0}^{q-1}(-1)^j\binom{q-1}{j}(1-z)^j\\
&=z\sum_{j=0}^{n-1}(-1)^j\left(\sum_{q=j+1}^np_q\binom{q-1}{j}\right)(1-z)^j
=z\sum_{t=1}^na_t^{(n)}(P)(1-z)^{n-t},\\
\sigma_t(z)&=(1-z)z\sum_{u=1}^{t-1}a_u^{(n)}(P)(1-z)^{t-1-u}+za_t^{(n)}(P)
=z\sum_{u=1}^ta_u^{(n)}(P)(1-z)^{t-u}.
\end{aligned}
\]
The last identity follows by induction from $\sigma_0=0$. At $t=n$ it equals $P(z)$. Equality of two coefficient arrays therefore implies equality of their polynomials.
\end{proof}

The identities used below are
\begin{equation}
\label{eq:lower:logistic-identities}
F^{\circ j}(0)=0,\quad \deg F^{\circ j}=2^j,\quad
F^{\circ j}(\sin^2u)=\sin^2(2^ju),\quad j\ge0,\ u\in\mathbb R.
\end{equation}
They follow by induction from
\[
F(P)=4P-4P^2,\quad \deg(4P-4P^2)=2\deg P\quad(\deg P\ge1),\quad
F(\sin^2u)=4\sin^2u\cos^2u=\sin^2(2u).
\]
The angle derivatives on $(0,1)$ are
\begin{equation}
\label{eq:lower:angle-derivatives}
\operatorname{ang}'(x)=\frac1{\sqrt{1-x}}\frac1{2\sqrt x}=\frac1{2\sqrt{x(1-x)}},\quad
\operatorname{ang}''(x)=-\frac{1-2x}{4[x(1-x)]^{3/2}}.
\end{equation}

\begin{lemma}[Comparison of scalar recurrences]
\label{lem:lower:recurrence-comparison}
Let $s_0=\bar s_0=0$, $s_t=(1-a_t)s_{t-1}+b_t$, and $\bar s_t=(1-\bar a_t)\bar s_{t-1}+\bar b_t$ for $t\in[T]$. If $A_{\mathrm{rec}}\ge1$, $S,u,v\ge0$, and
\[
|1-a_t|\le A_{\mathrm{rec}},\quad |\bar s_{t-1}|\le S,\quad
|a_t-\bar a_t|\le u,\quad |b_t-\bar b_t|\le v,
\]
then $|s_t-\bar s_t|\le(Su+v)\sum_{j=0}^{t-1}A_{\mathrm{rec}}^j\le(Su+v)TA_{\mathrm{rec}}^{T-1}$.
\end{lemma}

\begin{proof}
For $d_t=|s_t-\bar s_t|$,
\[
\begin{aligned}
s_t-\bar s_t&=(1-a_t)(s_{t-1}-\bar s_{t-1})
+(\bar a_t-a_t)\bar s_{t-1}+b_t-\bar b_t,\\
d_t&\le A_{\mathrm{rec}}d_{t-1}+Su+v
\le A_{\mathrm{rec}}^td_0+(Su+v)\sum_{j=0}^{t-1}A_{\mathrm{rec}}^j
\le(Su+v)TA_{\mathrm{rec}}^{T-1}.
\end{aligned}
\]
\end{proof}

\begin{proof}[Proof of Lemma~\ref{lem:delta-scalar-program}]
Fix $K,n,T$ with $Kn\le T$ and $\eta>0$. Set $\omega=\min\{1/4,\eta/4\}$ and $I_b=\{(b-1)n+1,\ldots,bn\}$. For $A\ge16$, define
\begin{equation}
\label{eq:lower:inverse-branch}
\Psi_A(x)=Ax(2-x)(1-x)^2,\quad
\phi_A(u)=1-\sqrt{\frac{1+\sqrt{1-4u/A}}2},\quad u\in[0,1].
\end{equation}
Choose $A_K,\ldots,A_1$ in this order by
\[
A_b=\max\left(\left\{16,(2/\omega)^4\right\}\cup
\left\{\left(\frac2{\omega\varepsilon_k}\prod_{\ell=b+1}^{k-1}2A_\ell\right)^2:b<k\le K\right\}\right),
\quad \varepsilon_b=A_b^{-3/4}.
\]
For each fixed coefficient program $(c_t)_{t=1}^T\in[-1,1]^T$, put
\[
u_{t,b}=1-\varepsilon_b/2+\varepsilon_bc_t/2,\quad
\tau_t=\phi_{A_1}\circ\cdots\circ\phi_{A_{b-1}}(u_{t,b})\quad(t\in I_b),
\]
and $\tau_t=0$ for $t>Kn$. Define $x_{t,1}=\tau_t$, $x_{t,k+1}=\Psi_{A_k}(x_{t,k})$, and $v_k(x)=1+2(x-1)/\varepsilon_k$.

For $0\le x\le1/A\le1/16$,
\[
\begin{aligned}
\Psi_A'(x)&=A(2-10x+12x^2-4x^3)
\ge A(2-10/16-4/16^3)=1407A/1024>0,\\
\Psi_A(0)&=0,\quad
\Psi_A(1/A)=(2-1/A)(1-1/A)^2
\ge(31/16)(15/16)^2=6975/4096>1.
\end{aligned}
\]
Its increasing inverse on $[0,1]$ therefore takes values in $[0,1/A]$. Solving $q=x(2-x)$ and $u=Aq(1-q)$ on $0\le q\le2/A<1/2$ gives
\[
q=\frac{1-\sqrt{1-4u/A}}2,\quad
x=1-\sqrt{1-q}=\phi_A(u),\quad \Psi_A(\phi_A(u))=u.
\]
The selected scales satisfy
\[
2A_b^{-1/4}\le\omega,\quad
\varepsilon_b\le(\omega/2)^3,\quad
A_b^{-1/2}\prod_{\ell=b+1}^{k-1}2A_\ell\le\omega\varepsilon_k/2\quad(b<k).
\]
For $t\in I_b$, the inverse identities give $x_{t,b}=u_{t,b}\in[1-\varepsilon_b,1]$ and
\[
0\le x_{t,k}\le A_k^{-1}\quad(k<b),\quad
v_b(x_{t,b})=1+2(-\varepsilon_b/2+\varepsilon_bc_t/2)/\varepsilon_b=c_t.
\]
Since $0\le\Psi_A(x)\le2Ax$ on $[0,1]$,
\[
\begin{aligned}
x_{t,b+1}&=A_bx_{t,b}(2-x_{t,b})(1-x_{t,b})^2
\le A_b\varepsilon_b^2=A_b^{-1/2},\\
x_{t,k}&\le A_b^{-1/2}\prod_{\ell=b+1}^{k-1}2A_\ell
\le\omega\varepsilon_k/2<1\quad(k>b).
\end{aligned}
\]
The last inequality maintains the domain $[0,1]$ in the induction. On this domain, $|v_k(x)|\le2/\varepsilon_k$. Thus
\[
\begin{aligned}
k<b:\quad |x_{t,k}^2|&\le A_k^{-2}\le(\omega/2)^8\le\omega,\\
|x_{t,k}v_k(x_{t,k})|&\le2/(A_k\varepsilon_k)=2A_k^{-1/4}\le\omega,\\
k=b:\quad |x_{t,b}^2-1|&\le2\varepsilon_b\le\omega^3/4\le\omega,\\
|x_{t,b}c_t-c_t|&\le\varepsilon_b\le\omega,\\
k>b:\quad |x_{t,k}^2|&\le\omega^2\varepsilon_k^2/4\le\omega,\\
|x_{t,k}v_k(x_{t,k})|&\le2x_{t,k}/\varepsilon_k\le\omega.
\end{aligned}
\]
For $t>Kn$, $x_{t,k}=0$ and both errors are zero. Since $\omega<\eta$, the claim follows.
\end{proof}

\begin{lemma}[Alternating delta updates]
\label{lem:delta-projections}
Let $r\ge2$, $n\ge1$, and let $\mathbf k,\mathbf u_\ast\in\mathbb R^r$ be unit vectors with $\rho=\mathbf k^\top\mathbf u_\ast\in(0,1)$. Put $\lambda=\rho^2$ and $\boldsymbol\xi=\mathbf k-\rho\mathbf u_\ast$. For real coefficients $a_1,\ldots,a_n$, define $\mathbf S_0=\mathbf0_{r\times r}$ and
\[
\mathbf S_{2t-1}=\mathbf S_{2t-2}(\mathbf I_r-\mathbf k\mathbf k^\top)+a_t\mathbf e\mathbf k^\top,
\quad
\mathbf S_{2t}=\mathbf S_{2t-1}(\mathbf I_r-\mathbf u_\ast\mathbf u_\ast^\top),\quad t\in[n].
\]
Then
\[
\begin{aligned}
\mathbf S_{2t}&=\left(\sum_{u=1}^ta_u\lambda^{t-u}\right)\mathbf e\boldsymbol\xi^\top\quad(0\le t\le n),\\
\mathbf S_{2n-1}\mathbf u_\ast&=\rho\left(a_n-(1-\lambda)\sum_{u=1}^{n-1}a_u\lambda^{n-1-u}\right)\mathbf e,\\
\mathbf S_{2n}\mathbf k&=(1-\lambda)\left(\sum_{u=1}^na_u\lambda^{n-u}\right)\mathbf e.
\end{aligned}
\]
\end{lemma}

\begin{proof}
Set $\mathbf P_{\mathbf k}=\mathbf I_r-\mathbf k\mathbf k^\top$, $\mathbf P_\ast=\mathbf I_r-\mathbf u_\ast\mathbf u_\ast^\top$, $x_0=0$, and $x_t=\sum_{u=1}^ta_u\lambda^{t-u}$. Then
\[
\begin{aligned}
\boldsymbol\xi^\top\mathbf k&=1-\rho^2=1-\lambda,&
\boldsymbol\xi^\top\mathbf u_\ast&=\rho-\rho=0,\\
\mathbf k^\top\mathbf P_\ast&=\mathbf k^\top-\rho\mathbf u_\ast^\top=\boldsymbol\xi^\top,&
\mathbf u_\ast^\top\mathbf P_\ast&=\mathbf0^\top,\\
\boldsymbol\xi^\top\mathbf P_{\mathbf k}
&=\boldsymbol\xi^\top-(1-\lambda)\mathbf k^\top
=\lambda\mathbf k^\top-\rho\mathbf u_\ast^\top,\\
\boldsymbol\xi^\top\mathbf P_{\mathbf k}\mathbf P_\ast&=\lambda\boldsymbol\xi^\top,&
\boldsymbol\xi^\top\mathbf P_{\mathbf k}\mathbf u_\ast&=\lambda\rho-\rho=-\rho(1-\lambda),\\
x_t&=\lambda\sum_{u=1}^{t-1}a_u\lambda^{t-1-u}+a_t=\lambda x_{t-1}+a_t.
\end{aligned}
\]
Starting from $\mathbf S_0=x_0\mathbf e\boldsymbol\xi^\top$, induction gives
\[
\begin{aligned}
\mathbf S_{2t}
&=(x_{t-1}\mathbf e\boldsymbol\xi^\top\mathbf P_{\mathbf k}+a_t\mathbf e\mathbf k^\top)\mathbf P_\ast
=(\lambda x_{t-1}+a_t)\mathbf e\boldsymbol\xi^\top=x_t\mathbf e\boldsymbol\xi^\top,\\
\mathbf S_{2n-1}\mathbf u_\ast
&=x_{n-1}\mathbf e\boldsymbol\xi^\top\mathbf P_{\mathbf k}\mathbf u_\ast+a_n\rho\mathbf e
=\rho[a_n-(1-\lambda)x_{n-1}]\mathbf e,\\
\mathbf S_{2n}\mathbf k&=x_n\mathbf e(\boldsymbol\xi^\top\mathbf k)=(1-\lambda)x_n\mathbf e.
\end{aligned}
\]
Substituting the definition of $x_t$ gives all three formulas.
\end{proof}

\subsection{A Storage and Recovery Block}
\label{app:lower:storage}

Until Subsection~\ref{app:lower:scalar}, assume $d\ge2$ and set $p=M=\max\{1,\lfloor d/8\rfloor\}$ and $\mathbf J=[\mathbf e_1^{(d)},\ldots,\mathbf e_M^{(d)}]\in\mathbb R^{d\times M}$. The following bounds will be used without repeating their verification:
\[
\begin{aligned}
p=M&\ge d/16
&&\text{since }p=1\ (2\le d\le15),\quad p\ge d/8-1\ge d/16\ (d\ge16),\\
pM&\ge d^2/256,\quad \mathbf J^\top\mathbf J=\mathbf I_M,\\
p+M+2&=4\le d\ (4\le d\le7),&
p+M+2&\le d/4+2\le d\ (d\ge8),\\
p+2M+2&=5\le d\ (5\le d\le7),&
p+2M+2&\le3d/8+2\le d\ (d\ge8).
\end{aligned}
\]

\begin{lemma}[Storage and program recovery]
\label{lem:lower:storage-recovery}
For a positive integer $E$, set $m_{\mathrm{rec}}=\lceil\log(E+1)\rceil+1$, $Q=F^{\circ m_{\mathrm{rec}}}$, and
\[
\alpha_a=\sin^2(\pi a/2^{m_{\mathrm{rec}}}),\quad
\gamma_a=\frac{4^{m_{\mathrm{rec}}-1}}{\alpha_a(1-\alpha_a)},\quad a\in[E].
\]
There are positive constants $C_P,C_Q,\delta_{\mathrm{dom}}$, independent of the codes, with the following property. For every fixed scale $0<\delta_{\mathrm{in}}\le\delta_{\mathrm{dom}}$ and arbitrary codes $\vartheta_{a,s,i}\in(0,1)$, there are $\ell_0=2E+m_{\mathrm{rec}}+1$ layers that simultaneously handle all programs $\boldsymbol\tau=(\tau_1,\ldots,\tau_T)^\top\in[0,1]^T$. Their admissible input sequences are
\[
\begin{aligned}
\xi_t&=\alpha_a+\delta_{\mathrm{in}}\sqrt{\tau_t/\gamma_a},\quad
\mathbf u_t=\mathbf1\{t=1\}\mathbf e_i^{(p)},\quad \mathbf w=\mathbf e_s^{(M)},\\
\mathbf x_t&=
\begin{cases}
(0,\xi_t,\mathbf u_t^\top,\mathbf w^\top,\mathbf0_{d-p-M-2}^\top)^\top,&d\ge4,\\
(0,\xi_t,\mathbf0_{d-2}^\top)^\top,&d=2,3,
\end{cases}
\end{aligned}
\]
where $(a,s,i)\in[E]\times[M]\times[p]$. Denote this sequence by $\mathbf X_{a,s,i}(\boldsymbol\tau,\delta_{\mathrm{in}})$. The first two output coordinates, denoted by $Z_t^0,H_t^0$, satisfy
\begin{equation}
\label{eq:lower:initial-errors}
|Z_t^0-\vartheta_{a,s,i}|\le C_P\delta_{\mathrm{in}},\quad
|H_t^0-\tau_t|\le C_Q\delta_{\mathrm{in}}.
\end{equation}
Different addresses occupy disjoint input intervals. Only the storage coefficients depend on the codes.
\end{lemma}

\begin{proof}
Fix $E$. Define the Lagrange polynomials $L_a(x)=\prod_{b\ne a}(x-\alpha_b)/(\alpha_a-\alpha_b)$, and write $Q(x)=\sum_{\nu=0}^{D_{\mathrm{rec}}}q_\nu x^\nu$, where $D_{\mathrm{rec}}=2^{m_{\mathrm{rec}}}$. Choose all constants by
\[
\begin{aligned}
b_{a,u}&=\sum_{\nu=u}^{D_{\mathrm{rec}}}q_\nu\binom{\nu}{u}\alpha_a^{\nu-u}
\quad(0\le u\le D_{\mathrm{rec}}),\\
\gamma_{\min}&=\min_a\gamma_a,\quad
g_\alpha=\min\bigl(\{1-\alpha_E\}\cup\{\alpha_{a+1}-\alpha_a:a<E\}\bigr),\\
M_P&=1+\sum_{a=1}^E\max_{x\in[0,1]}|L_a'(x)|,\quad
C_P=M_P/\sqrt{\gamma_{\min}},\quad
\delta_{\mathrm{dom}}=g_\alpha\sqrt{\gamma_{\min}}/4,\\
C_Q&=1+\max_a\left(\gamma_a^{-3/2}\sum_{u=3}^{D_{\mathrm{rec}}}|b_{a,u}|\right).
\end{aligned}
\]
For the prescribed codes, use Lagrange interpolation to define the coefficient matrices $\mathbf C_b\in\mathbb R^{M\times p}$ by
\[
P_{s,i}(x)=\sum_{a=1}^E\vartheta_{a,s,i}L_a(x)
=\sum_{b=1}^E(\mathbf C_b)_{s,i}x^{E-b}.
\]
For each $b\in[E]$, layer $2b-1$ multiplies coordinate $1$ by coordinate $2$. For $d\ge4$, layer $2b$ uses
\[
\mathbf k_t^h=\mathbf R_h\mathbf J\mathbf C_b\mathbf u_t,\quad
\mathbf q_t^h=\mathbf R_h\mathbf J\mathbf w,\quad
\mathbf v_t^h=\mathbf e,\quad \beta_t^h=1,\quad
\mathbf O=\mathbf e_{\mathrm{out}}\mathbf g^\top.
\]
For $d=2,3$, it instead adds the scalar $(\mathbf C_b)_{1,1}$ pointwise. The next $m_{\mathrm{rec}}$ layers apply $F$ to coordinate $2$, followed by its rescaling by $\delta_{\mathrm{in}}^{-2}$. These operations are supplied by Lemma~\ref{lem:delta-pointwise}.

To verify the construction, first note that $2^{m_{\mathrm{rec}}-1}\ge E+1>E$, hence $0<\alpha_1<\cdots<\alpha_E<1$. Eq.~\eqref{eq:lower:logistic-identities} gives $Q(x)=\sin^2(2^{m_{\mathrm{rec}}}\operatorname{ang}(x))$. Using Eq.~\eqref{eq:lower:angle-derivatives},
\[
\begin{aligned}
Q(\alpha_a)&=\sin^2(\pi a)=0,\\
Q'(x)&=2^{m_{\mathrm{rec}}}\sin(2^{m_{\mathrm{rec}}+1}\operatorname{ang}(x))\operatorname{ang}'(x),\quad Q'(\alpha_a)=0,\\
Q''(x)&=2^{2m_{\mathrm{rec}}+1}\cos(2^{m_{\mathrm{rec}}+1}\operatorname{ang}(x))(\operatorname{ang}'(x))^2
+2^{m_{\mathrm{rec}}}\sin(2^{m_{\mathrm{rec}}+1}\operatorname{ang}(x))\operatorname{ang}''(x),\\
Q''(\alpha_a)/2&=2^{2m_{\mathrm{rec}}}(\operatorname{ang}'(\alpha_a))^2
=\frac{4^{m_{\mathrm{rec}}-1}}{\alpha_a(1-\alpha_a)}=\gamma_a.
\end{aligned}
\]
Consequently, $b_{a,0}=b_{a,1}=0$, $b_{a,2}=\gamma_a$, and the binomial formula gives
\[
Q(\alpha_a+h)=\sum_{\nu=0}^{D_{\mathrm{rec}}}q_\nu
\sum_{u=0}^\nu\binom{\nu}{u}\alpha_a^{\nu-u}h^u
=\sum_{u=0}^{D_{\mathrm{rec}}}b_{a,u}h^u
=\gamma_ah^2+\sum_{u=3}^{D_{\mathrm{rec}}}b_{a,u}h^u.
\]
For $h=\delta_{\mathrm{in}}\sqrt{\tau_t/\gamma_a}$,
\[
0\le h\le\delta_{\mathrm{in}}/\sqrt{\gamma_{\min}}\le g_\alpha/4<1/4,
\quad 0<\alpha_a+h<1.
\]
The address intervals are disjoint, and
\[
\begin{aligned}
|\delta_{\mathrm{in}}^{-2}Q(\xi_t)-\tau_t|
&\le\delta_{\mathrm{in}}^{-2}|h|^3\sum_{u=3}^{D_{\mathrm{rec}}}|b_{a,u}|
\le\delta_{\mathrm{in}}\gamma_a^{-3/2}\sum_{u=3}^{D_{\mathrm{rec}}}|b_{a,u}|
\le C_Q\delta_{\mathrm{in}},\\
|P_{s,i}'(x)|&\le\sum_a|\vartheta_{a,s,i}|\,|L_a'(x)|\le M_P,\\
|P_{s,i}(\xi_t)-\vartheta_{a,s,i}|
&=\left|\int_{\alpha_a}^{\xi_t}P_{s,i}'(x)\,dx\right|
\le M_P|h|\le C_P\delta_{\mathrm{in}}.
\end{aligned}
\]
Finally, in a storage addition layer with $d\ge4$,
\[
\begin{aligned}
\mathbf S_1^h&=\mathbf e(\mathbf R_h\mathbf J\mathbf C_b\mathbf e_i^{(p)})^\top,\quad
\mathbf k_t^h=\mathbf0\ (t\ge2),\quad \mathbf S_t^h=\mathbf S_1^h,\\
\sum_h\mathbf e^\top\mathbf S_t^h\mathbf q_t^h
&=(\mathbf C_b\mathbf e_i^{(p)})^\top\mathbf J^\top
\left(\sum_h\mathbf R_h^\top\mathbf R_h\right)\mathbf J\mathbf e_s^{(M)}\\
&=(\mathbf C_b\mathbf e_i^{(p)})^\top\mathbf J^\top\mathbf J\mathbf e_s^{(M)}
=(\mathbf C_b)_{s,i}.
\end{aligned}
\]
This addition is immediate for $d=2,3$. Writing $\zeta_t^\ell=(\mathbf z_t^\ell)_1$, $\chi_t^\ell=(\mathbf z_t^\ell)_2$, induction from $\zeta_t^0=0$ gives
\[
\zeta_t^{2b}=\xi_t\zeta_t^{2b-2}+(\mathbf C_b)_{s,i}
=\xi_t\sum_{u=1}^{b-1}(\mathbf C_u)_{s,i}\xi_t^{b-1-u}+(\mathbf C_b)_{s,i}
=\sum_{u=1}^b(\mathbf C_u)_{s,i}\xi_t^{b-u}.
\]
Thus $Z_t^0=P_{s,i}(\xi_t)$ and $H_t^0=\delta_{\mathrm{in}}^{-2}Q(\xi_t)$, proving Eq.~\eqref{eq:lower:initial-errors}.
\end{proof}

\subsection{The Multilayer Construction for $d\ge2$}
\label{app:lower:multilayer}

Assume $L\ge8$. Set $E=K=\lfloor L/8\rfloor$, use the constants from Lemma~\ref{lem:lower:storage-recovery} and the codebook margins in Eq.~\eqref{eq:lower:code-margin}, and put $\ell_k=\ell_0+3k$. The layer budget follows from
\[
E=K\ge L/16,\quad E+1\le(1+1)^E=2^E,\quad
m_{\mathrm{rec}}+1\le E+2\le3E,\quad
\ell_K=2E+m_{\mathrm{rec}}+1+3K\le8E\le L.
\]

\subsubsection{Programs, scales, inputs, and layers}

For $T\ge2K$, fix
\[
n=\lfloor T/K\rfloor,\quad b_\ast=\lfloor\log n\rfloor,\quad B=Kb_\ast,\quad
\Gamma=\Gamma_B,\quad J_k(j)=\min\{j,kb_\ast\},\quad
\delta_k(j)=J_k(j)-J_{k-1}(j),
\]
for $j\in[B]$ and $k\in[K]$, with $J_0(j)=0$. Let $I_k=\{(k-1)n+1,\ldots,kn\}$ and $\mu_{t,k}=\mathbf1\{t\in I_k\}$. For integers $u\in\{0,\ldots,b_\ast\}$, put $P_u(z)=F^{\circ u}(z)-z$. By Eq.~\eqref{eq:lower:logistic-identities}, $P_u(0)=0$ and $\deg P_u\le2^{b_\ast}\le n$. Choose
\[
\begin{aligned}
R&=\max\bigl(\{1\}\cup\{|a_v^{(n)}(P_u)|:0\le u\le b_\ast,\ v\in[n]\}\bigr),\\
c_{(k-1)n+v}(j)&=a_v^{(n)}(P_{\delta_k(j)})/R\quad(v\in[n]),\quad c_t(j)=0\quad(t>Kn),\\
U&=R+1,\quad A_0=2R+5,\quad C_0=(2R+6)TA_0^{T-1},\quad
\Lambda=1+RC_0,\quad \rho_0=\Gamma/[4(2\Lambda)^K].
\end{aligned}
\]
Apply Lemma~\ref{lem:delta-scalar-program} with $\eta=\rho_0/2$. Use its common $A_k,\varepsilon_k,v_k$ and the explicit inverse-branch programs
\[
\tau_t(j)=\phi_{A_1}\circ\cdots\circ\phi_{A_{k-1}}
(1-\varepsilon_k/2+\varepsilon_kc_t(j)/2)\quad(t\in I_k),\quad
\tau_t(j)=0\quad(t>Kn).
\]
Set $C_\chi=\prod_{k=1}^{K-1}102A_k$, $D_\chi=\max(\{4\}\cup\{11/\varepsilon_k:k\in[K]\})$, and fix
\begin{equation}
\label{eq:lower:delta-long}
\delta_{\mathrm{in}}=\frac12\min\left\{\delta_{\mathrm{dom}},\frac{\rho_0}{C_P},
\frac{\rho_0}{2D_\chi C_\chi C_Q}\right\}.
\end{equation}

For $T<2K$, instead set $B=K$, $\Gamma=\Gamma_B$, $\Lambda=5+11\cdot2^{T+1}$, $\rho_0=\Gamma/[4(2\Lambda)^K]$, and $A=\max\{16,2/\rho_0\}$. Define
\[
G_A(x)=(A+1)x^2-Ax,\quad
g_A(u)=\frac{A+\sqrt{A^2+4(A+1)u}}{2(A+1)},\quad
\tau_t(j)=g_A^{\circ j}(0),
\]
for $u\in[0,1]$, $t\in[T]$, $j\in[B]$. Set $C_\chi=[6(A+1)]^{K-1}$, $D_\chi=1$, and fix
\begin{equation}
\label{eq:lower:delta-short}
\delta_{\mathrm{in}}=\frac12\min\left\{\delta_{\mathrm{dom}},\frac{\rho_0}{C_P},
\frac{\rho_0}{2C_\chi C_Q}\right\}.
\end{equation}

In either case, set $\boldsymbol\tau(j)=(\tau_1(j),\ldots,\tau_T(j))^\top$ and fix
\[
\mathcal A=\{\mathbf X_{a,s,i,j}=\mathbf X_{a,s,i}(\boldsymbol\tau(j),\delta_{\mathrm{in}}):
(a,s,i,j)\in[E]\times[M]\times[p]\times[B]\}.
\]
For arbitrary binary labels $y_{a,s,i,j}$, choose $\vartheta_{a,s,i}=\vartheta((y_{a,s,i,1},\ldots,y_{a,s,i,B})^\top)$ and use the storage block in Lemma~\ref{lem:lower:storage-recovery}. This gives $Z_t^0,H_t^0$ satisfying Eq.~\eqref{eq:lower:initial-errors}. At decoding stage $k$, write $Z_t^k,H_t^k$ for the first two coordinates at depth $\ell_k$. For $T\ge2K$, use head $1$ with
\[
\mathbf k_t=H_t^{k-1}\mathbf e,\quad \mathbf v_t=v_k(H_t^{k-1})\mathbf e,\quad
\mathbf q_t=\mathbf e,\quad \beta_t=Z_t^{k-1},\quad
\mathbf O=R\mathbf e_{\mathrm{out}}\mathbf g_1^\top,
\]
followed by $x\mapsto x(2-x)$ and $x\mapsto A_kx(1-x)$ on coordinate $2$. For $T<2K$, use
\[
\mathbf k_t=\mathbf e,\quad \mathbf v_t=Z_t^{k-1}\mathbf e,\quad
\mathbf q_t=(3-4Z_t^{k-1})\mathbf e,\quad \beta_t=H_t^{k-1},\quad
\mathbf O=\mathbf e_{\mathrm{out}}\mathbf g_1^\top,
\]
followed by $G_A$ on coordinate $2$ and an identity layer. Set all layers after $\ell_K$ to the identity and use $\mathbf a=\mathbf e_{\mathrm{out}}$, $b=-1/2$.

\subsubsection{Verification}

All scales are positive and independent of the labels. Lemma~\ref{lem:lower:storage-recovery} gives admissible inputs and disjoint address intervals. The selectors distinguish $s,i$ when $d\ge4$; for $d=2,3$ these indices are singletons. If $j<j'$ in the long-sequence case, then $\sum_k\delta_k(j)=j<j'=\sum_k\delta_k(j')$, so some increments differ. Since $P_0=0$ and $\deg P_u=2^u$ for positive integers $u$, Eq.~\eqref{eq:horner-coefficients} implies that some coefficient $c_t(j)$ differs. Strict monotonicity of $\phi_A$ and the square-root input map then separates the requests. In the short-sequence case, putting $D_A(u)=\sqrt{A^2+4(A+1)u}$ gives
\[
\begin{aligned}
G_A(g_A(u))&=\frac{(A+D_A(u))^2-2A(A+D_A(u))}{4(A+1)}
=\frac{D_A(u)^2-A^2}{4(A+1)}=u,\\
g_A'(u)&=1/D_A(u)>0,\quad A/(A+1)=g_A(0)\le g_A(u)\le g_A(1)=1,\\
G_A(x)-x&=(A+1)x(x-1)<0\quad(0<x<1),\quad g_A(u)>u\quad(0\le u<1).
\end{aligned}
\]
Thus $g_A^{\circ j}(0)$ are distinct, and $|\mathcal A|=EpMB$ in both cases.

For long sequences, let $x_{t,1}=\tau_t(j)$, $x_{t,k+1}=\Psi_{A_k}(x_{t,k})$. For short sequences, let $x_{t,1}=\tau_t(j)$, $x_{t,k+1}=G_A(x_{t,k})$, and $\mu_k=\mathbf1\{k\le j\}$. The inverse identities give
\[
x_{t,k}=\begin{cases}g_A^{\circ(j-k+1)}(0),&k\le j,\\0,&k>j,\end{cases}
\quad |x_{t,k}-\mu_k|\le1/(A+1)<\rho_0/2.
\]
For both programs, $x_{t,k}\in[0,1]$. On $[-1,2]$,
\[
|\Psi_A'(x)|\le A(2+10|x|+12|x|^2+4|x|^3)\le102A,\quad
|G_A'(x)|\le4(A+1)+A\le6(A+1).
\]
Put $\mathscr L_k=102A_k$ in the long-sequence case and $\mathscr L_k=6(A+1)$ otherwise, and let $\Delta_k=\max_t|H_t^{k-1}-x_{t,k}|$. Whenever $\Delta_k<1$, the fundamental theorem of calculus gives
\[
\Delta_{k+1}\le\mathscr L_k\Delta_k,\quad
\Delta_k\le\left(\prod_{u=1}^{k-1}\mathscr L_u\right)C_Q\delta_{\mathrm{in}}
\le C_\chi C_Q\delta_{\mathrm{in}}\le\rho_0/(4D_\chi)<1.
\]
The initial bound is Eq.~\eqref{eq:lower:initial-errors}; induction therefore maintains the domain condition. By Eq.~\eqref{eq:scalar-delta-head}, the actual long-sequence recursion is
\[
\begin{aligned}
a_{t,k}&=(H_t^{k-1})^2,\quad b_{t,k}=H_t^{k-1}v_k(H_t^{k-1}),\\
\sigma_0^k&=0,\quad \sigma_t^k=(1-Z_t^{k-1}a_{t,k})\sigma_{t-1}^k+Z_t^{k-1}b_{t,k},\\
Z_t^k&=Z_t^{k-1}+R\sigma_t^k,\quad H_t^k=\Psi_{A_k}(H_t^{k-1}).
\end{aligned}
\]
On $[-1,2]$,
\[
|(x^2)'|\le4\le D_\chi,\quad
|(xv_k(x))'|=|1-2/\varepsilon_k+4x/\varepsilon_k|
\le1+10/\varepsilon_k\le11/\varepsilon_k\le D_\chi.
\]
Lemma~\ref{lem:delta-scalar-program} and the preceding bounds imply
\[
|a_{t,k}-\mu_{t,k}|<\rho_0/4+\rho_0/2<\rho_0,\quad
|b_{t,k}-\mu_{t,k}c_t(j)|<\rho_0/4+\rho_0/2<\rho_0.
\]
For short sequences, $|H_t^{k-1}-\mu_k|<\rho_0/4+\rho_0/2<\rho_0$, and the actual recursion is
\[
\begin{aligned}
\sigma_0^k&=0,\quad \sigma_t^k=(1-H_t^{k-1})\sigma_{t-1}^k+H_t^{k-1}Z_t^{k-1},\\
Z_t^k&=Z_t^{k-1}+(3-4Z_t^{k-1})\sigma_t^k,\quad H_t^k=G_A(H_t^{k-1}).
\end{aligned}
\]

For a selected code $\vartheta$, define the ideal long-sequence arrays by
\[
\bar Z_t^0=\vartheta,\quad \bar\sigma_0^k=0,\quad
\bar\sigma_t^k=(1-\bar Z_t^{k-1}\mu_{t,k})\bar\sigma_{t-1}^k
+\bar Z_t^{k-1}\mu_{t,k}c_t(j),\quad
\bar Z_t^k=\bar Z_t^{k-1}+R\bar\sigma_t^k.
\]
Inductively suppose $\bar Z_t^{k-1}=z:=F^{\circ J_{k-1}(j)}(\vartheta)\in(0,1)$ for $t\ge(k-1)n$. Before $I_k$ the new state is zero. On $I_k$, put $w_u=\bar\sigma_{(k-1)n+u}^k$, $w_0=0$. Lemma~\ref{lem:delta-polynomial} gives
\[
\begin{aligned}
w_u&=(1-z)w_{u-1}+za_u^{(n)}(P_{\delta_k(j)})/R,\\
Rw_u&=z\sum_{v=1}^ua_v^{(n)}(P_{\delta_k(j)})(1-z)^{u-v},\quad
Rw_n=P_{\delta_k(j)}(z),\\
|w_u|&\le(1-z)|w_{u-1}|+z|c_{(k-1)n+u}(j)|\le(1-z)+z=1.
\end{aligned}
\]
After $I_k$ the state remains $w_n$, so
\[
\bar Z_t^k=z+Rw_n=z+P_{\delta_k(j)}(z)
=F^{\circ\delta_k(j)}(z)=F^{\circ J_k(j)}(\vartheta)\quad(t\ge kn).
\]
Before $I_k$ the preceding bound is preserved; on $I_k$, $|\bar Z_t^k|\le1+R=U$. Thus
\begin{equation}
\label{eq:lower:ideal-bounds}
|\bar Z_t^k|\le U,\quad |\bar\sigma_t^k|\le1,\quad
\bar Z_T^K=F^{\circ j}(\vartheta).
\end{equation}
For short sequences, define $\bar Z_t^0=\vartheta$, $\bar\sigma_0^k=0$, and
\[
\bar\sigma_t^k=(1-\mu_k)\bar\sigma_{t-1}^k+\mu_k\bar Z_t^{k-1},\quad
\bar Z_t^k=\bar Z_t^{k-1}+(3-4\bar Z_t^{k-1})\bar\sigma_t^k.
\]
Then $\bar\sigma_t^k=0$ if $\mu_k=0$ and $\bar\sigma_t^k=\bar Z_t^{k-1}$ otherwise, giving
\[
\bar Z_t^k=F^{\circ\min\{k,j\}}(\vartheta)\in(0,1),\quad
|\bar\sigma_t^k|\le1,\quad \bar Z_T^K=F^{\circ j}(\vartheta).
\]

Let $e_k=\max_t|Z_t^k-\bar Z_t^k|$ and $d_t^k=|\sigma_t^k-\bar\sigma_t^k|$. Initially $e_0\le C_P\delta_{\mathrm{in}}\le\rho_0$. Assume $e_{k-1}\le1$. For long sequences, Eq.~\eqref{eq:lower:ideal-bounds} gives $|Z_t^{k-1}|\le U+1$, $|a_{t,k}|,|b_{t,k}|\le2$, and $|1-Z_t^{k-1}a_{t,k}|\le A_0$. For either pair $(v,\bar v)=(a_{t,k},\mu_{t,k})$ or $(b_{t,k},\mu_{t,k}c_t(j))$,
\[
|Z_t^{k-1}v-\bar Z_t^{k-1}\bar v|
\le|v|\,|Z_t^{k-1}-\bar Z_t^{k-1}|+|\bar Z_t^{k-1}|\,|v-\bar v|
\le2e_{k-1}+U\rho_0.
\]
Lemma~\ref{lem:lower:recurrence-comparison} with $S=1$ gives
\[
\begin{aligned}
d_t^k&\le(4e_{k-1}+2U\rho_0)TA_0^{T-1}
\le(4+2U)TA_0^{T-1}(e_{k-1}+\rho_0)=C_0(e_{k-1}+\rho_0),\\
e_k&\le e_{k-1}+R\max_t d_t^k
\le e_{k-1}+RC_0(e_{k-1}+\rho_0)\le\Lambda(e_{k-1}+\rho_0).
\end{aligned}
\]
For short sequences, $|Z_t^{k-1}|,|H_t^{k-1}|,|1-H_t^{k-1}|\le2$, and
\[
|H_t^{k-1}Z_t^{k-1}-\mu_k\bar Z_t^{k-1}|
\le|H_t^{k-1}|e_{k-1}+|H_t^{k-1}-\mu_k|\,|\bar Z_t^{k-1}|
\le2e_{k-1}+\rho_0.
\]
The comparison lemma with $A_{\mathrm{rec}}=2$, $S=1$ yields
\[
d_t^k\le2(e_{k-1}+\rho_0)\sum_{u=0}^{t-1}2^u
=2(e_{k-1}+\rho_0)(2^t-1)\le2^{T+1}(e_{k-1}+\rho_0).
\]
For the residual outputs,
\[
\begin{aligned}
Z_t^k-\bar Z_t^k
&=Z_t^{k-1}-\bar Z_t^{k-1}
+(3-4Z_t^{k-1})(\sigma_t^k-\bar\sigma_t^k)
-4(Z_t^{k-1}-\bar Z_t^{k-1})\bar\sigma_t^k,\\
e_k&\le5e_{k-1}+11\max_t d_t^k
\le(5+11\cdot2^{T+1})(e_{k-1}+\rho_0)=\Lambda(e_{k-1}+\rho_0).
\end{aligned}
\]
In both cases, induction closes the assumed error bound:
\[
e_k\le\Lambda[(2\Lambda)^{k-1}+1]\rho_0
\le(2\Lambda)^k\rho_0\le(2\Lambda)^K\rho_0=\Gamma/4<1.
\]
Hence $|Z_T^K-F^{\circ j}(\vartheta_{a,s,i})|\le\Gamma/4$, and
\[
\begin{aligned}
(2y_{a,s,i,j}-1)f_{\boldsymbol\theta}(\mathbf X_{a,s,i,j})
&=(2y_{a,s,i,j}-1)(F^{\circ j}(\vartheta_{a,s,i})-1/2)\\
&\quad+(2y_{a,s,i,j}-1)(Z_T^K-F^{\circ j}(\vartheta_{a,s,i}))\\
&\ge\Gamma-|Z_T^K-F^{\circ j}(\vartheta_{a,s,i})|\ge3\Gamma/4>0.
\end{aligned}
\]
Thus $\mathcal A$ is shattered.

For $T<2K$, $T/L<2K/L\le1/4$, so $\log(2+T/L)<2$ and $B=K\ge(L/32)\log(2+T/L)$. For $T\ge2K$,
\[
T/L\le T/K<n+1\le2^{b_\ast+1},\quad
\log(2+T/L)\le\log(2+2^{b_\ast+1})\le b_\ast+2\le3b_\ast,
\]
and $B=Kb_\ast\ge(L/48)\log(2+T/L)$. Using Eq.~\eqref{eq:lower:parameter-budget},
\begin{equation}
\label{eq:lower:multilayer-final}
\begin{aligned}
\operatorname{VCdim}(\mathcal H_{L,d,r,T})
&\ge EpMB\ge\frac{Ld^2}{4096}\frac L{48}\log(2+T/L)\\
&=\frac{L^2d^2}{196608}\log(2+T/L)
\ge\frac{WL}{2162688}\log(2+T/L)
\ge2^{-22}WL\log(2+T/L).
\end{aligned}
\end{equation}

\subsection{Single-Layer Constructions for $d\ge2$}
\label{app:lower:single}

\subsubsection{Sequences of length at most four}

Assume $T\le4$. For $d\ge5$, fix the $pM$ inputs with $\mathbf u_t=\mathbf1\{t=1\}\mathbf e_i^{(p)}$, $\mathbf w=\mathbf e_s^{(M)}$, and
\[
\mathbf x_t=(0,\mathbf u_t^\top,\mathbf w^\top,\mathbf0_{d-p-M-1}^\top)^\top.
\]
For arbitrary binary labels $y_{s,i}$, put $C_{s,i}=(1+2y_{s,i})/4$ and $\mathbf C=(C_{s,i})_{s,i}$. Use $\mathbf k_t^h=\mathbf R_h\mathbf J\mathbf C\mathbf u_t$, $\mathbf q_t^h=\mathbf R_h\mathbf J\mathbf w$, $\mathbf v_t^h=\mathbf e$, $\beta_t^h=1$, $\mathbf O=\mathbf e_{\mathrm{out}}\mathbf g^\top$, and readout $\mathbf a=\mathbf e_{\mathrm{out}}$, $b=-1/2$. The state calculation in Lemma~\ref{lem:lower:storage-recovery}, with $\mathbf C_b$ replaced by $\mathbf C$, gives
\[
f_{\boldsymbol\theta}(\mathbf X_{s,i})
=\sum_h\mathbf e^\top\mathbf S_T^h\mathbf q_T^h-1/2
=C_{s,i}-1/2=(2y_{s,i}-1)/4.
\]
The selectors distinguish all inputs. For $d=2,3,4$, $p=M=1$; fix the single zero input, set $\mathbf O=\mathbf0$, $\mathbf a=\mathbf0_d$, and choose readout bias $b=2y-1$. Thus, in both cases,
\[
\operatorname{VCdim}(\mathcal H_{1,d,r,T})\ge pM\ge d^2/256
\ge(d^2/1024)\log(2+T),\quad \log(2+T)\le\log6<4.
\]

\subsubsection{Scalar heads and longer sequences}

Assume $r=1$ and $T\ge5$. Set $B_0=\lfloor\log T\rfloor$ and define
\[
a_{t,j}^{\mathrm{sc}}=a_t^{(T)}(F^{\circ j}),\quad
R=\max\bigl(\{1\}\cup\{|a_{t,j}^{\mathrm{sc}}|:t\in[T],\ j\in[B_0]\}\bigr).
\]
For $(s,i,j)\in[M]\times[p]\times[B_0]$, fix
\[
\mathbf x_t=
\begin{cases}
(0,(\mathbf e_i^{(p)})^\top,(a_{t,j}^{\mathrm{sc}}/R)(\mathbf e_s^{(M)})^\top,
\mathbf0_{d-p-M-1}^\top)^\top,&d\ge5,\\
(0,a_{t,j}^{\mathrm{sc}}/R,\mathbf0_{d-2}^\top)^\top,&d=2,3,4.
\end{cases}
\]
After arbitrary labels are assigned, let $\vartheta_{s,i}\in\mathcal C_{B_0}$ encode their word. For $d\ge5$, set $\mathbf C=(\vartheta_{s,i})_{s,i}$ and use, for $h\in[M]$,
\[
k_t^h=q_t^h=1,\quad \beta_t^h=(\mathbf C\mathbf e_i^{(p)})_h,\quad
v_t^h=\mathbf1\{h=s\}a_{t,j}^{\mathrm{sc}}/R.
\]
These are affine in the displayed selector and coefficient coordinates. For $d=2,3,4$, use head $1$ with constant gate $\vartheta_{1,1}$ and value equal to the second input coordinate; its key and query are one. All other head states are zero. In both cases use $\mathbf O=R\mathbf e_{\mathrm{out}}\mathbf g^\top$, $\mathbf a=\mathbf e_{\mathrm{out}}$, and $b=-1/2$.

Eq.~\eqref{eq:scalar-delta-head} and Lemma~\ref{lem:delta-polynomial}, applied with $z=\vartheta_{s,i}$, give
\[
\begin{aligned}
\sigma_t^s&=(1-\vartheta_{s,i})\sigma_{t-1}^s+\vartheta_{s,i}a_{t,j}^{\mathrm{sc}}/R,
\quad \sigma_0^s=0,\quad \sigma_t^h=0\ (h\ne s),\\
f_{\boldsymbol\theta}(\mathbf X_{s,i,j})
&=R\sigma_T^s-1/2
=\vartheta_{s,i}\sum_{t=1}^Ta_{t,j}^{\mathrm{sc}}(1-\vartheta_{s,i})^{T-t}-1/2
=F^{\circ j}(\vartheta_{s,i})-1/2.
\end{aligned}
\]
The signs are prescribed by the codebook. Each coefficient array is nonzero, and equality of two arrays implies $F^{\circ j}=F^{\circ j'}$, hence $2^j=2^{j'}$ and $j=j'$. The selectors distinguish $s,i$ for $d\ge5$; these indices are singletons otherwise. All $pMB_0$ inputs are therefore distinct and shattered. Since
\[
T<2^{B_0+1},\quad
\log(2+T)\le\log(2+2^{B_0+1})\le B_0+2\le3B_0,
\]
we obtain $pMB_0\ge(d^2/768)\log(2+T)$.

\subsubsection{Vector heads and longer sequences}

Assume $r\ge2$ and $T\ge5$. Set $n=\lfloor(T+1)/2\rfloor$, $B_1=\lfloor\log(n-1)\rfloor$, and $\varepsilon=1/(2M)$. Then $n\ge3$, $B_1\ge1$, and $2^{B_1}\le n-1$. Since $H(r-1)=d(1-1/r)\ge d/2\ge M$, fix distinct pairs $(h_s,j_s)\in[H]\times[r-1]$ for $s\in[M]$. Put
\[
I_h=\{s:h_s=h\},\quad
\mathbf J_\ast=[\mathbf e_{(h_1-1)r+j_1}^{(d)},\ldots,\mathbf e_{(h_M-1)r+j_M}^{(d)}]\in\mathbb R^{d\times M}.
\]
For each $j\in[B_1]$, define all coefficient programs before choosing codes:
\[
\begin{aligned}
G_j(z)&=F^{\circ j}(z/\varepsilon)-1/2=\sum_{q=0}^{n-1}g_{j,q}z^q,\\
a_{n,j}^{\mathrm{odd}}&=\sum_{q=0}^{n-1}g_{j,q},\quad
a_{t,j}^{\mathrm{odd}}=\sum_{q=n-t}^{n-1}g_{j,q}\ (t<n),\quad
a_{t,j}^{\mathrm{even}}=g_{j,n-t}\ (t\in[n]),\\
R&=\max\bigl(\{1\}\cup\{|a_{t,j}^{\mathrm{odd}}|,|a_{t,j}^{\mathrm{even}}|:t\in[n],\ j\in[B_1]\}\bigr).
\end{aligned}
\]
For $d\ge5$, fix, for every $(s,i,j)\in[M]\times[p]\times[B_1]$,
\[
\begin{aligned}
(\mathbf U_{2u-1},\mathbf Y_{2u-1},c_{2u-1})
&=(\mathbf e_i^{(p)},\mathbf0_M,a_{u,j}^{\mathrm{odd}}/R)\quad(u\in[n]),\\
(\mathbf U_{2u},\mathbf Y_{2u},c_{2u})
&=(\mathbf0_p,\mathbf e_s^{(M)},0)\quad(u<n),\\
(\mathbf U_t,\mathbf Y_t,c_t)&=(\mathbf0_p,\mathbf0_M,0)\quad(2n\le t\le T),\\
\mathbf w&=\mathbf e_s^{(M)},\quad
\mathbf x_t=(0,\mathbf U_t^\top,\mathbf Y_t^\top,\mathbf w^\top,c_t,
\mathbf0_{d-p-2M-2}^\top)^\top.
\end{aligned}
\]
For $d=2,3,4$, $s=i=1$. Fix $\mu_t=\mathbf1\{t\text{ is odd}\}$ and
\[
\mathbf x_t=(\mu_t,c_t,\mathbf0_{d-2}^\top)^\top,\quad
c_{2u}=0,\quad
c_{2u-1}=\begin{cases}a_{u,j}^{\mathrm{odd}}/R,&T=2n-1,\\
a_{u,j}^{\mathrm{even}}/R,&T=2n.\end{cases}
\]
These inputs are fixed, have the stated dimensions, and lie in $[-1,1]^d$.

For arbitrary labels, choose $\vartheta_{s,i}\in\mathcal C_{B_1}$ and define $\mathbf A\in\mathbb R^{d\times p}$ by
\[
\mathbf k_{h,i}=\sum_{s\in I_h}\sqrt{\varepsilon\vartheta_{s,i}}\,\mathbf e_{j_s}^{(r)}
+\sqrt{1-\varepsilon\sum_{s\in I_h}\vartheta_{s,i}}\,\mathbf e_r^{(r)},\quad
\mathbf A\mathbf e_i^{(p)}=\operatorname{concat}(\mathbf k_{1,i},\ldots,\mathbf k_{H,i}).
\]
For $d\ge5$, use
\[
\mathbf k_t^h=\mathbf R_h(\mathbf A\mathbf U_t+\mathbf J_\ast\mathbf Y_t),\quad
\mathbf q_t^h=\mathbf R_h\mathbf J_\ast\mathbf w,\quad
\mathbf v_t^h=c_t\mathbf e,\quad \beta_t^h=1,\quad
\mathbf O=R\mathbf e_{\mathrm{out}}\mathbf g^\top,
\]
and readout $\mathbf a=\mathbf e_{\mathrm{out}}$, $b=0$. For $d=2,3,4$, write $\mathbf k=\mathbf k_{h_1,1}$ and $\mathbf u_\ast=\mathbf e_{j_1}^{(r)}$. Use only head $h_1$, with
\[
\begin{aligned}
\mathbf k_t&=(\mathbf k-\mathbf u_\ast)(\mathbf x_t)_1+\mathbf u_\ast,\quad
\mathbf v_t=(\mathbf x_t)_2\mathbf e,\quad \beta_t=1,\\
\mathbf q_t&=\begin{cases}\mathbf u_\ast,&T=2n-1,\\\mathbf k,&T=2n,\end{cases}\quad
\mathbf O=R\mathbf e_{\mathrm{out}}\mathbf g_{h_1}^\top,
\end{aligned}
\]
and readout $\mathbf a=\mathbf e_{\mathrm{out}}$, $b=-\mu_T$. Every displayed projection is affine in the input coordinates.

For verification, first compute the polynomial identities:
\[
\begin{aligned}
G_j(1)-G_j(z)
&=\sum_{q=1}^{n-1}g_{j,q}(1-z^q)
=(1-z)\sum_{q=1}^{n-1}g_{j,q}\sum_{v=0}^{q-1}z^v\\
&=(1-z)\sum_{v=0}^{n-2}\left(\sum_{q=v+1}^{n-1}g_{j,q}\right)z^v
=(1-z)\sum_{u=1}^{n-1}a_{u,j}^{\mathrm{odd}}z^{n-1-u}.
\end{aligned}
\]
Hence
\begin{equation}
\label{eq:projection-program}
G_j(z)=a_{n,j}^{\mathrm{odd}}-(1-z)\sum_{u=1}^{n-1}a_{u,j}^{\mathrm{odd}}z^{n-1-u}
=\sum_{u=1}^na_{u,j}^{\mathrm{even}}z^{n-u}.
\end{equation}
The code-dependent vectors satisfy
\[
0\le\varepsilon\sum_{s\in I_h}\vartheta_{s,i}\le\varepsilon M=1/2,\quad
\|\mathbf k_{h,i}\|^2=\varepsilon\sum_{s\in I_h}\vartheta_{s,i}
+1-\varepsilon\sum_{s\in I_h}\vartheta_{s,i}=1.
\]
For a selected pair $(s,i)$, set $\mathbf k=\mathbf k_{h_s,i}$, $\mathbf u_\ast=\mathbf e_{j_s}^{(r)}$, $\rho=\sqrt{\varepsilon\vartheta_{s,i}}$, and $\lambda=\rho^2=\varepsilon\vartheta_{s,i}$. Then $\mathbf k^\top\mathbf u_\ast=\rho\in(0,1)$, so Lemma~\ref{lem:delta-projections} applies. For $d\ge5$, the query vanishes outside head $h_s$, the selected head alternates between keys $\mathbf k$ and $\mathbf u_\ast$ through position $2n-1$, and a possible last zero key preserves the state. Thus
\[
\begin{aligned}
f_{\boldsymbol\theta}(\mathbf X_{s,i,j})
&=R\mathbf e^\top\mathbf S_{2n-1}^{h_s}\mathbf u_\ast\\
&=\rho\left(a_{n,j}^{\mathrm{odd}}-(1-\lambda)\sum_{u=1}^{n-1}a_{u,j}^{\mathrm{odd}}\lambda^{n-1-u}\right)
=\rho G_j(\lambda)
=\rho(F^{\circ j}(\vartheta_{s,i})-1/2).
\end{aligned}
\]
For $d=2,3,4$, the readout cancels the residual input $\mu_T$. Writing $\mathbf S_t$ for the state of head $h_1$, the same lemma with the odd or even coefficient array gives
\[
f_{\boldsymbol\theta}(\mathbf X_{1,1,j})
=\begin{cases}
R\mathbf e^\top\mathbf S_{2n-1}\mathbf u_\ast=\rho G_j(\lambda),&T=2n-1,\\
R\mathbf e^\top\mathbf S_{2n}\mathbf k=(1-\lambda)G_j(\lambda),&T=2n.
\end{cases}
\]
Both prefactors are positive, so every prescribed label is realized. For $d\ge5$, the selectors determine $s,i$; otherwise these indices are singletons. Equality of two input programs gives equality of their odd or even coefficient arrays, which by Eq.~\eqref{eq:projection-program} implies $G_j=G_{j'}$, $2^j=2^{j'}$, and $j=j'$. Thus all $pMB_1$ inputs are distinct and shattered. Finally,
\[
n-1<2^{B_1+1},\quad n\le2^{B_1+1},\quad T\le2n\le2^{B_1+2},\quad
\log(2+T)\le B_1+3\le4B_1,
\]
and $pMB_1\ge(d^2/1024)\log(2+T)$. All single-layer cases give
\begin{equation}
\label{eq:lower:single-layer-bound}
\operatorname{VCdim}(\mathcal H_{1,d,r,T})\ge\frac{d^2}{1024}\log(2+T),\quad d\ge2.
\end{equation}

\subsection{The Scalar-Width Case}
\label{app:lower:scalar}

In this subsection $d=r=H=1$. Write $a_{\mathrm{out}}$ for the scalar readout coefficient and $\omega_{\mathrm{out}}$ for the scalar output coefficient of a layer.

\begin{lemma}[Scalar storage]
\label{lem:lower:scalar-storage}
For each positive integer $E$, there are addresses $0<\alpha_1<\cdots<\alpha_E<1$, nonzero numbers $d_a=(F^{\circ E})'(\alpha_a)$, and positive constants $\nu_{\max},\rho_{\mathrm{inv}},C_{\mathrm{st}}$ with the following property. If $q_{\mathrm{st}}\in(0,1]$, $0<\nu\le\nu_{\max}$, and $\nu q_{\mathrm{st}}\le\rho_{\mathrm{inv}}$, then $E+1$ pointwise layers can store any $\mathbf w=(w_1,\ldots,w_E)^\top\in[0,1]^E$ so that
\begin{equation}
\label{eq:scalar-width:storage}
\left|\mathcal P_{\mathbf w}\left(\alpha_a+\frac{\nu}{d_a}(\tau+q_{\mathrm{st}}c)\right)
-\tau-q_{\mathrm{st}}(w_a+c)\right|\le C_{\mathrm{st}}\nu
\end{equation}
for $a\in[E]$, $\tau\in[0,1]$, and $c\in[-1,1]$. Here $\mathcal P_{\mathbf w}$ is the scalar function implemented by the layers. The inputs lie in disjoint intervals contained in $(0,1)$; only the layer parameters depend on $\mathbf w$.
\end{lemma}

\begin{proof}
Lemma~\ref{lem:delta-pointwise} gives affine maps and $F(z)$ pointwise. Define $F_b(z)=F(z)+b$ for $b\in\mathbb R$. For $|b|\le1/4$, define $r_\pm(b)=(3\pm\sqrt{9+16b})/8$. Then
\[
z-4(z-r_+(b))(z-r_-(b))=z-4z^2+3z+b=F(z)+b=F_b(z),
\]
so $F_b$ is one pointwise layer. Define
\[
P_{\mathbf b}=F_{b_E}\circ\cdots\circ F_{b_1},\quad \mathbf b=(b_1,\ldots,b_E)^\top\in\mathbb R^E,\quad
\mathcal R=\{\sin^2((2u+1)\pi/2^{E+2}):0\le u<2^E\}.
\]
The $2^E$ points in $\mathcal R$ are distinct, since their angles increase in $(0,\pi/2)$. Eq.~\eqref{eq:lower:logistic-identities} gives
\[
F^{\circ E}(\sin^2((2u+1)\pi/2^{E+2}))=\sin^2((2u+1)\pi/4)=1/2.
\]
Put
\[
D_\ell(x)=\left.\frac{\partial P_{\mathbf b}(x)}{\partial b_\ell}\right|_{\mathbf b=\mathbf0_E}
=\prod_{h=\ell+1}^EF'(F^{\circ(h-1)}(x)),\quad
\deg D_\ell=\sum_{h=\ell+1}^E2^{h-1}=2^E-2^\ell.
\]
If $\sum_\ell c_\ell D_\ell$ vanishes on $\mathcal R$, it has $2^E$ roots and degree at most $2^E-2$, so it is zero. Distinct degrees imply $c_1=\cdots=c_E=0$. Thus $(D_\ell(x))_{x\in\mathcal R,\ell\in[E]}$ has rank $E$. Choose $\alpha_1<\cdots<\alpha_E$ from a nonsingular minor and define
\[
\Phi:\mathbb R^E\to\mathbb R^E,\quad
\Phi(\mathbf b)=(P_{\mathbf b}(\alpha_1)-1/2,\ldots,P_{\mathbf b}(\alpha_E)-1/2)^\top,\quad
d_a=(F^{\circ E})'(\alpha_a).
\]
For $u_a^{\mathrm{addr}}=\arcsin\sqrt{\alpha_a}$,
\[
d_a=\frac{2^E\sin(2^{E+1}u_a^{\mathrm{addr}})}{\sin(2u_a^{\mathrm{addr}})}\ne0,
\quad |\sin(2^{E+1}u_a^{\mathrm{addr}})|=1.
\]
Since $\Phi(\mathbf0_E)=\mathbf0_E$ and its Jacobian is nonsingular there, the inverse function theorem \citep[Theorem~9.24]{rudin1976principles} gives $\rho_{\mathrm{inv}}>0$ and a continuously differentiable map $\mathbf b(\mathbf y)$ on a neighborhood of $[-\rho_{\mathrm{inv}},\rho_{\mathrm{inv}}]^E$ such that $\Phi(\mathbf b(\mathbf y))=\mathbf y$, $\mathbf b(\mathbf0_E)=\mathbf0_E$, and $\|\mathbf b(\mathbf y)\|_\infty\le1/4$.

Using the standard vector norms and induced operator norms, fix
\[
\begin{aligned}
M_b&=\max_{\|\mathbf y\|_\infty\le\rho_{\mathrm{inv}}}\|\mathrm D\mathbf b(\mathbf y)\|_{\infty\to\infty},\\
M_1&=\max_{\substack{\|\mathbf b\|_\infty\le1/4\\a\in[E]}}
\|\nabla_{\mathbf b}P_{\mathbf b}'(\alpha_a)\|_1,\quad
M_2=\max_{\substack{\|\mathbf b\|_\infty\le1/4\\x\in[0,1]}}|P_{\mathbf b}''(x)|,\\
d_{\min}&=\min_a|d_a|,\quad
g_{\mathrm{st}}=\min\bigl(\{\alpha_1,1-\alpha_E\}\cup\{\alpha_{a+1}-\alpha_a:a<E\}\bigr),\\
\nu_{\max}&=\min\{1,d_{\min}g_{\mathrm{st}}/8\},\quad
C_{\mathrm{st}}=1+2M_1M_b/d_{\min}+2M_2/d_{\min}^2.
\end{aligned}
\]
For the prescribed $\nu,q_{\mathrm{st}},\mathbf w$, set $\mathbf b=\mathbf b(\nu q_{\mathrm{st}}\mathbf w)$ and implement
\[
x=\alpha_a+\frac{\nu}{d_a}(\tau+q_{\mathrm{st}}c),\quad
\mathcal P_{\mathbf w}(x)=[P_{\mathbf b}(x)-1/2]/\nu.
\]
The latter uses $E$ maps $F_{b_\ell}$ followed by one affine layer.

For verification, $|x-\alpha_a|\le2\nu/d_{\min}\le g_{\mathrm{st}}/4$, proving admissibility and disjointness. The fundamental theorem of calculus gives
\[
\begin{aligned}
\|\mathbf b(\mathbf y)\|_\infty
&=\left\|\int_0^1\mathrm D\mathbf b(s\mathbf y)\mathbf y\,ds\right\|_\infty
\le M_b\|\mathbf y\|_\infty,\\
|P_{\mathbf b}'(\alpha_a)-d_a|
&=\left|\int_0^1\nabla_{\mathbf b}P_{s\mathbf b}'(\alpha_a)\cdot\mathbf b\,ds\right|
\le M_1\|\mathbf b\|_\infty\le M_1M_b\nu q_{\mathrm{st}}.
\end{aligned}
\]
Put $h=x-\alpha_a$. Taylor's formula with integral remainder yields
\[
\begin{aligned}
|P_{\mathbf b}(\alpha_a+h)-P_{\mathbf b}(\alpha_a)-d_ah|
&\le |P_{\mathbf b}'(\alpha_a)-d_a|\,|h|
+h^2\int_0^1(1-s)|P_{\mathbf b}''(\alpha_a+sh)|\,ds\\
&\le2M_1M_b\nu^2q_{\mathrm{st}}/d_{\min}
+2M_2\nu^2/d_{\min}^2\le C_{\mathrm{st}}\nu^2.
\end{aligned}
\]
Since $P_{\mathbf b}(\alpha_a)=1/2+\nu q_{\mathrm{st}}w_a$ and $d_ah=\nu(\tau+q_{\mathrm{st}}c)$, division by $\nu$ proves Eq.~\eqref{eq:scalar-width:storage}.
\end{proof}

\subsubsection{A single scalar layer}

For $T\ge2$, set $B_0=\lfloor\log T\rfloor$, $a_{t,j}^{\mathrm{sc}}=a_t^{(T)}(F^{\circ j})$ for $t\in[T]$, $j\in[B_0]$, and $R=\max(\{1\}\cup\{|a_{t,j}^{\mathrm{sc}}|:t\in[T],j\in[B_0]\})$. These coefficients exist since $F^{\circ j}(0)=0$ and $2^j\le T$. Fix $x_t^{(j)}=a_{t,j}^{\mathrm{sc}}/R$. After arbitrary labels are assigned, choose their code $\vartheta\in\mathcal C_{B_0}$, use $k=q=1$, $\beta=\vartheta$, $v(z)=z$, $\omega_{\mathrm{out}}=R$, and readout $a_{\mathrm{out}}=1$, $b=-1/2$. The final residual input vanishes, because
\[
a_{T,j}^{\mathrm{sc}}=F^{\circ j}(1)=F^{\circ(j-1)}(F(1))=F^{\circ(j-1)}(0)=0\quad(j\ge1).
\]
The same polynomial-evaluation calculation gives
\[
f_{\boldsymbol\theta}(\mathbf X_j)=x_T^{(j)}+R\sigma_T-1/2
=0+\vartheta\sum_{t=1}^Ta_{t,j}^{\mathrm{sc}}(1-\vartheta)^{T-t}-1/2
=F^{\circ j}(\vartheta)-1/2.
\]
Coefficient injectivity separates the $B_0$ inputs. For $T=1$, the readout bias shatters one input. The inequality $\log(2+T)\le B_0+2\le3B_0$ for $T\ge2$ therefore gives
\begin{equation}
\label{eq:scalar-width:single}
\operatorname{VCdim}(\mathcal H_{1,1,1,T})\ge\tfrac13\log(2+T),\quad T\ge1.
\end{equation}

\subsubsection{Short sequences: construction}

Assume $L\ge40$, set $K=\lfloor L/8\rfloor$, and suppose $T\le4K$. Set $E=B=\lfloor(L-11)/9\rfloor$, use Lemma~\ref{lem:lower:scalar-storage} with this $E$, and fix $\Gamma=\Gamma_B$. Define, for $j\in[B]$,
\[
\begin{aligned}
D_{\mathrm{ph}}&=8B+10,\quad q_{\mathrm{st}}=\pi2^{-12B-14},\quad
\varphi_j=\pi2^{-4B-5-j},\quad \tau_j=\sin^2\varphi_j,\quad
q_j^{\mathrm{per}}=2^{4B+5-j},\\
\tau_{\min}&=2^{-10B-8},\quad \tau_{\max}=\pi^2 2^{-8B-12}.
\end{aligned}
\]
Choose all remaining scales before the inputs and labels:
\begin{equation}
\label{eq:scalar-width:phase-parameter-choice}
\Delta_{\mathrm{ph}}=\min\left\{\frac{\tau_{\min}}2,
\frac{1-\tau_{\max}-q_{\mathrm{st}}}{2},\frac{\Gamma}{4\cdot4^{D_{\mathrm{ph}}}}\right\},\quad
\nu=\frac12\min\{\nu_{\max},\rho_{\mathrm{inv}}/q_{\mathrm{st}},\Delta_{\mathrm{ph}}/C_{\mathrm{st}}\}.
\end{equation}
Fix $x_{a,j,t}=\alpha_a+\nu\tau_j/d_a$ for all $a\in[E]$, $j\in[B]$, $t\in[T]$. For arbitrary binary labels $y_{a,j}$, choose $\vartheta_a=\vartheta((y_{a,1},\ldots,y_{a,B})^\top)$ and store $w_a=\arcsin\sqrt{\vartheta_a}\in(0,\pi/4)\subset(0,1)$ using Lemma~\ref{lem:lower:scalar-storage}, with program $\tau_j$ and offset $c=0$. Follow the storage block by $D_{\mathrm{ph}}$ pointwise $F$ layers, use readout $a_{\mathrm{out}}=1$, $b=-1/2$, and pad the remaining layers by identities.

\subsubsection{Short sequences: verification}

For $0\le x\le\pi/2$, $2x/\pi\le\sin x\le x$. Therefore
\[
\tau_j\ge4\varphi_j^2/\pi^2\ge2^{-10B-8}=\tau_{\min},\quad
\tau_j\le\varphi_j^2\le\pi^22^{-8B-12}=\tau_{\max},\quad
q_{\mathrm{st}}/\tau_{\min}=\pi2^{-2B-6}<1/4,
\]
and $\tau_{\max}+q_{\mathrm{st}}<1/2$, so all scales are positive. On $[\tau_j,\tau_j+q_{\mathrm{st}}]$, Eq.~\eqref{eq:lower:angle-derivatives} gives
\[
|\operatorname{ang}''(z)|=\frac{|2z-1|}{4[z(1-z)]^{3/2}}
\le\frac1{4(\tau_{\min}/2)^{3/2}}\le\tau_{\min}^{-3/2}.
\]
For $u\in[0,1]$, Taylor's formula and $2^{D_{\mathrm{ph}}}\varphi_j=\pi q_j^{\mathrm{per}}$ give
\[
\begin{aligned}
&\left|2^{D_{\mathrm{ph}}}\operatorname{ang}(\tau_j+q_{\mathrm{st}}u)
-\pi q_j^{\mathrm{per}}-\frac{2^{D_{\mathrm{ph}}}q_{\mathrm{st}}}{\sin(2\varphi_j)}u\right|\\
&\quad\le2^{D_{\mathrm{ph}}-1}q_{\mathrm{st}}^2\tau_{\min}^{-3/2}
=2^{8B+9}\pi^22^{-24B-28}2^{15B+12}=\pi^22^{-B-7}.
\end{aligned}
\]
For $0\le x\le1$, $\sin x\ge x-x^3/6$ implies
\[
0\le x/\sin x-1\le x^2/(6-x^2)\le x^2.
\]
Since $2\varphi_j<1$ and $2^{D_{\mathrm{ph}}}q_{\mathrm{st}}/(2\varphi_j)=2^j$,
\[
\begin{aligned}
\left|\frac{2^{D_{\mathrm{ph}}}q_{\mathrm{st}}}{\sin(2\varphi_j)}-2^j\right|
&=2^j\left|\frac{2\varphi_j}{\sin(2\varphi_j)}-1\right|
\le2^j(2\varphi_j)^2=\pi^22^{-8B-8-j}\le2^{-B-8},\\
|2^{D_{\mathrm{ph}}}\operatorname{ang}(\tau_j+q_{\mathrm{st}}u)-\pi q_j^{\mathrm{per}}-2^ju|
&\le\pi^22^{-B-7}+2^{-B-8}
<21\cdot2^{-B-8}<2^{-B-3}\le\Gamma/4.
\end{aligned}
\]
For $u=\arcsin\sqrt\vartheta$ with $\vartheta\in\mathcal C_B$, Eq.~\eqref{eq:lower:logistic-identities}, the integer $q_j^{\mathrm{per}}$, and $|(\sin^2v)'|\le1$ yield
\begin{equation}
\label{eq:scalar-width:phase}
\begin{aligned}
|F^{\circ D_{\mathrm{ph}}}(\tau_j+q_{\mathrm{st}}u)-F^{\circ j}(\vartheta)|
&=|\sin^2(2^{D_{\mathrm{ph}}}\operatorname{ang}(\tau_j+q_{\mathrm{st}}u))-\sin^2(2^ju)|\\
&<\Gamma/4.
\end{aligned}
\end{equation}
If $z$ is the actual storage output, Eq.~\eqref{eq:scalar-width:storage} gives
\[
\begin{aligned}
|z-(\tau_j+q_{\mathrm{st}}w_a)|&\le C_{\mathrm{st}}\nu\le\Delta_{\mathrm{ph}}/2,\\
z&\ge\tau_{\min}-\Delta_{\mathrm{ph}}/2\ge3\tau_{\min}/4>0,\\
z&\le\tau_{\max}+q_{\mathrm{st}}+\Delta_{\mathrm{ph}}/2
\le\tfrac34(\tau_{\max}+q_{\mathrm{st}})+\tfrac14<1.
\end{aligned}
\]
As $F([0,1])\subseteq[0,1]$ and $|F'(x)|\le4$ there,
\[
\begin{aligned}
|F^{\circ D_{\mathrm{ph}}}(z)-F^{\circ D_{\mathrm{ph}}}(\tau_j+q_{\mathrm{st}}w_a)|
&\le4^{D_{\mathrm{ph}}}C_{\mathrm{st}}\nu\le4^{D_{\mathrm{ph}}}\Delta_{\mathrm{ph}}/2\le\Gamma/8,\\
|F^{\circ D_{\mathrm{ph}}}(z)-F^{\circ j}(\vartheta_a)|&<\Gamma/8+\Gamma/4=3\Gamma/8.
\end{aligned}
\]
The readout therefore has the prescribed strict signs. Different $j$ have distinct $\tau_j$, and different addresses have disjoint intervals. Hence $EB=B^2$ fixed inputs are shattered, and
\begin{equation}
\label{eq:scalar-width:depth}
E+1+D_{\mathrm{ph}}=9B+11\le L,\quad
\operatorname{VCdim}(\mathcal H_{L,1,1,T})\ge B^2
\ge\left(\frac{L-20}{9}\right)^2\ge\frac{L^2}{324}.
\end{equation}

\subsubsection{Long sequences: construction}

Assume $L\ge40$, set $E=K=\lfloor L/8\rfloor$, and suppose $T\ge4K+1$. Use Lemma~\ref{lem:lower:scalar-storage} with this $E$. Set
\[
n=\lfloor(T-1)/K\rfloor,\quad b_\ast=\lfloor\log n\rfloor-1,\quad
B=Kb_\ast,\quad B_{\mathrm{tot}}=K+B.
\]
Then $n\ge4$, $b_\ast\ge1$, and $Kn<T$. Fix the subcodebook $\mathcal C^0$ obtained by applying the binary assignment to all words $(0,\ldots,0,y_1,\ldots,y_B)^\top$ with $K$ initial zeros. Define
\[
\Gamma=\min_{\substack{\vartheta\in\mathcal C^0\\j\in[B]}}
|F^{\circ(K+j)}(\vartheta)-1/2|\ge2^{-B_{\mathrm{tot}}-1}.
\]
For $u\in[b_\ast+1]$, put $n_u=2^u$, $P_u(z)=F^{\circ u}(z)-z$, and let $r_{u,1},\ldots,r_{u,n_u}$ be the increasing ordering of
\[
\left\{\sin^2\left(\frac{v\pi}{n_u+1}\right):0\le v\le n_u/2\right\}
\cup
\left\{\sin^2\left(\frac{v\pi}{n_u-1}\right):1\le v\le(n_u-2)/2\right\}.
\]
For $j\in[B]$ and $k\in[K]$, define all position programs by
\[
\begin{aligned}
\delta_k(j)&=1+\min\{b_\ast,\max\{0,j-(k-1)b_\ast\}\},\quad m_k(j)=2^{\delta_k(j)},\\
\mathcal A_k(j)&=\{(k-1)n+v:1\le v\le m_k(j)\},\quad
\mu_{t,k}=\mathbf1\{t\in\mathcal A_k(j)\},\\
c_{(k-1)n+v}(j)&=1/4-r_{\delta_k(j),v}\quad(1\le v\le m_k(j)),\quad
c_t(j)=0\quad\left(t\notin\bigcup_k\mathcal A_k(j)\right).
\end{aligned}
\]
Here $1\le\delta_k(j)\le b_\ast+1$, $m_k(j)\le n$, and $\sum_k\delta_k(j)=K+j$. Select the entire error budget before defining the inputs. Put $S_0=1+4^n$, $M_{\mathrm{amp}}=3+K(S_0+1)/4$, and choose
\begin{equation}
\label{eq:scalar-width:parameter-choice}
\begin{aligned}
C_B&=8M_{\mathrm{amp}}^2+4M_{\mathrm{amp}}^3+4(M_{\mathrm{amp}}+3)(M_{\mathrm{amp}}+2)^2,\\
B_{\max}&=\max\{4M_{\mathrm{amp}}(1+M_{\mathrm{amp}})^2,4(M_{\mathrm{amp}}+3)(M_{\mathrm{amp}}+2)^2\},\\
C_\sigma&=T(1+B_{\max})^{T-1}(1+S_0)(4+C_B),\quad C_h=1+C_\sigma/4,\\
H_{\mathrm{amp}}&=M_{\mathrm{amp}}+(S_0+2C_\sigma+1)/4,\quad
C_w=14C_h+26H_{\mathrm{amp}}+27H_{\mathrm{amp}}^2,\\
C&=\max\{1,C_{\mathrm{st}},C_h,C_w\},\quad a_k=4^{1-k},\\
\varrho_0&=\min\left\{1/2,H_{\mathrm{amp}}^{-1/2},32^{-2/3},\frac{\Gamma}{4(2C)^{K+1}}\right\},\\
\epsilon&=\tfrac12\min\{1,\nu_{\max}^{1/2},\rho_{\mathrm{inv}}^{1/3},\varrho_0^{2/a_K}\},\quad
\epsilon_k=\epsilon^{a_k},\quad A_k=\tfrac12\epsilon_k^{-3/4},\quad \nu=\epsilon^2.
\end{aligned}
\end{equation}
Using the inverse branches in Eq.~\eqref{eq:lower:inverse-branch}, fix
\[
\tau_t(j)=\phi_{A_1}\circ\cdots\circ\phi_{A_{k-1}}(1)\quad(t\in\mathcal A_k(j)),\quad
\tau_t(j)=0\quad\left(t\notin\bigcup_k\mathcal A_k(j)\right),
\]
and the input sequences $\mathbf X_{a,j}=(x_{a,j,t}^{\mathrm{in}})_{t=1}^T$, where
\[
x_{a,j,t}^{\mathrm{in}}=\alpha_a+\frac{\nu}{d_a}(\tau_t(j)+\epsilon c_t(j)),
\quad a\in[E],\quad j\in[B].
\]
For arbitrary binary labels $y_{a,j}$, choose $\vartheta_a\in\mathcal C^0$ encoding their word after the $K$ zeros and use the storage block with $q_{\mathrm{st}}=\epsilon$ and $\mathbf w=(\vartheta_1,\ldots,\vartheta_E)^\top$. Denote its output by $z_{t,1}$. At decoding stage $k$, use
\[
k(z)=v(z)=z,\quad q(z)=1,\quad \beta(z)=4(z-1)/\epsilon_k,\quad
\omega_{\mathrm{out}}=\epsilon_k/4,
\]
followed by the pointwise shift $z\mapsto z-\epsilon_k/4$. For $k<K$, apply two pointwise layers implementing $\Psi_{A_k}$; for $k=K$, use two identity layers. Write $z_t^{\mathrm{out}}$ for the output after these $K$ stages. Fix readout $a_{\mathrm{out}}=\epsilon_K^{-1}$, $b=-1/2$, and pad the layers after depth $E+1+4K$ by identities.

\subsubsection{Long sequences: verification}

The root lists are distinct and contained in $[0,1)$: their angles lie in $[0,\pi/2)$, and equality between positive entries in the two lists would imply equal fractions with coprime denominators, since $\gcd(n_u-1,n_u+1)=\gcd(n_u-1,2)=1$. Eq.~\eqref{eq:lower:logistic-identities} gives
\[
P_u(\sin^2v)=\sin^2(n_uv)-\sin^2v
=\sin((n_u+1)v)\sin((n_u-1)v).
\]
Thus every listed point is a root. There are $(n_u/2+1)+(n_u-2)/2=n_u$ points, equal to the degree. The leading coefficient is $-4$ for $u=1$ and obeys $-4(-4^{2^{u-1}-1})^2=-4^{2^u-1}$ for $u\ge2$. Consequently,
\begin{equation}
\label{eq:scalar-width:root-product}
\begin{aligned}
P_u(z)&=-4^{n_u-1}\prod_{v=1}^{n_u}(z-r_{u,v}),\\
\prod_{v=1}^{n_u}(1-4(z+1/4-r_{u,v}))
&=(-4)^{n_u}\prod_{v=1}^{n_u}(z-r_{u,v})
=4^{n_u}\prod_{v=1}^{n_u}(z-r_{u,v})=-4P_u(z).
\end{aligned}
\end{equation}
In particular, $-3/4\le c_t(j)\le1/4$ and $c_T(j)=0$.

For a selected code $\vartheta$, define the ideal arrays
\[
\begin{aligned}
\bar w_{t,1}&=\vartheta+c_t(j),\quad \bar B_{t,k}=4\mu_{t,k}\bar w_{t,k},\quad \bar\sigma_{0,k}=0,\\
\bar\sigma_{t,k}&=(1-\bar B_{t,k})\bar\sigma_{t-1,k}+\bar B_{t,k},\quad
\bar h_{t,k}=\bar w_{t,k}+(\bar\sigma_{t,k}-1)/4,\\
\bar w_{t,k+1}&=(1-\mu_{t,k})\bar h_{t,k}\quad(k<K),\quad
\eta_k=F^{\circ(\delta_1(j)+\cdots+\delta_k(j))}(\vartheta),\quad \eta_0=\vartheta.
\end{aligned}
\]
Inductively, $\bar w_{t,k}=\eta_{k-1}+c_t(j)$ for $t\ge(k-1)n+1$. Before the active block the new state is zero; on its first $v$ active positions,
\[
\begin{aligned}
1-\bar\sigma_{(k-1)n+v,k}
&=(1-\bar B_{(k-1)n+v,k})(1-\bar\sigma_{(k-1)n+v-1,k})\\
&=\prod_{q=1}^v(1-4(\eta_{k-1}+1/4-r_{\delta_k(j),q})).
\end{aligned}
\]
After its last active position, Eq.~\eqref{eq:scalar-width:root-product} gives $\bar\sigma_{t,k}=1+4P_{\delta_k(j)}(\eta_{k-1})$. For $t\ge kn+1$,
\[
\bar w_{t,k+1}=\eta_{k-1}+c_t(j)+P_{\delta_k(j)}(\eta_{k-1})
=F^{\circ\delta_k(j)}(\eta_{k-1})+c_t(j)=\eta_k+c_t(j).
\]
This proves the induction and, since $T>Kn$,
\begin{equation}
\label{eq:scalar-width:ideal-final}
\bar h_{T,K}=\eta_K=F^{\circ(K+j)}(\vartheta).
\end{equation}
On active positions, $|1-\bar B_{t,k}|=|1-4(\eta_{k-1}+c_t(j))|\le4$. At most $n$ factors are nontrivial, so
\[
|\bar\sigma_{t,k}|\le1+4^n=S_0,\quad
|\bar w_{t,k}|\le2+K(S_0+1)/4=M_{\mathrm{amp}}-1.
\]

The fixed scales satisfy
\[
\begin{aligned}
0<\epsilon&\le1/2,\quad \epsilon_k\le\epsilon_K\le2^{-a_K}\varrho_0^2\le\varrho_0^2,\quad
A_k\ge\tfrac12\varrho_0^{-3/2}\ge16,\\
\epsilon_{k+1}&=2A_k\epsilon_k=\epsilon_k^{1/4},\quad
\epsilon_KH_{\mathrm{amp}}\le\varrho_0^2H_{\mathrm{amp}}\le1,\quad
\nu\le\nu_{\max}/4,\quad \nu\epsilon\le\rho_{\mathrm{inv}}/8.
\end{aligned}
\]
The storage hypotheses therefore hold. Define the exact clocks $x_{t,1}=\tau_t(j)$, $x_{t,k+1}=\Psi_{A_k}(x_{t,k})$. The inverse identities and $\Psi_A(1)=\Psi_A(0)=0$ give
\[
x_{t,k}=\begin{cases}
1,&t\in\mathcal A_k(j),\\
0,&t\in\mathcal A_b(j),\ b<k,\\
\phi_{A_k}\circ\cdots\circ\phi_{A_{b-1}}(1),&t\in\mathcal A_b(j),\ b>k,\\
0,&t\notin\bigcup_b\mathcal A_b(j).
\end{cases}
\]
Hence
\begin{equation}
\label{eq:scalar-width:clock}
\mu_{t,k}=1\Rightarrow x_{t,k}=1,\quad
\mu_{t,k}=0\Rightarrow0\le x_{t,k}\le A_k^{-1}=2\epsilon_k^{3/4}.
\end{equation}
Eq.~\eqref{eq:scalar-width:storage} yields $z_{t,1}=x_{t,1}+\epsilon_1w_{t,1}$ with
\[
|w_{t,1}-(\vartheta_a+c_t(j))|\le C_{\mathrm{st}}\nu/\epsilon=C_{\mathrm{st}}\epsilon.
\]
By Eq.~\eqref{eq:scalar-delta-head}, the exact decoder satisfies
\[
\begin{aligned}
B_{t,k}&=4(z_{t,k}-1)z_{t,k}^2/\epsilon_k,\quad \sigma_{0,k}=0,\quad
\sigma_{t,k}=(1-B_{t,k})\sigma_{t-1,k}+B_{t,k},\\
\widetilde z_{t,k}&=z_{t,k}+\epsilon_k(\sigma_{t,k}-1)/4,\quad
z_{t,k+1}=\Psi_{A_k}(\widetilde z_{t,k})\ (k<K),\quad
z_t^{\mathrm{out}}=\widetilde z_{t,K}.
\end{aligned}
\]
Set $w_{t,k}=(z_{t,k}-x_{t,k})/\epsilon_k$, $e_k=\max_t|w_{t,k}-\bar w_{t,k}|$, and $h_{t,k}=w_{t,k}+(\sigma_{t,k}-1)/4$. Assume $e_k\le1$, so $|w_{t,k}|\le M_{\mathrm{amp}}$. By Eq.~\eqref{eq:scalar-width:clock}, if $\mu_{t,k}=1$,
\[
\begin{aligned}
B_{t,k}&=4w_{t,k}(1+\epsilon_kw_{t,k})^2
=4w_{t,k}+8\epsilon_kw_{t,k}^2+4\epsilon_k^2w_{t,k}^3,\\
|B_{t,k}-\bar B_{t,k}|&\le4e_k+8\epsilon_kM_{\mathrm{amp}}^2+4\epsilon_k^2M_{\mathrm{amp}}^3.
\end{aligned}
\]
If $\mu_{t,k}=0$,
\[
\begin{aligned}
|z_{t,k}|&\le2\epsilon_k^{3/4}+\epsilon_kM_{\mathrm{amp}}
\le(M_{\mathrm{amp}}+2)\epsilon_k^{3/4},\\
|z_{t,k}-1|&\le(M_{\mathrm{amp}}+2)\epsilon_k^{3/4}+1\le M_{\mathrm{amp}}+3,\\
|B_{t,k}|&\le4(M_{\mathrm{amp}}+3)(M_{\mathrm{amp}}+2)^2\epsilon_k^{3/2}/\epsilon_k
=4(M_{\mathrm{amp}}+3)(M_{\mathrm{amp}}+2)^2\sqrt{\epsilon_k}.
\end{aligned}
\]
Thus $|B_{t,k}-\bar B_{t,k}|\le4e_k+C_B\sqrt{\epsilon_k}$ and $|B_{t,k}|\le B_{\max}$. Apply Lemma~\ref{lem:lower:recurrence-comparison} with $A_{\mathrm{rec}}=1+B_{\max}$, $S=S_0$, and $u=v=4e_k+C_B\sqrt{\epsilon_k}$. It gives
\[
\begin{aligned}
|\sigma_{t,k}-\bar\sigma_{t,k}|
&\le T(1+B_{\max})^{T-1}(1+S_0)(4e_k+C_B\sqrt{\epsilon_k})
\le C_\sigma(e_k+\sqrt{\epsilon_k}),\\
|h_{t,k}-\bar h_{t,k}|
&\le e_k+|\sigma_{t,k}-\bar\sigma_{t,k}|/4
\le C_h(e_k+\sqrt{\epsilon_k}),\\
|h_{t,k}|,|\bar h_{t,k}|
&\le M_{\mathrm{amp}}+(S_0+2C_\sigma+1)/4=H_{\mathrm{amp}},\quad
\widetilde z_{t,k}=x_{t,k}+\epsilon_kh_{t,k}.
\end{aligned}
\]
Write $\psi(x)=x(2-x)(1-x)^2$, so $\Psi_A=A\psi$. On $[-1,2]$,
\[
\psi'(x)=2-10x+12x^2-4x^3,\quad
|\psi''(x)|=|-10+24x-12x^2|\le106.
\]
Since $\epsilon_kH_{\mathrm{amp}}\le1$, Taylor's formula gives, for $k<K$,
\[
\begin{aligned}
w_{t,k+1}
&=\frac{\Psi_{A_k}(x_{t,k}+\epsilon_kh_{t,k})-\Psi_{A_k}(x_{t,k})}{2A_k\epsilon_k}\\
&=\frac{\psi'(x_{t,k})}2h_{t,k}
+\frac{\epsilon_kh_{t,k}^2}2\int_0^1(1-u)\psi''(x_{t,k}+u\epsilon_kh_{t,k})\,du.
\end{aligned}
\]
The remainder is at most $\epsilon_kH_{\mathrm{amp}}^2(106/4)\le27H_{\mathrm{amp}}^2\epsilon_k$. For $\mu_{t,k}=1$, $x_{t,k}=1$, $\psi'(1)=0$, and $\bar w_{t,k+1}=0$, giving an error at most $27H_{\mathrm{amp}}^2\epsilon_k$. For $\mu_{t,k}=0$,
\[
\begin{aligned}
|\psi'(x_{t,k})/2|&\le(2+10+12+4)/2=14,\\
|\psi'(x_{t,k})/2-1|
&=|-5x_{t,k}+6x_{t,k}^2-2x_{t,k}^3|
\le13x_{t,k}\le26\epsilon_k^{3/4}.
\end{aligned}
\]
Since $\bar w_{t,k+1}=\bar h_{t,k}$ in this case,
\[
\begin{aligned}
|w_{t,k+1}-\bar w_{t,k+1}|
&\le14|h_{t,k}-\bar h_{t,k}|+26H_{\mathrm{amp}}\epsilon_k^{3/4}
+27H_{\mathrm{amp}}^2\epsilon_k\\
&\le(14C_h+26H_{\mathrm{amp}}+27H_{\mathrm{amp}}^2)(e_k+\sqrt{\epsilon_k})
=C_w(e_k+\sqrt{\epsilon_k}).
\end{aligned}
\]
Both cases imply
\begin{equation}
\label{eq:scalar-width:error-recurrence}
e_{k+1}\le C(e_k+\sqrt{\epsilon_k}),\quad k<K.
\end{equation}
Using Eq.~\eqref{eq:scalar-width:error-recurrence}, put $\varrho=\sqrt{\epsilon_K}\le\varrho_0$. Then $\epsilon\le\varrho$ and $\sqrt{\epsilon_k}\le\varrho$. The base bound and induction are
\[
\begin{aligned}
e_1&\le C_{\mathrm{st}}\epsilon\le C\varrho\le(2C)\varrho,\\
e_{k+1}&\le C[(2C)^k+1]\varrho\le(2C)^{k+1}\varrho,\\
e_k&\le(2C)^k\varrho\le(2C)^K\varrho_0\le\Gamma/(8C)<1.
\end{aligned}
\]
This maintains every domain assumption. At $t=T$, $x_{T,K}=0$; Eq.~\eqref{eq:scalar-width:ideal-final} therefore gives
\[
\begin{aligned}
\left|z_T^{\mathrm{out}}/\epsilon_K-F^{\circ(K+j)}(\vartheta_a)\right|
&=|h_{T,K}-\bar h_{T,K}|\le C_h(e_K+\sqrt{\epsilon_K})\\
&\le C[(2C)^K+1]\varrho
\le(2C)^{K+1}\varrho_0\le\Gamma/4.
\end{aligned}
\]
The readout has the prescribed strict sign.

The inputs lie in disjoint address intervals by Lemma~\ref{lem:lower:scalar-storage}. For distinct requests, some active lengths $m_b(j)$ differ. At a position active for exactly one request, the other has $\tau_t=c_t=0$. Since $\Psi_A(x)\le2Ax$ on $[0,1]$,
\[
\phi_A(u)\ge u/(2A),\quad
\tau_t\ge\prod_{\ell=1}^{b-1}(2A_\ell)^{-1}=\epsilon/\epsilon_b\ge\epsilon,\quad
\tau_t+\epsilon c_t\ge\epsilon-3\epsilon/4=\epsilon/4>0.
\]
Thus all $EB=K^2b_\ast$ inputs are distinct and shattered. The depth is $E+1+4K=5K+1\le8K\le L$.

\subsection{Completion of the Lower Bound}
\label{app:lower:completion}

For $d\ge2$ and $L\ge8$, Eq.~\eqref{eq:lower:multilayer-final} proves the claim. For $d\ge2$ and $L\le7$, embed the single-layer construction and set $\mathbf O_\ell=\mathbf0$ for $\ell\ge2$. Eq.~\eqref{eq:lower:single-layer-bound} and Eq.~\eqref{eq:lower:parameter-budget} give
\[
\begin{aligned}
\operatorname{VCdim}(\mathcal H_{L,d,r,T})
&\ge\operatorname{VCdim}(\mathcal H_{1,d,r,T})\ge\frac{d^2}{1024}\log(2+T)\\
&\ge\frac{WL}{11264L^2}\log(2+T/L)
\ge\frac{WL}{551936}\log(2+T/L).
\end{aligned}
\]
For $d=1$ and $L\ge40$, $K=\lfloor L/8\rfloor\ge L/16$. If $T\le4K$, Eq.~\eqref{eq:scalar-width:depth} and $\log(2+T/L)\le\log(5/2)<2$ give
\[
\operatorname{VCdim}(\mathcal H_{L,1,1,T})\ge L^2/324
\ge(L^2/648)\log(2+T/L).
\]
If $T\ge4K+1$, the definitions of $n,b_\ast$ imply
\[
T-1<K(n+1),\quad T\le K(n+1),\quad n<2^{b_\ast+2},\quad n+1\le2^{b_\ast+2},
\]
where the second and fourth inequalities use integrality. Consequently,
\[
T/L\le T/K\le n+1\le2^{b_\ast+2},\quad
\log(2+T/L)\le\log(2+2^{b_\ast+2})\le b_\ast+3\le4b_\ast,
\]
and the long-sequence construction gives
\[
\operatorname{VCdim}(\mathcal H_{L,1,1,T})\ge K^2b_\ast
\ge(L^2/256)\tfrac14\log(2+T/L)
=(L^2/1024)\log(2+T/L).
\]
Since $W\le11L$ for $d=1$, both regimes imply a lower bound $(WL/11264)\log(2+T/L)$. For $d=1$ and $L\le39$, Eq.~\eqref{eq:scalar-width:single} gives
\[
\operatorname{VCdim}(\mathcal H_{L,1,1,T})
\ge\tfrac13\log(2+T)
\ge\frac{WL}{33L^2}\log(2+T/L)
\ge\frac{WL}{50193}\log(2+T/L).
\]
Thus
\begin{equation}
\label{eq:scalar-width:theorem}
\operatorname{VCdim}(\mathcal H_{L,1,1,T})\ge\frac{WL}{50193}\log(2+T/L),\quad L,T\ge1.
\end{equation}
Eq.~\eqref{eq:scalar-width:theorem} and the two bounds for $d\ge2$ cover every positive width. Since $50193,551936,2162688<2^{22}$, Theorem~\ref{thm:lower} holds with the absolute constant $2^{-22}$.

\end{document}